%% file: main.tex
\documentclass{article}
\pdftrailerid{}
\usepackage{iclr2027_conference,times}
\input{math_commands.tex}

\usepackage[utf8]{inputenc}
\usepackage[hyphens]{url}
\usepackage{hyperref}
\hypersetup{colorlinks=true,linkcolor=[RGB]{0,55,120},citecolor=[RGB]{0,55,120},urlcolor=[RGB]{0,55,120}}
\usepackage{booktabs}
\usepackage{array}
\usepackage{amsfonts}
\usepackage{amssymb}
\usepackage{amsthm}
\usepackage{microtype}
\usepackage{graphicx}
\usepackage{xcolor}

\newtheorem{proposition}{Proposition}
\newtheorem{corollary}{Corollary}
\newtheorem{remark}{Remark}
\newtheorem*{fullceiling}{Proposition~\ref{prop:ceiling} (full statement)}
\newtheorem*{fullkl}{Proposition~\ref{prop:kl} (full statement)}
\newtheorem*{fullvjp}{Proposition~\ref{prop:vjp} (full statement)}

\title{Beyond Full Rank:\\Jacobian Volume Inversion in Gaussianized JEPAs}

\author{
Recep Kerem {\c C}elik\thanks{Equal contribution.} \\
\texttt{keremsoff@gmail.com}
\And
Can G{\"o}lo{\u g}lu\footnotemark[1] \\
\texttt{can@göloğlu.com}\thanks{ASCII (Punycode) equivalent: \texttt{can@xn--glolu-jua30a.com}.}
}

\iclrfinalcopy
\ificlrfinal
\hypersetup{pdftitle={Beyond Full Rank: Jacobian Volume Inversion in Gaussianized JEPAs},pdfauthor={Recep Kerem Celik and Can Gologlu}}
\else
\hypersetup{pdftitle={Beyond Full Rank: Jacobian Volume Inversion in Gaussianized JEPAs}}
\fi

\begin{document}

\maketitle
\ificlrfinal\lhead{Preprint}\else\lhead{Under review as a conference paper at ICLR 2027}\fi

\begin{abstract}
Joint-embedding models such as LeJEPA are trained to do two things at once: map data to a standard Gaussian, and give augmented views of the same input the same embedding. If the Gaussian goal were met exactly by an invertible encoder, the volume change measured by the encoder's Jacobian would track the density of the data. JEPA-SCORE relies on this link and uses the Jacobian log-volume as a zero-shot density score, for example to detect out-of-distribution (OOD) inputs. We show that this score can rank inputs backwards even when the embeddings look healthy. On FashionMNIST and CIFAR-10, Gaussianized 32-dimensional heads use over 98\% of their available rank, have low covariance error (at most $0.31$) and support accurate linear probes ($74.5$--$86.1\%$ on the head, $80.0$--$89.3\%$ on the backbone), yet OOD AUROC falls as low as $0.02$, where $0.5$ is chance. Pretrained LeJEPA, I-JEPA, DINO, and DINOv2 Vision Transformers also score patch-shuffled images and semantically close OOD images above in-distribution ones, although most of these backbones still rank unrelated textures and species correctly. We trace the inversion to view invariance. Matching a Gaussian requires the encoder to stretch regions where data are dense, while invariance pushes it to be flat in those same regions. In one dimension we prove that LeJEPA's regularizer (SIGReg) caps the encoder's slope at a constant times $1/p(x)$, so the densest regions receive the tightest cap; a KL objective contains a barrier that prevents this. For encoders that reduce dimension, invariance to crops and color changes can shrink the Jacobian around the training data without disturbing the Gaussian fit. We also prove that rescaled random-projection sketches of the log-volume are biased upward on anisotropic spectra. The core bounds are checked in Lean~4. Rank, covariance, and probe accuracy do not certify a Jacobian-based OOD score, so its ranking should be tested directly before use.
\end{abstract}

\section{Introduction}

Joint-Embedding Predictive Architectures (JEPAs) learn by mapping augmented views of the same input to nearby points in a latent space, with a regularizer that keeps the representation from collapsing \citep{zbontar2021barlow,bardes2022vicreg,jing2022collapse,assran2023ijepa}. LeJEPA \citep{balestriero2025lejepa} gives that regularizer an explicit target: the embeddings should follow a standard Gaussian $\mathcal{N}(0, I_d)$. Its regularizer, Sketched Isotropic Gaussian Regularization (SIGReg), projects a batch of embeddings onto random directions and compares each one-dimensional projection with a Gaussian using the Epps--Pulley test \citep{epps1983test}.

A Gaussian target suggests a way to read data density off an encoder $f : \mathbb{R}^D \to \mathbb{R}^d$ from input dimension $D$ to embedding dimension $d$. To turn data into a Gaussian, an invertible encoder must stretch the regions where data are dense and squeeze the regions where they are sparse. The singular values $\sigma_k$ of the Jacobian $J_f(x)$ measure this local stretching. If $d = D$ and $f(x)$ is exactly Gaussian, the change-of-variables formula makes the link precise:
\begin{equation}
\label{eq:cov_intro}
\log p(x) \;=\; \underbrace{-\tfrac{1}{2}\|f(x)\|_2^2}_{\text{radial term}} \;+\; \underbrace{\textstyle\sum_{k} \log \sigma_k\bigl(J_f(x)\bigr)}_{\text{log-volume } s_{\mathrm{vol}}(x)} \;+\; \text{const}.
\end{equation}
High-dimensional Gaussian vectors almost all have norm close to $\sqrt{d}$ \citep{nalisnick2019typicality,morningstar2021density}, so the radial term varies little and is often dropped. What remains is the log-volume $s_{\mathrm{vol}}$, known as JEPA-SCORE. It has been proposed as a zero-shot score for OOD detection and for guiding generation toward minority samples, including for encoders that reduce dimension \citep{balestriero2025gaussian,minority2026jepa}.

This paper shows that the score can run backwards. The two training terms want opposite things from the Jacobian. The Gaussian term wants high volume where data are dense. The invariance term wants the encoder to ignore augmentations, so it pushes singular values down, and it does so exactly where the training data and their augmented views lie. When invariance wins, typical inputs receive the \emph{lowest} volume. Inputs far from the training data, which the encoder was never asked to flatten, score higher. We call this \emph{volume inversion}.

Standard checks miss this failure: effective rank \citep{garrido2023rankme}, covariance error, and linear probes (Table~\ref{tab:terms}) summarize the global embedding cloud without constraining how local volume is ordered across inputs \citep{balestriero2025gaussian}.

\begin{figure}[t]
\centering
\includegraphics[width=\linewidth]{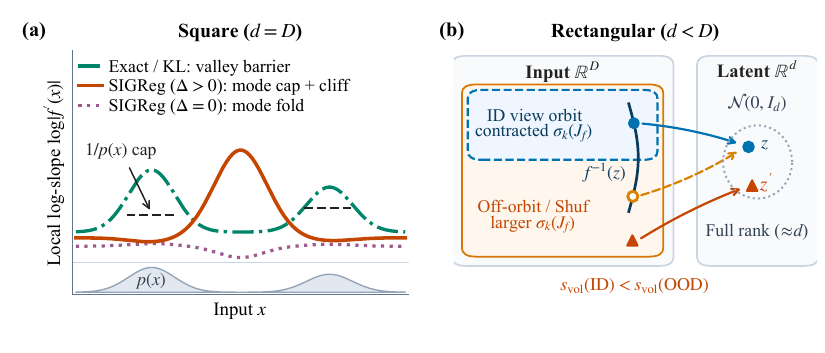}
\caption{\textbf{Two structural barriers through which an encoder can look Gaussian while its local volume is misordered.}
\textbf{(a)} Dimension-preserving case ($d = D$). Bijective KL keeps the slope $f'(x)$ proportional to the density $p(x)$ in valleys. SIGReg's bounded gradient caps the slope at $O(1/p(x))$ in 1D, flattening the modes; the encoder then either jumps across the valley ($\Delta > 0$) or folds the modes together ($\Delta = 0$), where $\Delta$ is the distance between embedded modes.
\textbf{(b)} Dimension-reducing case ($d < D$): bijective input-space KL is undefined because a single fiber $f^{-1}(z)$ spans both contracted ID-orbit inputs and uncontracted off-orbit inputs mapping to $z$. Any marginal Gaussianizer constrains only fiber integrals, so crop and color invariance can shrink $\sigma_k(J_f)$ around in-distribution (ID) data while OOD and patch-shuffled (PatchShuf / Shuf) inputs contract less.}
\label{fig:mechanism}
\end{figure}

We isolate two complementary structural barriers behind volume inversion (Figure~\ref{fig:mechanism}):
\begin{enumerate}
\item \textbf{Dimension-preserving maps ($d = D$, Section~\ref{sec:square}).} Even when no information is lost to dimension reduction, SIGReg's characteristic-function gradient is uniformly bounded \citep[Theorem~4]{balestriero2025lejepa}, whereas bijective KL \citep{dinh2017density} contains a $-\log|\det J_f(x)|$ barrier whose gradient diverges as singular values approach zero. In one dimension we prove that SIGReg's bounded pull lets local view invariance cap $|f'(x)|$ at $O(1/p(x))$, forcing separated modes either to jump across low-density valleys or to fold together, while bijective KL keeps valley slopes proportional to $p(x)$.
\item \textbf{Dimension-reducing encoders ($d < D$, Section~\ref{sec:aniso}).} Practical vision JEPAs map high-dimensional images to compact embeddings, where bijective input-space KL is undefined because many inputs share one fiber $f^{-1}(z)$. Any regularizer that matches only the marginal embedding distribution---whether SIGReg, VICReg, or exact marginal KL---constrains only an average over each fiber \citep{caterini2021rectangular,lelan2021perfect,loaizaganem2022manifold,kamkari2024geometric}, leaving invariance free to shrink the Jacobian around training inputs and their augmented views while inputs outside the training distribution keep more volume.
\end{enumerate}

Concurrent work by \citet{lu2026simple} shows that trained generative and self-supervised networks rank visually simple datasets such as SVHN above CIFAR-10 across objectives and density estimators. To test whether view invariance causes inversion even without lowering image complexity, we hold architecture and dataset fixed while varying only the augmentations or $\lambda$, and evaluate OOD AUROC on \emph{PatchShuf} images whose tiled shuffling preserves the exact pixel histogram while adding sharp seams (Table~\ref{tab:terms}). On Vision Transformers pretrained on ImageNet-1K \citep{caron2021dino,okaiLiteSSL} (and our Imagenette controls), both PatchShuf and semantically close OOD objects (NINCO) score above in-distribution images, whereas unrelated textures (DTD) and species (iNaturalist-OOD) are still ranked correctly by most backbones.

Our main contributions are:
\begin{itemize}
\item \textbf{Theory of the inversion (Section~\ref{sec:theory}).} We prove the $1/p(x)$ slope cap for SIGReg in one dimension, show that it forces a cliff or a fold between modes, and give conditions under which the encoder collapses. We contrast this with KL, whose slope follows the density in valleys. The core steps are formalized in Lean~4 with zero \texttt{sorry} (53 theorems and helper lemmas; analytic interface in Appendix~\ref{app:lean}).
\item \textbf{How to measure log-volume correctly (Section~\ref{sec:measure}).} We show which singular values a final LayerNorm removes, and prove that rescaled $m$-probe VJP sketches overestimate active log-volume whenever singular values vary.
\item \textbf{Controlled experiments (Section~\ref{sec:experiments}).} We test the theory on synthetic data, isolate the effect of augmentations on FashionMNIST and CIFAR-10, and audit pretrained $224^2$ Vision Transformers. Appendix~\ref{app:confounders} rules out numerical and architectural confounders.
\end{itemize}

\section{Why Invariance Can Invert the Volume Ranking}
\label{sec:theory}

\begin{table}[t]
\centering
\caption{\textbf{Terms used throughout the paper.}}
\label{tab:terms}
\footnotesize
\setlength{\tabcolsep}{4pt}
\begin{tabular}{@{}>{\raggedright\arraybackslash}p{2.75cm}>{\raggedright\arraybackslash}p{10.75cm}@{}}
\toprule
Term & Meaning \\
\midrule
Log-volume $s_{\mathrm{vol}}$, ``Full'' & Sum of the active (nonzero) log singular values of the encoder Jacobian at $x$. This is JEPA-SCORE. $S_{1:m}$ sums the $m$ largest, and Top-1 is $\log\sigma_1$ alone. \\
VJP-$m$, Sk-1 & Estimate of $s_{\mathrm{vol}}$ from $m$ random orthonormal output directions $U$, using vector-Jacobian products. Sk-1 is the largest sketched log singular value $\log\sigma_1(U^\top J_f(x))$. \\
OOD AUROC & Probability that a random ID input scores above a random OOD input. $1$ is perfect, $0.5$ is chance, and below $0.5$ the ranking is \emph{inverted}. \\
View orbit & All augmented versions of an input that training asks the encoder to map to the same point. \\
PatchShuf (Shuf) & Image cut into tiles that are randomly rearranged. The pixel histogram is unchanged. \\
RankMe, CovErr & Health checks on the embeddings: effective rank (maximum $d$), and normalized distance between their covariance and the identity ($0$ is ideal). \\
Maha-1, SSD-$K$, $k$-NN & Reference detectors fitted to $N_{\mathrm{fit}}$ held-out ID features ($N_{\mathrm{fit}}=0$ means zero-shot, needing no ID data): Mahalanobis distance to one Gaussian on \emph{unnormalized} features (Maha-1), Mahalanobis distance to $1$ or $K$ clusters fitted with $k$-means on \emph{$\ell_2$-normalized} features (SSD-1, SSD-$K$), or distance to nearest ID neighbors ($k$-NN). \\
\bottomrule
\end{tabular}
\end{table}

\textbf{Training objective.} Let $f_\theta : \mathbb{R}^D \to \mathbb{R}^d$ be a smooth encoder. Each input $x$ is augmented into $V$ views $x^{(v)}$ with embeddings $z^{(v)} = f_\theta(x^{(v)})$ and mean embedding $\bar{z}$. LeJEPA \citep{balestriero2025lejepa} minimizes
\begin{equation}
\label{eq:lejepa}
\mathcal{L}(\theta) = (1 - \lambda)\,\underbrace{\frac{1}{V d}\,\mathbb{E}\!\left[\sum_{v=1}^V \bigl\|z^{(v)} - \bar{z}\bigr\|_2^2\right]}_{\mathcal{L}_{\mathrm{pred}}:\ \text{views should agree}}
\;+\; \lambda\,\underbrace{\frac{1}{V}\sum_{v=1}^V \mathbb{E}_{u \sim \mathrm{Unif}(\mathbb{S}^{d-1})}\!\left[\mathrm{EP}(u^\top z^{(v)})\right]}_{\mathcal{L}_{\mathrm{SIGReg}}:\ \text{embeddings should be Gaussian}}.
\end{equation}
The weight $\lambda \in (0, 1)$ sets the balance: small $\lambda$ favors invariance and large $\lambda$ favors Gaussianity. For $t_{\max} > 0$, the Epps--Pulley statistic $\mathrm{EP}(h) = 2\int_0^{t_{\max}} |\hat{\varphi}_h(t) - e^{-t^2/2}|^2\, e^{-t^2/2}\,dt$ measures how far the batch characteristic function $\hat{\varphi}_h(t)$ (the batch average of $e^{ith}$) is from $\mathcal{N}(0,1)$ \citep{epps1983test}, evaluated on an $M$-point grid on $[0, t_{\max}]$ and averaged over $S$ random unit directions $u$. Synthetic and FashionMNIST runs (Sections~\ref{sec:exp_synth}--\ref{sec:exp_vision}) optimize Eq.~\eqref{eq:lejepa} directly ($\lambda_{\mathrm{eff}} = \lambda$), whereas multi-crop CIFAR-10 and ViT recipes (Sections~\ref{sec:exp_cifar}--\ref{sec:exp_foundation}) follow the minibatch-multiplied convention of the official \texttt{lejepa} library at minibatch size $B$, which turns a nominal library weight $\lambda_{\mathrm{ref}}$ into effective weight $\lambda_{\mathrm{eff}} = B\lambda_{\mathrm{ref}}/c_B$ with $c_B = (1 - \lambda_{\mathrm{ref}}) + B\lambda_{\mathrm{ref}}$ (Appendix~\ref{app:full}, Remark~\ref{rem:batch_d}).

\textbf{Scores.} Writing $f = f_\theta$ for brevity, if the Jacobian $J_f(x)$ has rank $r$ and nonzero singular values $\sigma_1(x) \ge \dots \ge \sigma_r(x)$, the change-of-variables score splits into the radial and volume terms of Eq.~\eqref{eq:cov_intro}:
\begin{equation}
\label{eq:jepa_score}
s_{\mathrm{CoV}}(x) = s_{\mathrm{rad}}(x) + s_{\mathrm{vol}}(x), \quad
s_{\mathrm{rad}}(x) = -\tfrac{1}{2}\|f(x)\|_2^2, \quad
s_{\mathrm{vol}}(x) = \sum_{k=1}^{r} \log\sigma_k\bigl(J_f(x)\bigr).
\end{equation}
JEPA-SCORE is $s_{\mathrm{vol}}$ \citep{balestriero2025gaussian}. On synthetic data, where $p(x)$ is known, we call a ranking inverted when the Spearman correlation $\rho(s_{\mathrm{vol}}, \log p) < 0$; on images, where $p(x)$ is unknown, when OOD AUROC falls below $0.5$ (Table~\ref{tab:terms}; exact definitions in Appendix~\ref{app:repro}).

\subsection{Same Input and Output Dimension: SIGReg Flattens the Densest Regions}
\label{sec:square}

We start in one dimension, where the conflict between the two loss terms can be solved exactly. Suppose views add small Gaussian noise of scale $\sigma_{\mathrm{aug}} > 0$. To leading order, two views disagree in proportion to $f'(x)^2$, so invariance penalizes the encoder's slope. With data density $p$, embedding characteristic function $\varphi_f$, $\lambda \in (0,1)$, and $t_{\max} > 0$, the population objective becomes
\begin{equation}
\label{eq:1d_main}
\mathcal{J}[f] = (1-\lambda)\,\underbrace{\frac{\sigma_{\mathrm{aug}}^2}{2}\int p(x)\,f'(x)^2\,dx}_{\text{invariance: keep slopes small}} \;+\; \lambda\,\underbrace{2\int_0^{t_{\max}} \bigl|\varphi_{f}(t) - e^{-t^2/2}\bigr|^2\, e^{-t^2/2}\,dt}_{\text{SIGReg: look Gaussian}}.
\end{equation}
We write $\eta = \frac{1-\lambda}{\lambda}\sigma_{\mathrm{aug}}^2 > 0$ for the strength of invariance relative to SIGReg, and $\rho_{\mathrm{inv}} = \eta/\sigma_{\mathrm{mode}}^2$ for the same strength measured against the standard deviation $\sigma_{\mathrm{mode}} > 0$ of a data mode, taking the sharpest component in multi-scale mixtures. Large $\rho_{\mathrm{inv}}$ means invariance dominates.

\begin{proposition}[SIGReg caps the slope by inverse density; simplified]
\label{prop:ceiling}
Let $p$ be a smooth positive density on $\mathbb{R}$, fix $\lambda \in (0,1)$ and $\sigma_{\mathrm{aug}}, t_{\max} > 0$, and let $f^*$ be a smooth stationary point of Eq.~\eqref{eq:1d_main} with $\int p\,(f^{*\prime})^2 < \infty$.\\
\emph{(1) Slope cap.} At every $x \in \mathbb{R}$,
\begin{equation}
\label{eq:slope_main}
\bigl|f^{*\prime}(x)\bigr| \;\le\; \frac{4}{\eta\,p(x)}.
\end{equation}
\emph{(2) Cliff or fold.} Take two modes $m_1 < m_2$ with disjoint intervals $[m_i - \delta, m_i + \delta]$ ($\delta > 0$, $m_1 + \delta < m_2 - \delta$) on which $p \ge p_{\mathrm{mode}} > 0$, and let $M_{\mathrm{mode}} = 4/(\eta\,p_{\mathrm{mode}})$ be the slope cap on both. If $|f^*(m_2) - f^*(m_1)| \ge \Delta > 0$ with $\Delta/(m_2-m_1) > M_{\mathrm{mode}}$, then at some point in $(m_1 + \delta, m_2 - \delta)$,
\begin{equation}
\label{eq:cliff_main}
\bigl|f^{*\prime}\bigr| \;\ge\; \frac{\Delta - 2\delta M_{\mathrm{mode}}}{m_2 - m_1 - 2\delta} \;>\; M_{\mathrm{mode}},
\end{equation}
so the encoder is steeper in the valley than anywhere on the modes.\\
\emph{(3) Collapse.} If $p$ satisfies a weighted Poincar\'e inequality ($C_{\mathrm{P}}(p) > 0$, e.g., sub-exponential tails), minimizers in the $p$-weighted Sobolev space $H^1(p)$ of finite-variance maps with $\int p\,(f')^2 < \infty$ exist and are smooth, and there are two thresholds $0 < \eta_{\mathrm{lo}} < \eta_{\mathrm{hi}}$ (Appendix~\ref{app:full}) such that every global minimizer is non-constant when $\eta < \eta_{\mathrm{lo}}$ and is the constant map $f \equiv 0$ when $\eta > \eta_{\mathrm{hi}}$.
\end{proposition}

Appendix~\ref{app:full} gives the full statement, including tighter constants; Parts~(1)--(2) hold for any batch size and when SIGReg sees noisy views.

\textbf{Where the cap comes from.} SIGReg pulls on each embedding with bounded force because its derivative with respect to $f(x)$ is uniformly bounded \citep[Theorem~4]{balestriero2025lejepa}. At a stationary point, the slope penalty must balance the total pull accumulated from one tail up to $x$, which is also bounded, giving $\eta\,p(x)\,|f^{*\prime}(x)| \le 4$ (Eq.~\eqref{eq:slope_main}).

\textbf{Why this inverts the ranking.} Exact Gaussianization $f_0 = \Phi^{-1}\circ F_p$ (with standard normal CDF $\Phi$ and data CDF $F_p$) has slope at least $\sqrt{2\pi}\,p(x)$, which \emph{grows} with density, whereas Eq.~\eqref{eq:slope_main} \emph{shrinks} with density. Once invariance exceeds a mode-dependent threshold (Appendix~\ref{app:full}), the cap wins. When modes have equal width, the main distortion is the valley cliff where few samples fall, so sample rankings change little; when a narrow, dense mode sits beside a broad, sparse one, the dense mode is flattened more and typical samples are misranked.

\textbf{What the result does not cover.} Equation~\eqref{eq:1d_main} approximates the nonlocal two-view loss when $\sigma_{\mathrm{aug}} \ll \sigma_{\mathrm{mode}}$, whereas finite-$\sigma_{\mathrm{aug}}$ views smooth steep jumps over width $O(\sigma_{\mathrm{aug}})$ without penalizing step discontinuities pointwise. Moreover, the ray-integration argument relies on one dimension: in $d = D \ge 2$, the divergence equation for $\nabla\cdot(p\nabla f_k)$ fixes only boundary flux rather than pointwise gradient norms or inter-coordinate collinearity (Appendix~\ref{app:full}), motivating our 4D experiments in Section~\ref{sec:exp_synth}.

\textbf{KL behaves differently.} Replacing SIGReg with bijective KL divergence adds a $-\log|\det J_f(x)|$ barrier (or $-\log f'(x)$ in 1D) that resists local flattening.

\begin{proposition}[KL keeps low slopes in low-density regions; simplified]
\label{prop:kl}
Replace the SIGReg term in Eq.~\eqref{eq:1d_main} by $\mathrm{KL}(f_\# p \,\|\, \mathcal{N}(0,1))$, where $f_\# p$ is the distribution of $f(X)$, $X \sim p$, and optimize over smooth increasing maps. If $p$ has a finite mean absolute value, then under a mild tail condition every smooth stationary point of finite objective satisfies \emph{(i)} $0 < f_{\mathrm{KL}}^{*\prime}(x) < \eta^{-1/2}$ everywhere, and \emph{(ii)} $f_{\mathrm{KL}}^{*\prime}(x) \approx \sqrt{\eta}\,p(x)/\tilde{M}_\eta(x)$ in deep valleys, where $\tilde{M}_\eta(x) = -\sqrt{\eta}\int_{-\infty}^x p\,f_{\mathrm{KL}}^* \in (0, \mathbb{E}_p[|X|]]$ is the accumulated tail mass, which stays strictly positive between modes.
\end{proposition}

Under bijective KL the slope therefore falls with the density in valleys, where SIGReg allows a cliff. That protection applies only to dimension-preserving invertible maps ($d = D$).

\subsection{Encoders That Reduce Dimension: Volume Shrinks Along Augmentations}
\label{sec:aniso}

All practical vision JEPAs operate in the dimension-reducing regime ($d \ll D$), where bijective input-space KL is undefined. Each embedding $z$ then corresponds to a $(D-d)$-dimensional \emph{fiber} $f^{-1}(z)$ of inputs mapped to the same point. The marginal embedding density at $z$ is the coarea fiber integral $\int_{f^{-1}(z)} p(x)\,\prod_{k} \sigma_k(J_f(x))^{-1}\,d\mathcal{H}^{D-d}(x)$, where $\mathcal{H}^{D-d}$ is the surface measure along the fiber \citep{caterini2021rectangular,balestriero2025gaussian}. Consequently, \emph{any} marginal latent distribution matcher---whether SIGReg, VICReg, or exact marginal KL on $f_\# p$---fixes only these fiber integrals and leaves local Jacobians at individual inputs underdetermined. View invariance can contract singular values along training view orbits while compensating elsewhere on the same fiber, and OOD inputs outside the training support face no invariance penalty at all (Section~\ref{sec:exp_synth}).

Which singular values shrink depends on the augmentations. For small perturbations the invariance loss is, to leading order, proportional to $\mathbb{E}\bigl[\sum_k \sigma_k^2\,\sigma_{\mathrm{aug},k}^2\bigr]$, where $\sigma_{\mathrm{aug},k}^2$ is the variance of the augmentation along the $k$-th input singular direction (Appendix~\ref{app:proof}). Directions that the augmentations move along are penalized and the others are left alone. This suggests two regimes, which Sections~\ref{sec:exp_vision} and~\ref{sec:exp_cifar} test:
\begin{itemize}
\item \emph{Small geometric jitter} can leave the leading direction mostly untouched. Inversion should then show up in the interior of the spectrum while Top-1 still ranks inputs correctly.
\item \emph{Crops and color changes} move an image a long way, across much of its class. Every singular value, including the largest, can then shrink on training-like data.
\end{itemize}

\subsection{Measuring Log-Volume in Practice}
\label{sec:measure}

Two implementation details can distort the measured log-volume, and we control for both.

\textbf{A final LayerNorm removes directions.} LayerNorm subtracts the mean of a feature vector and divides by its standard deviation. Its output therefore cannot respond to a shift of all features (one singular value is exactly zero) and barely responds to a change of scale (a second is nearly zero). Summing the logs of all $d$ singular values would be dominated by these two. For readouts taken from a single token, such as the ViT CLS token, we sum the remaining $r = d-2$. Averaging many normalized tokens, as in I-JEPA, restores the scale direction, so there $r = d-1$. Without a final LayerNorm, $r = d$. Appendices~\ref{app:full}--\ref{app:proof_body} give the derivation. Internal normalization layers also make $J_f$ inversely proportional to feature contrast; consequently, adding Gaussian input noise at test time as a heuristic Jacobian smoother suppresses Pre-LayerNorm sensitivity on low-contrast inputs and creates artificial OOD separation (Appendix~\ref{app:confounders}, Figure~\ref{fig:app_confounders}c--d).

\textbf{Random projections overestimate the volume.} Exact full-$d$ SVD \citep{balestriero2025gaussian,lu2026simple} requires $d$ VJP passes per image ($384$--$1{,}280$ on ViTs; \citealp{minority2026jepa} instead truncate via randomized SVD without $r/m$ rescaling), motivating a rescaled $m$-probe VJP sketch ($m \ll d$) along $m$ random orthonormal output directions $U$. We write the partial sum and this sketch as
\begin{equation}
\label{eq:prefix_and_vjp}
S_{1:m}(x) = \sum_{k=1}^{m} \log\sigma_k\bigl(J_f(x)\bigr), \qquad
\hat{s}_{\mathrm{VJP},m}(x) = \frac{r}{m}\sum_{j=1}^{m} \log\sigma_j\bigl(U^\top J_f(x)\bigr).
\end{equation}
Unlike stochastic Chebyshev or Lanczos trace estimators \citep{hutchinson1989stochastic,han2015large,ubaru2017fast}, $\hat{s}_{\mathrm{VJP},m}$ is biased upward on anisotropic spectra by an operator version of Jensen's inequality \citep{hansen1982jensen,bhatia1997matrix}.

\begin{proposition}[Random projections are biased upward; simplified]
\label{prop:vjp}
Let $A \succ 0$ be the $r \times r$ matrix of $J_f(x) J_f(x)^\top$ on its range, and let $U \in \mathrm{St}(r,m)$ be an $r \times m$ matrix with orthonormal columns, $1 \le m < r$. Then $\log\det(U^\top A U) \ge \mathrm{tr}(U^\top (\log A)\, U)$, with equality only if the columns of $U$ span an invariant subspace of $A$. Averaged over Haar-uniform $U \in \mathrm{St}(r,m)$, $\mathbb{E}_U[\hat{s}_{\mathrm{VJP},m}(x)] > S_{1:r}(x)$ whenever $\sigma_1 > \sigma_r$.
\end{proposition}

Drawing $U \in \mathrm{St}(d,m)$ in ambient $\mathbb{R}^d$ when $r < d$ adds a negative null-space projection offset ($\approx -1$ nat at $r=382, d=384, m=16$), which would dominate on a nearly isotropic spectrum ($\sigma_1 \approx \sigma_r$) but is overwhelmed by $+186$ to $+4{,}301$ nats of upward Jensen bias on all tested ViTs (Table~\ref{tab:app_cls_exact384}; Appendix~\ref{app:full}). A random direction mixes all singular directions, so its response is dominated by the large singular values and misses decay among the small ones; because this bias varies across inputs and can change OOD rankings, we check our main VJP-16 results against the exact \texttt{float64} sum $S_{1:r}$.

\section{Experiments}
\label{sec:experiments}

We test our predictions across four settings of increasing scale (supplementary details and full tables appear in Appendices~\ref{app:repro}--\ref{app:tables}). Section~\ref{sec:exp_synth} starts with synthetic 1D and 4D mixtures whose true density $p(x)$ is known, directly testing the slope cap, valley cliff, and KL contrast. Sections~\ref{sec:exp_vision} and~\ref{sec:exp_cifar} move to FashionMNIST under mild geometric jitter and a controlled $2\times 2$ augmentation ablation on CIFAR-10, isolating which view invariances invert the spectrum; Section~\ref{sec:exp_foundation} then audits pretrained $224^2$ Vision Transformers paired with exact \texttt{float64} SVD checks.

\subsection{Synthetic Data: Checking the Theory Against a Known Density}
\label{sec:exp_synth}

\begin{figure}[t]
\centering
\includegraphics[width=\linewidth]{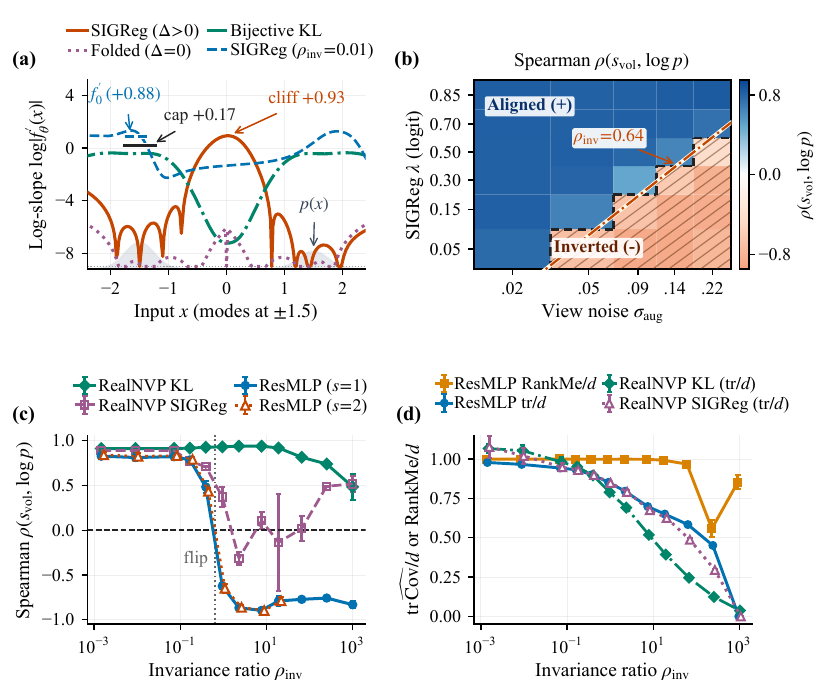}
\caption{\textbf{Synthetic data in one and four dimensions.} Invariance strength is $\rho_{\mathrm{inv}} = ((1-\lambda)/\lambda)(\sigma_{\mathrm{aug}}/\sigma_{\mathrm{mode}})^2$.
\textbf{(a)} Learned log-slopes on two equal-width modes with weights $0.6/0.4$ (gray: $p$; seed 42 shown, cliff log-slope $+0.93$). At $\rho_{\mathrm{inv}}=33.7$, SIGReg either separates the modes with a cliff between them or folds them ($-8.85$). KL stays higher on the modes ($-0.42$) than in the valley ($-7.22$). Theory caps the SIGReg log-slope at the left mode at $+0.17$, while exact Gaussianization needs at least $+0.88$. Weak invariance ($\rho_{\mathrm{inv}}=0.01$) is shown for reference; slopes are floored at $-9$.
\textbf{(b)} Correlation $\rho(s_{\mathrm{vol}}, \log p)$ in 4D as augmentation scale and $\lambda$ vary. Hatching marks inversion; the dash-dotted line is $\rho_{\mathrm{inv}}=0.64$.
\textbf{(c)} Results at two input scales ($X' = sX$, $s \in \{1,2\}$; Appendix~\ref{app:full}, Corollary~\ref{cor:scaling}), comparing ResMLP against an invertible 4D RealNVP flow (RealNVP4D in Table~\ref{tab:repro}). Replacing KL with SIGReg on RealNVP suffices to trigger inversion ($+0.94$ to $-0.31$), before bounded coupling layers relax toward the identity at $\rho_{\mathrm{inv}} \ge 249$.
\textbf{(d)} ResMLP $\mathrm{RankMe}/d$ alongside embedding variance $\mathrm{tr}\,\widehat{\mathrm{Cov}}(Z)/d$ ($\mathrm{tr}/d$) for ResMLP, RealNVP KL, and RealNVP SIGReg against $\rho_{\mathrm{inv}}$ (points jittered horizontally by $\pm 8\%$). The V-shaped $\mathrm{RankMe}/d$ rebound from $0.62$ ($\rho_{\mathrm{inv}} \approx 250$) to $0.85$ ($3.41/4$ at $\rho_{\mathrm{inv}}=999$) is an artifact of scale invariance as ResMLP variance collapses to $7.4\times 10^{-7}$, leaving nearly isotropic numerical residual noise.}
\label{fig:phase}
\end{figure}

\textbf{Two equal modes.} We train a small residual MLP on a 1D mixture of two equally wide modes, with invariance strong enough to rule out exact Gaussianization (Figure~\ref{fig:phase}a; 3 seeds). As Proposition~\ref{prop:ceiling} predicts, SIGReg flattens the modes (mean log-slope $-7.65$) and places a steep cliff between them (mean cliff log-slope $+0.96$ across 3 seeds). On an even grid, log-volume is strongly anti-correlated with log-density ($-0.88$), whereas on data samples the correlation is near zero ($-0.14 \pm 0.36$) because almost no samples fall in the valley. KL keeps both correlations positive ($+0.75$ and $+0.35$). Folding the two modes together avoids the cliff, but collapses at the same invariance strength.

\textbf{Unequal modes.} When one mode is narrow and dense and the other broad and sparse, SIGReg flattens the dense mode more strongly, dropping the sample correlation to $-0.87$ while KL stays at $+0.64$.

On a 4D Gaussian mixture with modes of different widths, SIGReg inverts the ranking once $\rho_{\mathrm{inv}}$ exceeds about $0.64$ (Figure~\ref{fig:phase}b), and rescaled inputs collapse onto a single curve against $\rho_{\mathrm{inv}}$ because the tradeoff depends on augmentation scale relative to mode width (Figure~\ref{fig:phase}c). Comparing objectives and architectures separates what triggers inversion from what controls its depth: on the same invertible RealNVP flow, replacing KL with SIGReg suffices to flip $\rho(s_{\mathrm{vol}}, \log p)$ from $+0.94$ to $-0.31$, while architectural constraints govern extreme-invariance behavior. RealNVP bottoms out at $-0.31$ and rebounds at $\rho_{\mathrm{inv}} \ge 249$ once its bounded coupling layers relax toward the identity while output scaling absorbs global contraction (Appendix~\ref{app:repro}), whereas unconstrained ResMLP reaches $-0.90$. In Figure~\ref{fig:phase}d, ResMLP's $\mathrm{RankMe}/d$ traces a V-shaped rebound from $0.62$ at $\rho_{\mathrm{inv}} \approx 250$ back to $0.85$ ($3.41/4$) at $\rho_{\mathrm{inv}}=999$: as embedding variance collapses to $\mathrm{tr}\,\widehat{\mathrm{Cov}}(Z)/d = 7.4\times 10^{-7}$, scale-invariant RankMe measures nearly isotropic numerical residual noise rather than informative spread.

Evaluating alternative regularizers across $4{\to}4$ and $8{\to}4$ reinforces the fiber distinction of Section~\ref{sec:aniso}. Nearest-neighbor KoLeo \citep{sablayrolles2019spreading} preserves volume ordering on $4{\to}4$ ($+0.912$ on RealNVP, $+0.960$ on ResMLP), where embeddings have no fiber directions to trade off, but drops to $+0.297$ when reducing an 8D spiral mixture to 4D, where VICReg ($-0.542$) and SIGReg ($-0.528$) both invert (Table~\ref{tab:app_koleo_vicreg}).

\subsection{FashionMNIST: Healthy Embeddings, Inverted Volume}
\label{sec:exp_vision}

\textbf{Setup.} We train 3-layer ConvNets (2048D flattened features, a 256D hidden layer $h_{256}$, and a 32D Gaussianized linear head $z_{32}$) on FashionMNIST using mild augmentations (horizontal flips, small rotations, shifts, rescalings, and pixel noise), and test whether log-volume ranks FashionMNIST above MNIST, KMNIST, and PatchShuf.

\begin{table}[t]
\centering
\caption{\textbf{FashionMNIST: volume is inverted where the embeddings look healthiest} (mean $\pm$ SD, 5 seeds, $d=32$, $\lambda_{\mathrm{eff}} = \lambda$, $n=1{,}000$ per split).
The first three columns give OOD AUROC of the full log-volume $S_{1:32}$ on MNIST (MN), KMNIST (KM), and PatchShuf (Shuf); the fourth uses only the largest singular value. The rest are embedding diagnostics, where $\mathrm{LP}_{2048}$ is a linear probe on the backbone. At $\lambda = 0.50$ a probe on the 32D head reaches $74.5\%$.}
\label{tab:fmnist_main}
\footnotesize
\setlength{\tabcolsep}{3.0pt}
\begin{tabular}{@{}rcccccccc@{}}
\toprule
$\lambda$ & MN $S_{1:32}$ & KM $S_{1:32}$ & Shuf $S_{1:32}$ & MN Top-1 & RankMe $\uparrow$ & $\mathrm{tr}\,\widehat{\mathrm{Cov}}/d$ & CovErr $\downarrow$ & $\mathrm{LP}_{2048} \uparrow$ \\
\midrule
0.10 & $.273{\pm}.027$ & $.265{\pm}.033$ & $.178{\pm}.022$ & $.960{\pm}.010$ & $19.60{\pm}0.24$ & $0.91{\pm}0.00$ & $.866{\pm}.015$ & $89.3{\pm}0.1$ \\
0.25 & $.237{\pm}.019$ & $.193{\pm}.015$ & $.110{\pm}.014$ & $.957{\pm}.012$ & $27.01{\pm}0.38$ & $0.93{\pm}0.00$ & $.556{\pm}.018$ & $89.1{\pm}0.2$ \\
0.50 & $.143{\pm}.045$ & $.138{\pm}.034$ & $.087{\pm}.011$ & $.927{\pm}.025$ & $31.58{\pm}0.04$ & $0.95{\pm}0.00$ & $.309{\pm}.011$ & $89.1{\pm}0.2$ \\
0.70 & $.166{\pm}.056$ & $.145{\pm}.044$ & $.100{\pm}.012$ & $.893{\pm}.026$ & $31.57{\pm}0.04$ & $0.96{\pm}0.00$ & $.319{\pm}.018$ & $88.9{\pm}0.1$ \\
0.85 & $.277{\pm}.077$ & $.187{\pm}.045$ & $.125{\pm}.017$ & $.909{\pm}.037$ & $31.55{\pm}0.05$ & $0.97{\pm}0.01$ & $.330{\pm}.019$ & $88.6{\pm}0.1$ \\
0.94 & $.586{\pm}.080$ & $.343{\pm}.042$ & $.167{\pm}.035$ & $.909{\pm}.030$ & $31.51{\pm}0.02$ & $0.99{\pm}0.01$ & $.353{\pm}.005$ & $88.3{\pm}0.1$ \\
0.98 & $.680{\pm}.039$ & $.479{\pm}.037$ & $.237{\pm}.052$ & $.840{\pm}.025$ & $31.40{\pm}0.02$ & $1.06{\pm}0.01$ & $.407{\pm}.008$ & $87.6{\pm}0.1$ \\
\bottomrule
\end{tabular}
\end{table}

\begin{figure}[t]
\centering
\includegraphics[width=\linewidth]{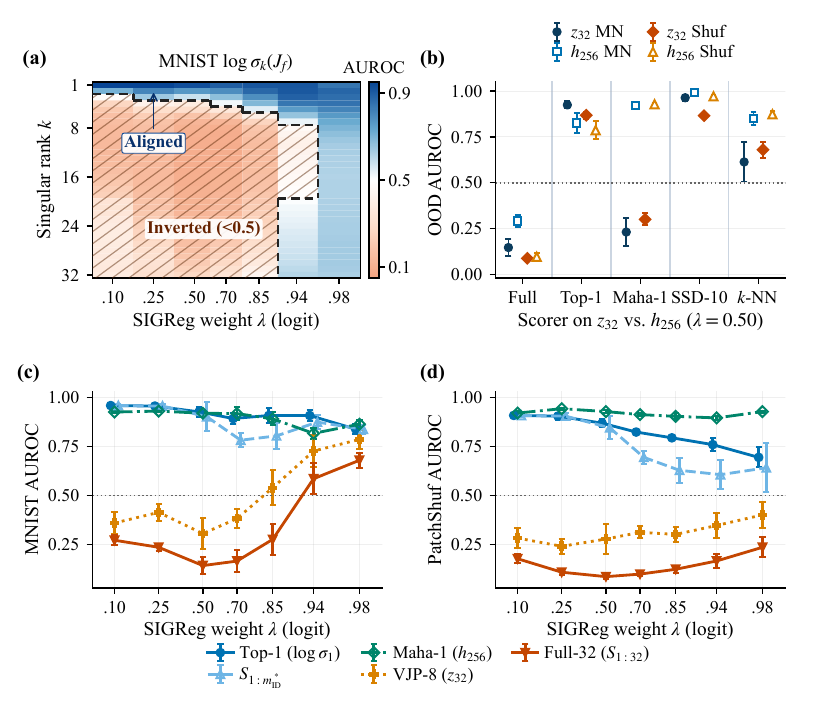}
\caption{\textbf{Which singular values invert on FashionMNIST, and how fitted detectors compare} (5 seeds).
\textbf{(a)} MNIST AUROC of each individual singular value $\log\sigma_k(J_f)$ as $\lambda$ varies. Hatching marks inversion (AUROC below $0.50$).
\textbf{(b)} AUROC of several scores on the 32D head $z_{32}$ and the 256D layer before it, $h_{256}$, at $\lambda=0.50$ ($\pm 1$ SD).
\textbf{(c--d)} Top-1, the partial sum $S_{1:m_{\mathrm{ID}}^*}$ up to the largest gap in the held-out ID spectrum ($N_{\mathrm{fit}} > 0$, effective only when mild augmentations spare leading singular values), a fitted Mahalanobis detector on $h_{256}$, VJP-8, and the full log-volume, on MNIST and PatchShuf.}
\label{fig:spectral}
\end{figure}

At $\lambda = 0.50$ (Table~\ref{tab:fmnist_main}), every standard health check passes while the log-volume score runs backwards. The head uses nearly all its dimensions (RankMe $31.58$ of $32$), reaches the lowest covariance error in the sweep ($0.309$), and supports linear probes of $74.5\%$ on the head and $89.1\%$ on the backbone. Even so, $S_{1:32}$ ranks most OOD images above ID images, scoring $0.143$ AUROC on MNIST, $0.138$ on KMNIST, and $0.087$ on PatchShuf. Averaging over 16 augmented views \citep[Eq.~4]{balestriero2025gaussian} leaves AUROC at $0.173$ or below (Table~\ref{tab:app_view_avg}), and the radial term reaches only $0.368$ on MNIST.

Because these augmentations are mild, the leading singular value survives as Section~\ref{sec:aniso} predicts: Top-1 reaches $0.927$ on MNIST and $0.870$ on PatchShuf while interior singular values invert (Figure~\ref{fig:spectral}a; Table~\ref{tab:app_fmnist_spec}). Summing up to the largest spectral drop $m_{\mathrm{ID}}^* = \arg\max_{1 \le m \le 8}(\overline{\log\sigma_m} - \overline{\log\sigma_{m+1}})$ in the held-out ID mean spectrum ($S_{1:m_{\mathrm{ID}}^*}$) likewise preserves detection across this $\lambda$ sweep (Figure~\ref{fig:spectral}c--d), although choosing $m_{\mathrm{ID}}^*$ uses held-out ID spectra ($N_{\mathrm{fit}} > 0$) and only succeeds when mild augmentations spare the leading singular values (failing under crops and color jitter in Sections~\ref{sec:exp_cifar}--\ref{sec:exp_foundation}). By contrast, an 8-direction random projection (VJP-8) mixes in inverted interior singular directions and drops below chance once $\lambda \le 0.70$.

Fitted detectors confirm that the embeddings themselves still separate ID from OOD images: clustered Mahalanobis on $\ell_2$-normalized features (Self-Supervised Outlier Detection, SSD-10; \citealp{sehwag2021ssd}) reaches $0.964$ on MNIST from the 32D head and $0.991$ from $h_{256}$. Fitting a single Gaussian to unnormalized head features (Maha-1) fails ($0.231$) because SIGReg makes the head nearly isotropic, reducing unimodal Mahalanobis distance to the radial norm (Table~\ref{tab:app_same_layer}).

\subsection{CIFAR-10: Which Augmentations Cause Inversion?}
\label{sec:exp_cifar}

\begin{figure}[!t]
\centering
\includegraphics[width=\linewidth]{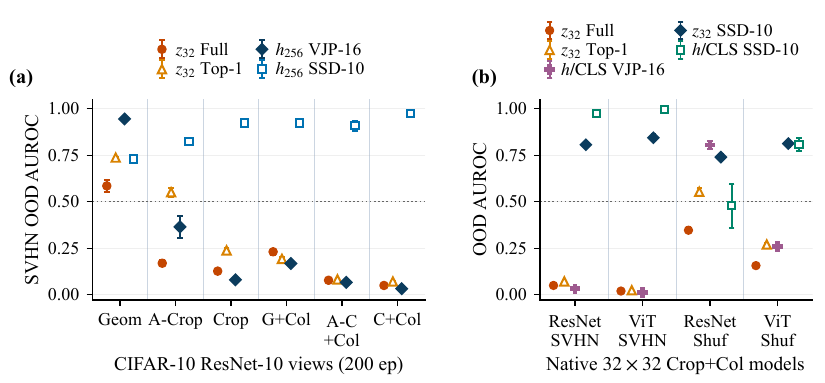}
\caption{\textbf{Augmentations decide whether volume inverts on CIFAR-10} ($\pm 1$ SD, 3 seeds; all arms share $\sigma_{\mathrm{noise}}=0.02$ pixel jitter).
\textbf{(a)} ResNet-10 across all six augmentation arms: mild geometric jitter (Geom), standard PyTorch area-uniform crops $[0.35, 1.0]$ (A-Crop, side length $\sqrt{\text{area}} \in [0.59, 1.0]$), aggressive linear-side crops $[0.35, 1.0]$ (Crop, area $[0.1225, 1.0]$), geometric jitter with color jitter (G+Col), area-uniform crops with color jitter (A-C+Col), and linear crops with color jitter (C+Col). On SVHN, Geom keeps head Top-1 ($0.737$) and backbone VJP-16 ($0.945$) above chance; A-Crop already inverts full head volume ($0.169$; Table~\ref{tab:app_cifar200}) and backbone VJP-16 ($0.365$) while leaving head Top-1 at $0.551$; and aggressive crops or color jitter (Crop, G+Col, A-C+Col, C+Col) invert all Jacobian scores while fitted SSD-10 reaches up to $0.975$.
\textbf{(b)} 32D head ($z_{32}$) and backbone ($h_{256}$ or 192D CLS) scores for the C+Col ResNet-10 and ViT-Tiny/4 on SVHN and PatchShuf.}
\label{fig:confounders}
\end{figure}

\textbf{Setup and crop controls.} We train a 200-epoch 4-stage CIFAR ResNet (ResNet-10: one residual block per stage, $32{\to}64{\to}128{\to}256$, global-pooled to $h_{256}$ before a 3-layer MLP projector to $z_{32}$) at fixed effective SIGReg weight $\lambda_{\mathrm{eff}} = 0.804$. All CIFAR-10 view arms share mild $\sigma_{\mathrm{noise}} = 0.02$ Gaussian pixel jitter while varying spatial crops and color jitter across a $2\times 2$ grid plus area-uniform crop controls (Figure~\ref{fig:confounders}a, Table~\ref{tab:app_cifar200}). With mild geometric jitter alone (Geom), SVHN is ranked above chance by full head volume ($0.585$), head Top-1 ($0.737$), and backbone VJP-16 ($0.945$). Standard PyTorch area-uniform crops $[0.35, 1.0]$ without color jitter (A-Crop, side length $\sqrt{\text{area}} \in [0.59, 1.0]$) already invert full head volume ($0.169$) and backbone VJP-16 ($0.365$) while leaving head Top-1 slightly above chance ($0.551$). Tightening crops to linear side-scale $[0.35, 1.0]$ (Crop, area $[0.1225, 1.0]$) drops head Top-1 to $0.238$, and adding color jitter inverts every Jacobian score, including G+Col ($0.192$ Top-1), C+Col ($0.071$), and area-uniform crops plus color jitter (A-C+Col, $0.082$; Table~\ref{tab:app_cifar200}).

Across these arms, the encoder with the strongest representations is also the most inverted on SVHN. Combining crops and color jitter (C+Col) yields the highest linear probes ($80.0\%$ on $h_{256}$, $75.6\%$ on $z_{32}$), RankMe $31.7$ of $32$, and covariance error $0.28$, yet full head log-volume falls to $0.050$ on SVHN and $0.296$ on CIFAR-100 while fitted SSD-10 reaches $0.975$. Unlike FashionMNIST, Top-1 inverts alongside full volume ($0.071$ on SVHN), matching Section~\ref{sec:aniso}'s prediction for broad view orbits.

Two instructive exceptions highlight the role of local architecture and orbit support. On $32\times 32$ PatchShuf, $3\times 3$ convolutions straddle the artificial $8\times 8$-pixel tile seams, lowering $h_{256}$ log-volume on shuffled images ($0.805$ AUROC) before the 32D invariance head contracts ID directions ($0.347$). Meanwhile, 3-channel grayscale MNIST stays above chance ($0.753$ head, $0.707$ backbone) because monochrome digits lie outside the color-jitter orbit.

Replacing the ConvNet with a 400-epoch ViT-Tiny/4 removes convolutional seam straddling: its $4\times 4$-pixel patches tile each $8\times 8$ PatchShuf block cleanly ($2\times 2$ patches per tile). ViT-Tiny/4 reaches $89.0\%$ linear-probe accuracy on the 192D CLS token and $86.1\%$ on the 32D head, yet head log-volume inverts across all three natural-image splits: $0.020$ on SVHN, $0.156$ on PatchShuf, and $0.196$ on CIFAR-100 (Table~\ref{tab:app_clean_vit}).

\subsection{Vision Transformers at \texorpdfstring{$224^2$}{224x224}}
\label{sec:exp_foundation}

\textbf{Pretrained checkpoints and $224^2$ controls.} Official ImageNet-1K LeJEPA checkpoints are not publicly released, so we evaluate third-party LeJEPA-S/16 and B/16 (LJ-S, LJ-B) and DINO+KoLeo ViT-S/16 (DINO-K/16) weights (\texttt{lite\_ssl}; \citealp{okaiLiteSSL}) alongside official DINO-S/16 \citep{caron2021dino}, I-JEPA-H/14 (IJ-H/14; \citealp{assran2023ijepa}), and DINOv2-S/14$^{\S}$ (Dv2-S/14$^{\S}$; \citealp{oquab2024dinov2}). None is close to an isotropic Gaussian ($\mathrm{CovErr} \ge 1.10$), testing whether inversion extends beyond idealized Gaussian targets, and the \texttt{lite\_ssl} weights used a 3-knot SIGReg grid coarse enough to permit aliasing (Appendix~\ref{app:confounders}). In addition, DINOv2's LVD-142M pretraining corpus was curated via similarity retrieval against ImageNet-22K, iNaturalist, and web data, overlapping semantically with NINCO, DTD, and iNaturalist-OOD \citep{bitterwolf2023ninco}; we mark DINOv2 with $^{\S}$ on ImageNet-1K OOD benchmarks because those splits are strictly OOD only for the ImageNet-1K-pretrained models and serve as diagnostic comparisons on DINOv2.

\begin{figure}[!t]
\centering
\includegraphics[width=\linewidth]{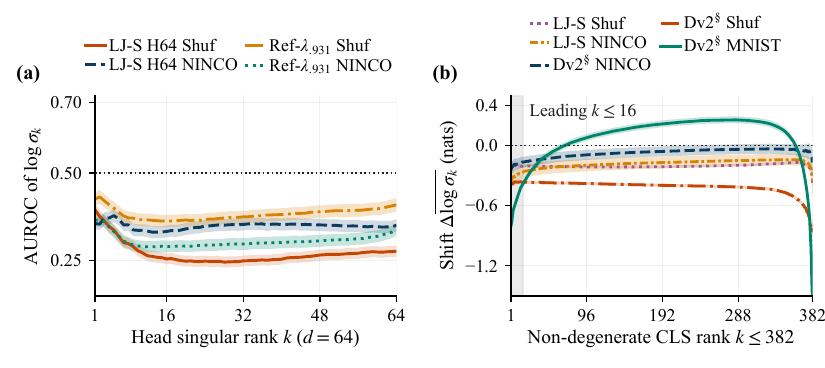}
\caption{\textbf{Where in the spectrum volume inverts on $224^2$ ViTs.}
\textbf{(a)} AUROC of each singular value of the 64D head ($n=500$). All 64 are inverted on PatchShuf and NINCO, including on the high-rank Ref-$\lambda_{.931}$ control ($\mathrm{RankMe}_{\mathrm{H64}}=57.9/64$). Shading shows analytical Hanley--McNeil test-set SE for LJ-S H64 and combines 3-seed SD with Hanley--McNeil SE in quadrature for Ref-$\lambda_{.931}$.
\textbf{(b)} LeJEPA-S/16 (LJ-S) and DINOv2-S/14$^{\S}$ (Dv2$^{\S}$) CLS tokens: mean $\log\sigma_k$ on ID images minus the mean on OOD images ($\pm 1$ SE, $n=100$, without the two directions removed by LayerNorm; the shaded band $k \le 16$ marks the leading singular directions that dominate VJP-16). Negative values mean OOD images have more volume. PatchShuf and NINCO stay negative on both; upsampled MNIST on Dv2$^{\S}$ loses volume at ranks $69$ to $360$, which 16 random projections miss.}
\label{fig:vit}
\end{figure}

To isolate recipe factors under an alias-free grid ($M=17$), we train five 3-seed LeJEPA ViT-S/16 variants on Imagenette \citep{howard2019imagenette} (Table~\ref{tab:lejepa224_ablation}). Our reference ViT-S/16 baseline (Ref-H64) matches \texttt{lejepa}'s architecture, $B=128$, $\lambda_{\mathrm{ref}}=0.02$ ($\lambda_{\mathrm{eff}}=0.723$), $S=1{,}024$, $M=17$, symmetric $2{:}6$ multi-crop loss across two $224^2$ global and six $96^2$ local views, and evaluation-folded \texttt{BatchNorm1d} projector \citep{balestriero2025lejepa}, using the vectorized GPU multi-crop augmentations documented in Appendix~\ref{app:repro}. Ref-H64 reaches $89.5\%$ CLS linear-probe accuracy, $88.2\%$ head probe accuracy, and $178.1/384$ CLS RankMe, yet its 64D head uses only $18.3/64$ effective dimensions. Remark~\ref{rem:batch_d}'s minibatch scaling (Appendix~\ref{app:full}) explains why: because \texttt{lejepa} multiplies SIGReg by minibatch size $B$, $\lambda_{\mathrm{ref}}=0.02$ yields $\lambda_{\mathrm{eff}}=0.954$ ($\lambda_{\mathrm{eff}}/(1-\lambda_{\mathrm{eff}})=20.9$) at ImageNet pretraining batch size $B=1{,}024$ and $0.839$ on a 16D head at $B=256$, whereas at $B=128$ on a 64D head it drops to $\lambda_{\mathrm{eff}}=0.723$ (ratio $2.61$), under-regularizing the 64D head. Because batch-normalized projectors can also decouple backbone and head conditioning, masking encoder collapse in some JEPAs \citep{sun2026sadl}, and multi-crop LeJEPA pulls six local crops toward an un-detached two-global-view mean, we vary projector BatchNorm, $\lambda_{\mathrm{eff}}$, and target-center stop-gradient independently in Table~\ref{tab:lejepa224_ablation}. Across all five arms, the 384D CLS backbone stays well conditioned: projector BatchNorm raises $\mathrm{RankMe}_{\mathrm{CLS}}$ from $138.5\text{--}164.2/384$ to $178.1\text{--}236.4/384$ while keeping CLS probes at $88.0\text{--}89.5\%$. Head rank, by contrast, is governed by $\lambda_{\mathrm{eff}}$, rising from $18.3\text{--}19.0/64$ at $\lambda_{\mathrm{eff}}=0.723$ to $57.9/64$ at $\lambda_{\mathrm{eff}}=0.931$ (ratio $13.5$). In Ref-$\lambda_{.931}$, BatchNorm and $\lambda_{\mathrm{eff}}=0.931$ restore both backbone rank ($236.4/384$) and 64D head conditioning ($57.9/64$, $\mathrm{CovErr}_{\mathrm{H64}} = 0.62$, $89.1\%$ probe), yet exact 64D log-volume inverts even further to $0.378$ on PatchShuf and $0.301$ on NINCO, with all $64$ singular values below chance in Figure~\ref{fig:vit}a. Removing BatchNorm at $\lambda_{\mathrm{eff}}=0.931$ (Ref-NoBN-$\lambda_{.931}$) lowers multi-crop probe accuracy to $79.1\%$ on CLS and $77.8\%$ on the head, moving AUROCs toward chance ($0.461$ and $0.468$) while keeping every seed below $0.5$. Detaching the global target center at $\lambda_{\mathrm{eff}}=0.723$ (Ref-StopGrad) lifts head rank only to $26.7/64$ at $173.3/384$ CLS RankMe, leaving PatchShuf at $0.438$ and NINCO at $0.343$.

\begin{table}[!t]
\centering
\caption{\textbf{Zero-shot log-volume vs.\ fitted detectors on $224^2$ ViTs with 10-class Imagenette ID.} OOD AUROC uses $n=500$ per split; RankMe, $\mathrm{tr}\,\widehat{\mathrm{Cov}}/d$, and CovErr use all $N = 3{,}925$ Imagenette validation images. Columns separate zero-shot log-volume ($N_{\mathrm{fit}}=0$: exact 64D SVD in Part~I, VJP-16$^{\dagger}$ in Part~II) from fitted SSD-1 and SSD-10 ($N_{\mathrm{fit}}=1{,}000$ $\ell_2$-normalized ID embeddings; Table~\ref{tab:app_l2_cluster_controls}). Bold marks the best \emph{fitted} detector above $0.5$ (with 95\% CI ties); every zero-shot Full/VJP-16 entry here lies below $0.5$ ($N_{\mathrm{fit}}=0$ feature-norm and patch-dispersion baselines appear in Table~\ref{tab:app_zeroshot_controls}). Frozen rows report bootstrap SEs, and 3-seed Ref-* rows report single-run total error $\mathrm{SE}_{\mathrm{tot}} = (\mathrm{SD}_{\mathrm{seed}}^2 + \overline{\mathrm{SE}}_{\mathrm{boot}}^2)^{1/2}$ matching single-checkpoint frozen rows (pure cross-seed SD across the shared split is in Table~\ref{tab:lejepa224_ablation}). $^{\S}$DINOv2's LVD-142M corpus overlaps NINCO semantically \citep{bitterwolf2023ninco}.}
\label{tab:foundation}
\footnotesize
\setlength{\tabcolsep}{3.6pt}
\begin{tabular}{@{}lccc@{\hspace{10pt}}lccc@{}}
\toprule
Model & RankMe & $\mathrm{tr}\,\widehat{\mathrm{Cov}}/d$ & CovErr & Model & RankMe & $\mathrm{tr}\,\widehat{\mathrm{Cov}}/d$ & CovErr \\
\midrule
LJ-S H64 & $47/64$ & $0.82$ & $1.38$ & LJ-S CLS & $244/384$ & $0.20$ & $1.12$ \\
LJ-B H64 & $45/64$ & $0.85$ & $1.51$ & LJ-B CLS & $457/768$ & $0.13$ & $1.10$ \\
Ref-H64 & $18/64$ & $0.75$ & $1.54$ & IJ-H/14 & $420/1280$ & $0.22$ & $1.27$ \\
Ref-$\lambda_{.931}$ & $58/64$ & $0.85$ & $0.62$ & DINO-S/16 & $297/384$ & $20.58$ & $64.55$ \\
Ref-NoBN-$\lambda_{.931}$ & $58/64$ & $0.79$ & $0.71$ & DINO-K/16 & $329/384$ & $7.82$ & $16.36$ \\
 & & & & Dv2-S/14$^{\S}$ & $310/384$ & $5.73$ & $16.25$ \\
\bottomrule
\end{tabular}
\vspace{4pt}

\setlength{\tabcolsep}{4.0pt}
\begin{tabular}{@{}l@{\hspace{6pt}}ccc@{\hspace{8pt}}ccc@{}}
\toprule
& \multicolumn{3}{c@{\hspace{8pt}}}{\textbf{PatchShuf ($224^2$, $\uparrow$)}} & \multicolumn{3}{c@{}}{\textbf{NINCO ($224^2$, $\uparrow$)}} \\
\cmidrule(r{8pt}){2-4} \cmidrule(l{0pt}){5-7}
& Zero-Shot & \multicolumn{2}{c@{\hspace{8pt}}}{Fitted ($N_{\mathrm{fit}}{=}1{,}000$)} & Zero-Shot & \multicolumn{2}{c@{}}{Fitted ($N_{\mathrm{fit}}{=}1{,}000$)} \\
\cmidrule(r{4pt}){2-2} \cmidrule(l{2pt}r{8pt}){3-4} \cmidrule(l{0pt}r{4pt}){5-5} \cmidrule(l{2pt}){6-7}
Model & Full/VJP-16 & SSD-1 & SSD-10 & Full/VJP-16 & SSD-1 & SSD-10 \\
\midrule
\multicolumn{7}{@{}l}{\emph{Part I: Exact 64D log-volume ($N_{\mathrm{fit}}=0$) vs.\ fitted SSD ($N_{\mathrm{fit}}=1{,}000$)}} \\
LJ-S H64 & $.260{\pm}.016$ & $.566{\pm}.018$ & $\mathbf{.680{\pm}.017}$ & $.345{\pm}.017$ & $\mathbf{.957{\pm}.006}$ & $.937{\pm}.007$ \\
LJ-B H64 & $.228{\pm}.015$ & $.576{\pm}.018$ & $\mathbf{.672{\pm}.017}$ & $.287{\pm}.016$ & $\mathbf{.956{\pm}.006}$ & $.939{\pm}.007$ \\
Ref-H64 & $.425{\pm}.018$ & $.490{\pm}.019$ & $\mathbf{.642{\pm}.017}$ & $.324{\pm}.020$ & $.562{\pm}.020$ & $\mathbf{.796{\pm}.015}$ \\
Ref-$\lambda_{.931}$ & $.378{\pm}.018$ & $.528{\pm}.019$ & $\mathbf{.647{\pm}.017}$ & $.301{\pm}.016$ & $.650{\pm}.019$ & $\mathbf{.747{\pm}.017}$ \\
Ref-NoBN-$\lambda_{.931}$ & $.461{\pm}.019$ & $\mathbf{.530{\pm}.019}$ & $\mathbf{.558{\pm}.019}$ & $.468{\pm}.018$ & $\mathbf{.660{\pm}.018}$ & $\mathbf{.650{\pm}.018}$ \\
\midrule
\multicolumn{7}{@{}l}{\emph{Part II: Sketched log-volume VJP-16 ($m = 16 \ll d$, $N_{\mathrm{fit}}=0$) vs.\ fitted SSD ($N_{\mathrm{fit}}=1{,}000$)}} \\
LJ-S CLS & $.362{\pm}.017^{\dagger}$ & $.755{\pm}.015$ & $\mathbf{.783{\pm}.015}$ & $.367{\pm}.017^{\dagger}$ & $\mathbf{.965{\pm}.005}$ & $.937{\pm}.007$ \\
LJ-B CLS & $.296{\pm}.016^{\dagger}$ & $\mathbf{.853{\pm}.012}$ & $\mathbf{.857{\pm}.013}$ & $.317{\pm}.017^{\dagger}$ & $\mathbf{.969{\pm}.005}$ & $.945{\pm}.007$ \\
IJ-H/14 & $.441{\pm}.018^{\dagger}$ & $\mathbf{.754{\pm}.015}$ & $\mathbf{.758{\pm}.016}$ & $.417{\pm}.018^{\dagger}$ & $\mathbf{.970{\pm}.005}$ & $.925{\pm}.008$ \\
DINO-S/16 & $.282{\pm}.016^{\dagger}$ & $.768{\pm}.015$ & $\mathbf{.792{\pm}.014}$ & $.258{\pm}.016^{\dagger}$ & $\mathbf{.992{\pm}.002}$ & $.977{\pm}.004$ \\
DINO-K/16 & $.398{\pm}.018^{\dagger}$ & $\mathbf{.779{\pm}.014}$ & $.680{\pm}.017$ & $.350{\pm}.017^{\dagger}$ & $\mathbf{.991{\pm}.002}$ & $.923{\pm}.008$ \\
Dv2-S/14$^{\S}$ & $.217{\pm}.014^{\dagger}$ & $.718{\pm}.016$ & $\mathbf{.767{\pm}.015}$ & $.385{\pm}.018^{\dagger}$ & $\mathbf{.988{\pm}.003}$ & $.975{\pm}.004$ \\
\bottomrule
\end{tabular}
\end{table}

\begin{table}[!t]
\centering
\caption{\textbf{Single-factor ablations on $224^2$ Imagenette LeJEPA ViT-S/16} (mean $\pm$ SD across 3 seeds, 200 epochs, $B=128$, $M=17$, $N=3{,}925$ validation diagnostics, $n=500$ OOD AUROC). All runs share our reference ViT-S/16 baseline recipe (Ref-H64; GPU multi-crop details in Appendix~\ref{app:repro}) except for projector BatchNorm (BN), effective SIGReg weight $\lambda_{\mathrm{eff}}$, or a stop-gradient on the two-global-view target mean (SG). Part~B reports 64D head covariance error and exact 64D log-volume OOD AUROC ($S_{1:64}$).}
\label{tab:lejepa224_ablation}
\footnotesize
\setlength{\tabcolsep}{3.6pt}
\begin{tabular}{@{}lccc cccc@{}}
\toprule
Part A: Model & BN & $\lambda_{\mathrm{eff}}$ & SG & $\mathrm{LP}_{\mathrm{CLS}}$ & $\mathrm{LP}_{\mathrm{H64}}$ & $\mathrm{RankMe}_{\mathrm{CLS}}$ ($/384$) & $\mathrm{RankMe}_{\mathrm{H64}}$ ($/64$) \\
\midrule
Ref-H64 & Yes & $0.723$ & No & $89.5{\pm}0.6$ & $88.2{\pm}0.2$ & $178.1{\pm}1.7$ & $18.3{\pm}0.1$ \\
Ref-NoBN & No & $0.723$ & No & $85.3{\pm}0.2$ & $84.2{\pm}0.1$ & $164.2{\pm}1.0$ & $19.0{\pm}0.0$ \\
Ref-$\lambda_{.931}$ & Yes & $0.931$ & No & $88.0{\pm}0.3$ & $89.1{\pm}0.4$ & $236.4{\pm}1.1$ & $57.9{\pm}0.2$ \\
Ref-NoBN-$\lambda_{.931}$ & No & $0.931$ & No & $79.1{\pm}0.5$ & $77.8{\pm}0.4$ & $138.5{\pm}3.6$ & $57.9{\pm}0.1$ \\
Ref-StopGrad & Yes & $0.723$ & Yes & $88.3{\pm}0.3$ & $86.7{\pm}0.1$ & $173.3{\pm}3.5$ & $26.7{\pm}0.9$ \\
\bottomrule
\end{tabular}
\vspace{4pt}

\setlength{\tabcolsep}{7.0pt}
\begin{tabular}{@{}lc ccc@{}}
\toprule
Part B: Model & $\mathrm{CovErr}_{\mathrm{H64}}$ $\downarrow$ & PatchShuf ($S_{1:64}$) & NINCO ($S_{1:64}$) & DTD ($S_{1:64}$) \\
\midrule
Ref-H64 & $1.54{\pm}0.01$ & $.425{\pm}.004$ & $.324{\pm}.011$ & $.464{\pm}.011$ \\
Ref-NoBN & $1.48{\pm}0.01$ & $.463{\pm}.005$ & $.359{\pm}.016$ & $.491{\pm}.021$ \\
Ref-$\lambda_{.931}$ & $0.62{\pm}0.00$ & $.378{\pm}.002$ & $.301{\pm}.002$ & $.466{\pm}.003$ \\
Ref-NoBN-$\lambda_{.931}$ & $0.71{\pm}0.01$ & $.461{\pm}.004$ & $.468{\pm}.003$ & $.614{\pm}.008$ \\
Ref-StopGrad & $1.42{\pm}0.03$ & $.438{\pm}.009$ & $.343{\pm}.025$ & $.523{\pm}.021$ \\
\bottomrule
\end{tabular}
\end{table}

\begin{table}[!t]
\centering
\caption{\textbf{Native 1,000-class ImageNet-1K ID vs.\ NINCO OOD AUROC} ($n_{\mathrm{ID}}=1{,}000$, $n_{\mathrm{OOD}}=500$, $2{,}000$-bootstrap SEs; full controls in Table~\ref{tab:app_imagenet1k_controls}). Bold marks the best score above $0.5$ independently within Zero-Shot ($N_{\mathrm{fit}}=0$) and within Fitted ($N_{\mathrm{fit}}=45{,}000$ $\ell_2$-normalized ID embeddings), with ties within $2\,\mathrm{SE}$ of the group best. Zero-shot columns compare exact 64D or VJP-16 ($^{\dagger}$) log-volume against radial norm $s_{\mathrm{rad}}$, positive pre-LayerNorm Euclidean norm $+\|h_{\mathrm{pre}}(x)\|_2$ (larger ID norms score higher), and spatial Patch Dispersion ($1 - c(x)$, one minus mean patch-token cosine similarity to the image mean; Appendix~\ref{app:repro}); --- marks N/A on 64D MLP heads, which have no pre-LN or patch tokens. $^{\S}$Diagnostic comparison under LVD-142M overlap.}
\label{tab:in1k_main}
\footnotesize
\setlength{\tabcolsep}{3.0pt}
\begin{tabular}{@{}l@{\hspace{5pt}}cccc@{\hspace{7pt}}ccc@{}}
\toprule
& \multicolumn{4}{c@{\hspace{7pt}}}{\textbf{Zero-Shot ($N_{\mathrm{fit}}=0$)}} & \multicolumn{3}{c@{}}{\textbf{Fitted ($N_{\mathrm{fit}}=45{,}000$)}} \\
\cmidrule(r{7pt}){2-5} \cmidrule(l{0pt}){6-8}
Model & Full/VJP-16 & $s_{\mathrm{rad}}$ & $+\|h_{\mathrm{pre}}\|_2$ & Patch Disp. & SSD-10 & SSD-100 & Deep $k$-NN \\
\midrule
LJ-S H64 & $.362{\pm}.015$ & $.404{\pm}.015$ & --- & --- & $.511{\pm}.017$ & $\mathbf{.600{\pm}.015}$ & $.531{\pm}.016$ \\
LJ-B H64 & $.319{\pm}.014$ & $.372{\pm}.015$ & --- & --- & $.519{\pm}.017$ & $\mathbf{.640{\pm}.015}$ & $.566{\pm}.016$ \\
LJ-S CLS & $.407{\pm}.016^{\dagger}$ & $.505{\pm}.015$ & $\mathbf{.657{\pm}.015}$ & $.616{\pm}.016$ & $.596{\pm}.016$ & $\mathbf{.642{\pm}.015}$ & $.559{\pm}.015$ \\
LJ-B CLS & $.371{\pm}.015^{\dagger}$ & $.433{\pm}.016$ & $\mathbf{.712{\pm}.014}$ & $.608{\pm}.016$ & $.662{\pm}.015$ & $\mathbf{.711{\pm}.014}$ & $.580{\pm}.015$ \\
IJ-H/14 & $.450{\pm}.016^{\dagger}$ & $.651{\pm}.015$ & $\mathbf{.850{\pm}.010}$ & $.669{\pm}.015$ & $.375{\pm}.015$ & $.490{\pm}.016$ & $.370{\pm}.015$ \\
DINO-S/16 & $.376{\pm}.015^{\dagger}$ & $.535{\pm}.016$ & $\mathbf{.661{\pm}.014}$ & $.609{\pm}.015$ & $.661{\pm}.014$ & $.645{\pm}.014$ & $\mathbf{.717{\pm}.013}$ \\
DINO-K/16 & $.432{\pm}.016^{\dagger}$ & $.377{\pm}.015$ & $.587{\pm}.015$ & $\mathbf{.648{\pm}.015}$ & $.527{\pm}.015$ & $.557{\pm}.015$ & $\mathbf{.636{\pm}.015}$ \\
Dv2-S/14$^{\S}$ & $.427{\pm}.016^{\dagger}$ & $.504{\pm}.015$ & $.421{\pm}.016$ & $\mathbf{.708{\pm}.014}$ & $\mathbf{.777{\pm}.013}$ & $\mathbf{.755{\pm}.013}$ & $\mathbf{.769{\pm}.013}$ \\
\bottomrule
\end{tabular}
\end{table}

Every model in Tables~\ref{tab:foundation}--\ref{tab:in1k_main} scores below chance on both $4\times 4$-tile ($56^2$-px) PatchShuf and NINCO, a curated 64-class benchmark free of ImageNet-1K class overlap \citep{bitterwolf2023ninco}: AUROC spans $0.217$ to $0.468$, and token-aligned $7\times 7$ ($32^2$-px) PatchShuf tiles give matching results (Table~\ref{tab:app_grid7}). Farther from the training distribution, four of six pretrained backbones rank textures (DTD; \citealp{cimpoi2014describing}) clearly above chance, with LJ-S CLS at chance ($0.503 \pm 0.019$), and five of six do so for unrelated species (iNaturalist-OOD; \citealp{huang2021mos}); see Parts~A--B of Table~\ref{tab:app_foundation_full}.

Recomputing exact \texttt{float64} log-volume $S_{1:r}$ on 100 images per split (Table~\ref{tab:app_cls_exact384}) rules out sketch bias as the source of this inversion: every post-LayerNorm readout stays inverted on PatchShuf and NINCO ($0.157$ to $0.428$), and pre-LayerNorm features invert on all splits except DINO+KoLeo on PatchShuf ($0.505$). Notably, I-JEPA-H/14 conditions its predictor on target block positional masks without color jitter or unconditioned view collapse, so its exact-SVD inversion ($0.298$ on PatchShuf and $0.324$ on NINCO) points to cross-patch predictability contracting variations across coherent ID object patches rather than the unconditioned two-view Dirichlet mechanism of Sections~\ref{sec:square}--\ref{sec:aniso}. On other distributions, VJP-16 introduces false inversions of its own: on DINOv2-S/14$^{\S}$, upsampled MNIST rises from $0.145$ under VJP-16 to $0.627$ under exact SVD because 16 random projections miss singular-value decay across ranks $69$ to $360$ (Figure~\ref{fig:vit}b), and $98^2$ ($7\times 7$-patch) CIFAR-10 vs.\ SVHN rises from $0.482$ to $0.816$ (Appendix~\ref{app:confounders}).

\textbf{1,000-class ImageNet-1K support and mean-pooled patch norms.} Tables~\ref{tab:foundation} and~\ref{tab:in1k_main} test two complementary ID regimes: Table~\ref{tab:foundation} treats 10-class Imagenette as ID to align the pretrained ViTs with our Imagenette-trained Ref controls, whereas Table~\ref{tab:in1k_main} evaluates all 1,000 ImageNet-1K validation classes as ID ($N_{\mathrm{fit}}=45{,}000$, $n_{\mathrm{ID}}=1{,}000$). Across all 1,000 classes, log-volume remains inverted on NINCO ($0.319$ to $0.450$). Simple derivative-free zero-shot scores ($N_{\mathrm{fit}}=0$; Tables~\ref{tab:in1k_main} and~\ref{tab:app_zeroshot_controls}) avoid inversion on most backbones. Ranking larger pre-LayerNorm feature norms $+\|h_{\mathrm{pre}}(x)\|_2$ higher \citep{das2026lejepa} beats chance on $5$ of $6$ backbones on ImageNet-1K NINCO ($0.587\text{--}0.850$, dropping to $0.421$ on DINOv2-S/14$^{\S}$) and on all $8$ models on Imagenette PatchShuf. Spatial Patch Dispersion $1 - c(x)$ (Appendix~\ref{app:repro}) beats chance on every NINCO split ($0.608\text{--}0.708$), though tile shuffling makes it unreliable on PatchShuf ($0.200\text{--}0.695$). Among fitted detectors on 1,000 classes, 10 clusters under-resolve the ID modes ($0.511\text{--}0.527$ on three readouts), whereas SSD-100 or Deep $k$-NN recovers $0.531\text{--}0.717$ across the single-token ImageNet-1K LeJEPA and DINO readouts, and $0.755\text{--}0.777$ on DINOv2-S/14$^{\S}$. Mean-pooled I-JEPA-H/14 ($z = \frac{1}{T}\sum_t \mathrm{LN}(h_t)$) behaves differently because spatial agreement across normalized patch tokens is carried in the norm $\|z\|_2$: zero-shot $s_{\mathrm{rad}}$ ($0.651$), Patch Dispersion ($0.669$), and $+\|h_{\mathrm{pre}}\|_2$ ($0.850$) all exceed chance, whereas projecting $z \mapsto z/\|z\|_2$ inside SSD and cosine $k$-NN discards that norm and leaves every $\ell_2$-normalized fitted score below chance ($0.337\text{--}0.490$; Table~\ref{tab:app_imagenet1k_controls}).

\section{Related Work}

\textbf{Gaussianized JEPAs and what their optima guarantee.}
Joint-embedding methods prevent collapse with variance and covariance penalties \citep{zbontar2021barlow,bardes2022vicreg}, masked patch prediction following \citet{zhou2022ibot} in I-JEPA and DINOv2 \citep{assran2023ijepa,oquab2024dinov2}, or target-distribution matching, and are usually monitored via singular spectra \citep{jing2022collapse}, RankMe \citep{garrido2023rankme}, or intrinsic dimension \citep{facco2017twonn}. \citet{balestriero2025gaussian} introduced JEPA-SCORE both as a view average and as the single-image log-volume studied here; it has since been used for minority-sample guidance and cross-model alignment \citep{minority2026jepa,balestriero2026platonic}, alongside Gaussian-targeted objectives \citep{balestriero2025lejepa,zimmermann2025kerjepa,domb2026normal}. Recent theory asks when such models recover latent variables \citep{klindt2026world}, compares spherical and Gaussian geometry \citep{nicollier2026beyond}, or shows that optimal Gaussianized JEPAs can keep nuisances or drop task-relevant features \citep{xu2026good,chen2026why}. \citet{chen2026why} also derives the finite-batch bias and grid periodicity of the Epps--Pulley loss to bound classification risk. We study the encoder's log-volume instead: its slope cap, the contrast with KL, and the resulting OOD ranking, complementing analyses of alignment--isotropy tradeoffs \citep{das2026lejepa} and encoder collapse masked behind batch-normalized projectors \citep{sun2026sadl}.

\textbf{When likelihoods fail at OOD detection.}
Normalizing flows trained with exact likelihood \citep{dinh2017density} can assign higher likelihood to smooth datasets such as SVHN than to CIFAR-10 \citep{nalisnick2019deep,serra2020input}, even though typical data concentrate near the $\sqrt{d}$ shell \citep{nalisnick2019typicality,morningstar2021density}. When $d < D$, matching the embedding distribution leaves volume at individual inputs undetermined \citep{caterini2021rectangular,lelan2021perfect,loaizaganem2022manifold,kamkari2024geometric}. \citet{lu2026simple} show that trained generative and self-supervised networks assign higher Jacobian or likelihood scores to low-complexity inputs across objectives and estimators, even when trained on a single complex sample, whereas untrained Transformer and autoregressive initializations do not; they also note resolution sensitivity on upsampled CIFAR-10. We complement their cross-family study by varying only the augmentations or $\lambda$ at a fixed architecture and dataset, and by testing on histogram-preserving PatchShuf images whose tile seams add high-frequency detail rather than simplifying the input.

\textbf{Estimating log-determinants, and OOD baselines.}
Numerical linear algebra estimates log-determinants with trace probes combined with Chebyshev expansions or Lanczos quadrature \citep{hutchinson1989stochastic,han2015large,ubaru2017fast}, avoiding the projection bias of Proposition~\ref{prop:vjp}. For detection we compare with Mahalanobis variants \citep{lee2018simple,ren2021simple}, clustered Mahalanobis on self-supervised features \citep{sehwag2021ssd}, and deep nearest neighbors \citep{sun2022out} across near- and far-OOD benchmarks \citep{bitterwolf2023ninco,huang2021mos,cimpoi2014describing}.

\section{Discussion and Conclusion}
\label{sec:limitations}

An encoder can have full rank, near-identity covariance, and accurate linear probes while its log-volume ranks inputs backwards: those diagnostics summarize the embedding cloud globally, whereas invariance acts on the Jacobian at individual inputs. In dimension-preserving maps ($d = D$), SIGReg's bounded gradient lets invariance flatten the densest regions most; in dimension-reducing encoders ($d \ll D$), crops and color changes shrink the Jacobian along training view orbits while marginal distribution matching fixes only fiber integrals. Across $224^2$ Vision Transformers, shuffled and semantically close images therefore score above ID images, while unrelated textures and species further from the training orbits are ranked correctly by most backbones.

\subsection{Limitations}

\begin{enumerate}
\item \textbf{Pretrained weights and $224^2$ multi-crop approximations.} Official ImageNet-1K LeJEPA checkpoints are not publicly released, so our 1,000-class LeJEPA evaluations rely on third-party \texttt{lite\_ssl} weights trained on a coarse SIGReg grid. Conversely, our alias-free ($M=17$) 3-seed single-factor ablations train ViT-S/16 for 200 epochs on 10-class Imagenette using the vectorized GPU multi-crop approximations in Appendix~\ref{app:repro} rather than aspect-preserving \texttt{torchvision} \texttt{RandomResizedCrop(antialias=True)} and $23\times 23$ Gaussian blur on full ImageNet-1K.
\item \textbf{Theory scope.} Proposition~\ref{prop:ceiling} analyzes smooth stationary points of the 1D local surrogate Eq.~\eqref{eq:1d_main} and derives Poincar\'e collapse thresholds for clean inputs, leaving nonlocal finite-view bounds on Eq.~\eqref{eq:lejepa} and pointwise volume bounds in $d = D \ge 2$ open (Appendix~\ref{app:full}). Extending the theory to quantitative contraction rates for discrete multi-crop orbits in $d \ll D$ and to target-conditioned masked predictors such as I-JEPA likewise remains open.
\item \textbf{Unbiased log-determinant estimators.} We audit single VJP-16 sketches against exact \texttt{float64} SVD on $n=100$ subsets rather than benchmarking matched-matvec Stochastic Lanczos Quadrature \citep{ubaru2017fast} or Chebyshev trace estimators \citep{han2015large} restricted to active post-LayerNorm subspaces.
\item \textbf{Downstream minority-sample guidance and token permutations.} Our experiments test OOD and density ranking directly rather than measuring whether $-\nabla_x s_{\mathrm{vol}}(x)$ misdirects generative minority-sample guidance \citep{minority2026jepa}. In addition, we evaluate Monte Carlo view-averaged scoring \citep[Theorem~1]{balestriero2025gaussian} on 32D and 64D heads only, and leave permuting all $14\times 14$ single $16\times 16$-pixel patch tokens on ViT-S/16 to future work.
\end{enumerate}

\subsection{Practical Recommendations}

\begin{itemize}
\item \textbf{Test the ranking directly.} Before using a Jacobian-based score, check that it places clean ID data above PatchShuf versions of the same images; rank, covariance, and probe accuracy do not certify this ordering.
\item \textbf{Count only the active singular values.} After a final LayerNorm, use $S_{1:(d-2)}$ for single-token readouts and $S_{1:(d-1)}$ for mean-pooled ones, and do not add Gaussian input noise to smooth the Jacobian: on Pre-LN ViTs, noise floors low-contrast patch variance and creates spurious OOD separation (Appendix~\ref{app:confounders}).
\item \textbf{Train SIGReg with a fine enough grid.} Use at least $M = 17$ quadrature points on $[0, t_{\max}]$ at $t_{\max}=3$ (Appendix~\ref{app:confounders}), scale gradient clipping and AdamW $\epsilon$ with $c_B$ under minibatch-multiplied SIGReg (Appendix~\ref{app:full}, Remark~\ref{rem:batch_d}), and evaluate RankMe, CovErr, and total variance on $N > d$ samples so sample count does not cap rank.
\item \textbf{Match feature-space alternatives to the readout geometry.} On single-token CLS and projector readouts, fitted clustered Mahalanobis (SSD, with $K$ scaled to resolve ID modes) or shared-covariance SSD (Tied-SSD; Appendix~\ref{app:repro}) and Deep $k$-NN when $N_{\mathrm{fit}}/K \lesssim d$ provide strong derivative-free alternatives when ID features are available. On mean-pooled patch readouts such as I-JEPA, however, $\ell_2$ normalization discards patch-agreement norm and can invert fitted scores (Table~\ref{tab:in1k_main}), so unnormalized feature norms ($+\|h_{\mathrm{pre}}\|_2$, $s_{\mathrm{rad}}$) or spatial patch dispersion should be checked alongside fitted detectors.
\end{itemize}

\clearpage
\subsection*{AI use statement}
Generative AI assistants (Gemini, Kimi, and Claude) assisted with software engineering, experiment scripting, derivation cross-checks, Lean~4 proof authoring, plotting code, and prose editing. All AI-assisted outputs, analytical proofs, Lean~4 theorems (checked by the Lean \texttt{v4.37.1} kernel), unit tests, BibTeX entries, and result tables were verified by the authors, who take full responsibility for the work.

\subsection*{Ethics statement}
This work uses only public, non-sensitive academic benchmarks (synthetic mixtures, FashionMNIST, MNIST, KMNIST, CIFAR-10, CIFAR-100, SVHN, Imagenette, ImageNet-1K validation, NINCO, DTD, and iNaturalist-OOD) and publicly released Vision Transformer checkpoints (third-party \texttt{lite\_ssl} LeJEPA and DINO; Meta I-JEPA and DINOv2). It involves no human subjects, private data, or dual-use hazards, and characterizing failure modes of self-supervised OOD scores supports safer deployment in reliability-critical settings.

\subsection*{Reproducibility statement}
\ificlrfinal
Source code, unit tests, figure scripts, deterministic TSV result files, and Lean~4 formal proofs in \path{lean/} are available at \url{https://github.com/cango91/beyond-full-rank}. Analytical proofs appear in Appendix~\ref{app:proof}; architectures, schedules, explicit random seeds, and split protocols appear in Appendix~\ref{app:repro}; additional experimental notes appear in Appendix~\ref{app:detail}; quadrature, normalization, and noise controls appear in Appendix~\ref{app:confounders}; complete result tables appear in Appendix~\ref{app:tables}; and the Lean~4 theorem index appears in Appendix~\ref{app:lean}.
\else
All experiment and figure scripts in \path{scripts/}, library modules in \path{src/jepa_score/}, unit tests in \path{tests/}, deterministic TSV result files in \path{results/}, and machine-checked Lean~4 proofs in \path{lean/} are included in the anonymized supplementary archive. Analytical proofs appear in Appendix~\ref{app:proof}; architectures, schedules, explicit random seeds, and split protocols appear in Appendix~\ref{app:repro}; additional experimental notes appear in Appendix~\ref{app:detail}; quadrature, normalization, and noise controls appear in Appendix~\ref{app:confounders}; complete result tables appear in Appendix~\ref{app:tables}; and the Lean~4 theorem index appears in Appendix~\ref{app:lean}.
\fi

{\raggedright
\bibliography{references}
\bibliographystyle{iclr2027_conference}
}

\clearpage
\appendix
\raggedbottom
\emergencystretch=2.5em

\section{Full Statements and Proofs for Section~\ref{sec:theory}}
\label{app:proof}

\subsection{Full Statements and Technical Remarks}
\label{app:full}

Section~\ref{sec:theory} states Propositions~\ref{prop:ceiling}--\ref{prop:vjp} in simplified form; here we give the full statements proved below and formalized in Appendix~\ref{app:lean}. Setting $B = \infty$ and $q = p$ recovers the main-text formulas: Eqs.~\eqref{eq:slope_main} and~\eqref{eq:cliff_main} follow from Eqs.~\eqref{eq:slope_bound} and~\eqref{eq:valley_cliff} because $\min(F_q, 1-F_q) \le \frac{1}{2}$ and $1 - \frac{1}{2B} \le 1$, so both bounds also hold for finite $B$ and noisy views. Likewise, Part~(3) sets $\eta_{\mathrm{lo}} = 4C_{t_{\max}}/C_{\mathrm{P}}(p) > 0$ and $\eta_{\mathrm{hi}} = 4\tilde{C}_{t_{\max}}/C_{\mathrm{P}}(p) > \eta_{\mathrm{lo}}$ for every $t_{\max} > 0$.

\paragraph{Local view expansion.}
For local isotropic views $x^{(v)} = x + \epsilon^{(v)}$ ($\epsilon^{(v)} \sim \mathcal{N}(0, \sigma_{\mathrm{aug}}^2 I_D)$, $V = 2$) and smooth $f$ with bounded fourth derivatives, Taylor expansion gives $\mathcal{L}_{\mathrm{pred}}(f) = \frac{\sigma_{\mathrm{aug}}^2}{2 d}\,\mathbb{E}_{p}[\|J_f(x)\|_F^2] + O(\sigma_{\mathrm{aug}}^4)$, and conditional variance imposes the same Dirichlet floor on any unconditioned view predictor $r(z)$ that receives no target-view or positional mask input (this does not cover target-conditioned masked predictors such as I-JEPA).
Because exact Gaussianization $f_0 = \Phi^{-1} \circ F_p$ on a mode of width $\sigma_{\mathrm{mode}}$ satisfies $|f_0^{(k)}| \asymp \sigma_{\mathrm{mode}}^{-k}$, this local regime holds when $\sigma_{\mathrm{aug}} / \sigma_{\mathrm{mode}} \ll 1$ and is governed by $\eta \equiv \frac{1-\lambda}{\lambda}\sigma_{\mathrm{aug}}^2$ and $\rho_{\mathrm{inv}} \equiv \eta / \sigma_{\mathrm{mode}}^2$.

\begin{fullceiling}
Let $p, q$ be smooth positive densities on $\mathbb{R}$ ($q \in \{p,\, p * \mathcal{N}(0, \sigma_{\mathrm{aug}}^2)\}$) with CDF $F_q$, and let $H^1(p)$ be the $p$-weighted Sobolev space with Poincar\'e constant $C_{\mathrm{P}}(p) > 0$. With $w(t) = \varphi_0(t) = e^{-t^2/2}$, let $C_{t_{\max}}^{(B)} = C_{t_{\max}} - \frac{1}{B}\tilde{C}_{t_{\max}}$ and $\tilde{C}_{t_{\max}}^{(B)} = (1 - \frac{1}{B})\tilde{C}_{t_{\max}}$ denote the weighted second-moment integrals $C_{t_{\max}} = \int_0^{t_{\max}} t^2 w(t)(1-\varphi_0(t))\,dt$ and $\tilde{C}_{t_{\max}} = \int_0^{t_{\max}} t^2 w(t)\,dt$. For $\lambda \in (0, 1)$, $\sigma_{\mathrm{aug}}, t_{\max} > 0$, $\eta = \frac{1-\lambda}{\lambda}\sigma_{\mathrm{aug}}^2$, and $B \in \mathbb{N}_{\ge 1} \cup \{\infty\}$ ($1/\infty \equiv 0$, $\mathcal{J}_{\mathrm{SIGReg}} \equiv \mathcal{J}_{\mathrm{SIGReg}}^{(\infty)}$), consider
\begin{equation}
\label{eq:1d_functional}
\mathcal{J}_{\mathrm{SIGReg}}^{(B)}[f] \!=\! \tfrac{1-\lambda}{2}\sigma_{\mathrm{aug}}^2\!\int_{\mathbb{R}}\! p\,(f')^2\,dx + 2\lambda\!\int_0^{t_{\max}}\!\!w(t)\bigl[|\varphi_{f_\# q}(t) \!-\! \varphi_0(t)|^2 \!+\! \tfrac{1}{B}(1 \!-\! |\varphi_{f_\# q}(t)|^2)\bigr]dt.
\end{equation}
\emph{(1) Exact $1/p(x)$ slope ceiling.} Every smooth stationary point $f^*$ with $\int_{\mathbb{R}} p(x)f^{*\prime}(x)^2\,dx < \infty$ satisfies, for all $x \in \mathbb{R}$,
\begin{equation}
\label{eq:slope_bound}
\bigl|f^{*\prime}(x)\bigr| \;\le\; \frac{8\bigl(1 - \tfrac{1}{2B}\bigr)}{\eta}\,\frac{\min\bigl(F_q(x),\,1 - F_q(x)\bigr)}{p(x)} \;\le\; \frac{4\bigl(1 - \tfrac{1}{2B}\bigr)}{\eta\,p(x)}.
\end{equation}
\emph{(2) Valley-cliff bound.} On separated mode cores $I_1 = [m_1 - \delta, m_1 + \delta]$ and $I_2 = [m_2 - \delta, m_2 + \delta]$ ($\delta > 0$, $m_1 + \delta < m_2 - \delta$) with $p(x) \ge p_{\mathrm{mode}} > 0$, set $M_{\mathrm{mode}}^{(B)} \equiv 4(1 - \frac{1}{2B})/(\eta\,p_{\mathrm{mode}})$. If $|f^*(m_2) - f^*(m_1)| \ge \Delta > 0$ and $M_{\mathrm{mode}}^{(B)} < \Delta/(m_2 - m_1)$, some $x_{\mathrm{val}} \in (m_1 + \delta, m_2 - \delta)$ satisfies
\begin{equation}
\label{eq:valley_cliff}
\bigl|f^{*\prime}(x_{\mathrm{val}})\bigr| \;\ge\; \frac{\Delta - 2\delta\,M_{\mathrm{mode}}^{(B)}}{m_2 - m_1 - 2\delta} \;>\; M_{\mathrm{mode}}^{(B)} \;\ge\; \sup_{x \in I_1 \cup I_2}\bigl|f^{*\prime}(x)\bigr|,
\end{equation}
so avoiding a valley cliff as $M_{\mathrm{mode}}^{(B)} \to 0$ requires $\Delta \to 0$ (mode folding or collapse).\\
\emph{(3) Attainment and Poincar\'e regimes.} Global minimizers of $\mathcal{J}_{\mathrm{SIGReg}}^{(B)}$ (and its $M$-knot discretization) exist in $H^1(p)$ and are smooth. At $q = p$, constant maps are strictly suboptimal in the \emph{sufficient non-collapse regime} $\eta < 4 C_{t_{\max}}^{(B)} / C_{\mathrm{P}}(p)$ (non-empty for all $B \ge 2$, $t_{\max} \ge 2$), $f^* \equiv 0$ uniquely minimizes $\mathcal{J}_{\mathrm{SIGReg}}^{(B)}$ on $H^1(p)$ in the \emph{global-collapse regime} $\eta > 4 \tilde{C}_{t_{\max}}^{(B)} / C_{\mathrm{P}}(p)$ (and for all $\eta > 0$ at $B = 1$), and $[4 C_{t_{\max}}^{(B)} / C_{\mathrm{P}}(p),\, 4 \tilde{C}_{t_{\max}}^{(B)} / C_{\mathrm{P}}(p)]$ forms an \emph{intermediate transition band}.
\end{fullceiling}

\paragraph{Bounded gradient, and when exact Gaussianization is ruled out.}
Because the Epps--Pulley first-variation kernel $\Psi_{f,q}^{(B)}(z)$ (Eq.~\eqref{eq:ep_variation}; cf.\ bounded SIGReg gradients in \citealp[Theorem~4]{balestriero2025lejepa}) satisfies $|\Psi_{f,q}^{(B)}(z)| < 8(1 - \frac{1}{2B})$, integrating the stationary ODE from $\pm\infty$ bounds $p(x)|f^{*\prime}(x)|$ by the tail mass $\min(F_q(x), 1-F_q(x))$. Exact Gaussianization $f_0 = \Phi^{-1} \circ F_p$ ($\Psi_{f_0,p}^{(\infty)} \equiv 0$) is never stationary when $\rho_{\mathrm{inv}} > 0$, and violates $|f_0'(x_0)| \ge \sqrt{2\pi}\,p(x_0)$ once $\rho_{\mathrm{inv}} > (1 - \frac{1}{2B})c_1(x_0)$ with $c_1(x_0) = 4/(\sqrt{2\pi}\,\sigma_{\mathrm{mode}}^2 p(x_0)^2)$. For a Gaussian mixture mode $m_k$ of weight $w_k \in (0, 1)$ and width $\sigma_{\mathrm{mode}}$ ($p(m_k) \approx w_k / (\sqrt{2\pi}\sigma_{\mathrm{mode}})$), $c_1(m_k) \approx 4\sqrt{2\pi}\,w_k^{-2}$ (Figure~\ref{fig:phase}a). Symmetric folding $f_{\mathrm{fold}}(x) = g(|x|)$ maps bimodal $X$ onto $|X|$ with density $p_{|X|}$, setting $\Delta = 0$ while placing $g$ into Part~(3)'s collapse regime once $\eta > 4\tilde{C}_{t_{\max}}^{(B)} / C_{\mathrm{P}}(p_{|X|})$ at $q = p$.

\paragraph{Scope of the one-dimensional model.}
Two conditions limit Proposition~\ref{prop:ceiling}. First, Proposition~\ref{prop:ceiling} bounds smooth stationary points of the local Dirichlet surrogate ($\sigma_{\mathrm{aug}} \ll \sigma_{\mathrm{mode}}$): inside a steep valley cliff, higher derivatives grow and $\mathcal{L}_{\mathrm{pred}} \approx \frac{\sigma_{\mathrm{aug}}^2}{2d}\mathbb{E}_p[\|J_f\|_F^2]$ breaks down pointwise, whereas the exact nonlocal two-view loss in Eq.~\eqref{eq:lejepa} obeys a zero-order integral equation that smooths steep valley jumps over width $O(\sigma_{\mathrm{aug}})$ without imposing a pointwise derivative penalty on discontinuous steps (while keeping the $1/p(x)$ cap on smooth mode cores). Second, Part~(1) integrates along $\mathbb{R}$; for $d = D \ge 2$, (i) $\partial_i(p\,\partial_j f_k) - \partial_j(p\,\partial_i f_k) = (\partial_i p)(\partial_j f_k) - (\partial_j p)(\partial_i f_k)$ need not vanish for $i \ne j$, so integrating $\nabla\cdot(p\nabla f_k)$ bounds only surface-averaged normal flux rather than pointwise $\|\nabla f_k(x)\|_2$, and (ii) even bounded row norms $\|\nabla f_k(x)\|_2$ cannot prevent collinearity among $\{\nabla f_k(x)\}_{k=1}^D$ from shrinking $\sigma_D(J_f(x))$. Section~\ref{sec:exp_synth} therefore tests $d = D = 4$ directly.

\begin{fullkl}
Let $p, q > 0$ be smooth densities on $\mathbb{R}$ with finite first absolute moments, and replace the second term in Eq.~\eqref{eq:1d_functional} with $\lambda\,\mathrm{KL}(f_\# q \,\|\, \mathcal{N}(0, 1))$ over smooth maps with $f' > 0$.
Every smooth stationary point $f_{\mathrm{KL}}^*$ of finite objective obeying $\lim_{|x|\to\infty}\bigl(\eta p(x)f_{\mathrm{KL}}^{*\prime}(x) - q(x)/f_{\mathrm{KL}}^{*\prime}(x)\bigr) = 0$ satisfies
\begin{equation}
\label{eq:kl_slope_general}
f_{\mathrm{KL}}^{*\prime}(x) = \frac{2q(x)}{M_q(x) + \sqrt{M_q(x)^2 + 4\eta\,p(x)q(x)}}, \qquad M_q(x) = -\int_{-\infty}^x q(u)f_{\mathrm{KL}}^*(u)\,du > 0.
\end{equation}
At $q = p$, writing $\tilde{M}_\eta(x) = -\sqrt{\eta}\int_{-\infty}^x p(u)f_{\mathrm{KL}}^*(u)\,du \in (0, \mathbb{E}_p[|X|]]$ gives: \emph{(i)} global slope cap $0 < f_{\mathrm{KL}}^{*\prime}(x) < \eta^{-1/2}$; \emph{(ii)} on any compact $K \subset \mathbb{R}$, $f_{\mathrm{KL}}^{*\prime}(x) = \Theta(\sqrt{\eta}\,p(x)/\tilde{M}_\eta(x)) \propto p(x)$ in deep valleys ($\eta p(x) \ll \tilde{M}_\eta(x)$; non-asymptotic bounds in the proof); and \emph{(iii)} when $\mathbb{E}_p[X^2] < \infty$, $f_{\mathrm{KL}}^*$ is unique, with $f_{\mathrm{KL}}^*(x) = (\eta + \sigma^2)^{-1/2}x$ on $\mathcal{N}(0, \sigma^2)$ and $f_{\mathrm{KL}}^{*\prime}(x) \to \eta^{-1/2}$ as $|x| \to \infty$ for $p(x) \propto e^{-x^4}$.
\end{fullkl}

\paragraph{Rank after a terminal LayerNorm.}
Linear heads and pre-LayerNorm features have generic rank $r = d$ and active volume $S_{1:d}$. By contrast, $\mathrm{LayerNorm}(d, \epsilon)$ maps $h \mapsto \gamma \odot \hat{h} + \beta$ ($\gamma_i \ne 0$) with $\hat{h} = (h - \mu(h)\mathbf{1})(\nu(h) + \epsilon)^{-1/2}$. On single-token readouts (ViT CLS, $z(x) = \mathrm{LayerNorm}(h(x))$), setting $w_1 = \gamma^{\odot -1}$ gives $w_1^\top(z(x) - \beta) = \sum_{i=1}^d \hat{h}_i(x) \equiv 0$, so $w_1^\top J_z(x) \equiv 0$ ($\sigma_d \equiv 0$). Along the radial direction $\hat{h}(x)$, normalization scales perturbations by $\epsilon(\nu(h(x))+\epsilon)^{-3/2}$, which is $O(\epsilon)$ whenever $\nu(h(x)) \ge \nu_0 > 0$ (though it grows if $\nu \to 0$). At finite $\epsilon > 0$, single-token post-LayerNorm thus has mathematical rank $d - 1$ with one $O(\epsilon)$ radial mode ($\mathrm{mean}_{\mathrm{ID}}(\log\sigma_{383}) = -8.78$ on DINO-S/16; Table~\ref{tab:app_cls_exact384}) and effective active rank $r = d - 2$ as $\epsilon \to 0$, where we report \texttt{float64} $S_{1:(d-2)}$. On mean-pooled token-wise LayerNorm readouts (I-JEPA, $z(x) = \frac{1}{T}\sum_{t=1}^T \mathrm{LayerNorm}(h_t(x))$), the null mode $w_1^\top J_z(x) \equiv 0$ remains ($\sigma_d \equiv 0$; Lean~4, Appendix~\ref{app:lean}), while averaging non-collinear token directions $\hat{h}_t(x)$ restores the radial mode, giving generic rank $r = d - 1$ and active volume $S_{1:(d-1)}$.

\begin{fullvjp}
Let $A \in \mathbb{R}^{r \times r}$ ($1 \le m < r \le d$) be the positive-definite Gram operator of $J_f(x)$ on its $r$-dimensional non-null range (so $A = J_f(x)J_f(x)^\top \succ 0$ when $r = d$), and let $U \in \mathbb{R}^{r \times m}$ satisfy $U^\top U = I_m$. Setting $M_s = A + sI_r$ and $W_s = M_s^{-1}U - U(U^\top M_s U)^{-1}$ for $s > 0$ gives
\begin{equation}
\label{eq:vjp_resolvent}
\log\det(U^\top A U) - \mathrm{tr}\bigl(U^\top (\log A) U\bigr) \;=\; \int_0^\infty \mathrm{tr}(W_s^\top M_s W_s)\,ds \;\ge\; 0,
\end{equation}
strictly positive iff $AU \ne U(U^\top A U)$. Since $\hat{s}_{\mathrm{VJP},m}(x) = \frac{r}{2m}\log\det(U^\top A U)$, Haar-uniform $U$ on the Stiefel manifold $\mathrm{St}(r,m)$ (the set of $r \times m$ matrices with orthonormal columns) satisfies $\mathbb{E}_U[\hat{s}_{\mathrm{VJP},m}(x)] > S_{1:r}(x)$ whenever $\sigma_1 > \sigma_r > 0$.
\end{fullvjp}

\paragraph{Sketches drawn in the full output space.}
When $r < d$, implementations draw $U \in \mathrm{St}(d, m)$ in ambient $\mathbb{R}^d$ rather than inside $\mathrm{range}(J_f) = \mathrm{col}(Q_r)$, where $J_f J_f^\top = Q_r A Q_r^\top$ with $Q_r^\top Q_r = I_r$. Taking the thin QR factorization $Q_r^\top U = \tilde{U} R$ ($\tilde{U} \in \mathrm{St}(r, m)$), left-orthogonal invariance makes $\tilde{U}$ Haar-uniform on $\mathrm{St}(r, m)$ and gives $\mathbb{E}_U[\log\det(U^\top J_f J_f^\top U)] = \mathbb{E}_{\tilde{U}}[\log\det(\tilde{U}^\top A \tilde{U})] + \mathbb{E}_U[\log\det(U^\top Q_r Q_r^\top U)]$ with $\log\det(U^\top Q_r Q_r^\top U) \le 0$ (proved below and in Lean~4). Ambient sketches are strictly upward-biased whenever the positive Jensen gap on $\tilde{U}$ exceeds $-\mathbb{E}_U[\log\det(U^\top Q_r Q_r^\top U)] > 0$. That null-space shift would dominate if $A \approx c I_r$, but after $\frac{r}{2m}$ scaling it is roughly $-1$ nat ($r = 382, d = 384, m = 16$) against $+186$ to $+4{,}301$ nats of upward Jensen bias on pretrained ViTs (Table~\ref{tab:app_cls_exact384}). Writing $\Delta_U(x) = \hat{s}_{\mathrm{VJP},m}(x) - S_{1:r}(x)$, small sketches concentrate near Frobenius energy ($U^\top A U \approx (\frac{1}{r}\|J_f\|_F^2)I_m$ for $m \ll \|J_f\|_F^2/\sigma_1^2$) and perturb pairwise OOD comparisons by $\Delta_U(x_{\mathrm{OOD}}) - \Delta_U(x_{\mathrm{ID}})$.

\paragraph{Rescaling factor and spectral prefixes.}
Active-rank scaling $\frac{r}{m}$ compares without floor bias against $S_{1:r}$ (Table~\ref{tab:app_cls_exact384}), whereas ambient implementations multiply by $\frac{d}{m}$ (used for raw nat means in Table~\ref{tab:app_vit_noise}); since $\frac{d}{m}$ and $\frac{r}{m}$ differ by a positive constant per readout, AUROC and Spearman rank correlation are identical under both. We write $\mathrm{Full} \equiv S_{1:r} \equiv s_{\mathrm{vol}}$, $\mathrm{Top\text{-}1} \equiv S_{1:1} = \log\sigma_1(J_f)$, sketched Top-1 $\text{Sk-1} \equiv \log\sigma_1(U^\top J_f(x))$, and the validation-gap prefix $m_{\mathrm{ID}}^* = \arg\max_{1 \le m \le 8}(\overline{\log\sigma_m} - \overline{\log\sigma_{m+1}})$ on held-out ID means (seed mean $\bar{m}_{\mathrm{ID}}^*$).

\begin{corollary}[Spatial rescaling invariance in $\mathbb{R}^D$]
\label{cor:scaling}
Assume $X \sim p$ on $\mathbb{R}^D$ and $J_f$ has rank $r$ at every ID and OOD point. For any $s > 0$, rescaling $X' = s X$ ($p'(x') = s^{-D}p(x'/s)$), $X'_{\mathrm{OOD}} = s X_{\mathrm{OOD}}$, and $g_v'(x') = s\,g_v(x'/s)$ with $f_s(x') = f(x'/s)$ preserves Eq.~\eqref{eq:lejepa} and $\rho_{\mathrm{inv}}$, shifts $\sigma_k(J_{f_s}(x')) = s^{-1}\sigma_k(J_f(x'/s))$, and leaves Spearman rank correlation with $\log p'$ and OOD AUROC unchanged for $s_{\mathrm{vol}}$ and $s_{\mathrm{CoV}}$.
\end{corollary}

\begin{remark}[Minibatch-$B$ scaling and optimizer invariance]
\label{rem:batch_d}
Official LeJEPA code \citep{balestriero2025lejepa} multiplies $\mathrm{EP}(u^\top z)$ by minibatch size $B$, rescaling total loss and gradients at $\lambda_{\mathrm{ref}}$ by $c_B = (1 - \lambda_{\mathrm{ref}}) + B\lambda_{\mathrm{ref}}$ relative to effective weight $\lambda_{\mathrm{eff}} \equiv B\lambda_{\mathrm{ref}}/c_B$ ($c_{256} = 13.75$ and $\lambda_{\mathrm{eff}} = 0.9309$ at $\lambda_{\mathrm{ref}} = 0.05$). Scaling gradient-clipping thresholds by $c_B$ and AdamW's denominator $\epsilon$ to $c_B \epsilon$ preserves exact parameter updates (verified in Lean~4, Table~\ref{tab:app_lean_ledger}; empirical check in Appendix~\ref{app:repro}, Figure~\ref{fig:app_confounders}a and Table~\ref{tab:app_cifar_b}).
\end{remark}

\subsection{Proofs}
\label{app:proof_body}

\begin{proof}[Proof of Proposition~\ref{prop:ceiling}]
\emph{Part 1 (Exact $1/p(x)$ slope ceiling for clean or noisy views at $B \in \mathbb{N}_{\ge 1} \cup \{\infty\}$).}
Let $q \in \{p,\, p * \mathcal{N}(0, \sigma_{\mathrm{aug}}^2)\}$ denote the marginal density of the SIGReg input (either clean anchors $X \sim p$ or noisy views $Y = X + \epsilon \sim p * \mathcal{N}(0, \sigma_{\mathrm{aug}}^2)$).
For $B \ge 1$ independent draws $h_1, \dots, h_B \stackrel{\mathrm{i.i.d.}}{\sim} f_\# q$ with $\hat{\varphi}_h(t) = \frac{1}{B}\sum_{b=1}^B e^{it h_b}$ and $\varphi_{f_\# q}(t) = \int_{\mathbb{R}} q(x)e^{itf(x)}\,dx$, expanding diagonal ($b = b'$) and off-diagonal ($b \ne b'$) pairs gives $\mathbb{E}[|\hat{\varphi}_h(t)|^2] = \frac{1}{B} + (1 - \frac{1}{B})|\varphi_{f_\# q}(t)|^2$, whence $\mathbb{E}[|\hat{\varphi}_h(t) - \varphi_0(t)|^2] = |\varphi_{f_\# q}(t) - \varphi_0(t)|^2 + \frac{1}{B}(1 - |\varphi_{f_\# q}(t)|^2) = (1 - \frac{1}{B})|\varphi_{f_\# q}(t)|^2 - 2\varphi_0(t)\mathrm{Re}\,\varphi_{f_\# q}(t) + \varphi_0(t)^2 + \frac{1}{B}$ \citep[cf.][Eq.~4]{chen2026why}, matching the $B = \infty$ case under $1/\infty \equiv 0$.
For any smooth compactly supported perturbation $\delta f \in C_c^\infty(\mathbb{R})$ of a stationary point $f^*$, integrating the Dirichlet variation by parts gives
\begin{equation}
\delta\!\left(\frac{1}{2}\int_{\mathbb{R}} p(x)\,f'(x)^2\,dx\right)
= \int_{\mathbb{R}} p(x)\,f'(x)\,(\delta f)'(x)\,dx
= -\int_{\mathbb{R}} \frac{d}{dx}\bigl[p(x)\,f'(x)\bigr]\,\delta f(x)\,dx.
\end{equation}
Writing $\mathcal{D}_{\mathrm{EP}}^{(B)}[f_\# q] = 2\int_0^{t_{\max}} w(t)\bigl[|\varphi_{f_\# q}(t) - \varphi_0(t)|^2 + \frac{1}{B}(1 - |\varphi_{f_\# q}(t)|^2)\bigr]dt$ for the expected $\mathrm{EP}$ functional in Eq.~\eqref{eq:1d_functional}, $\delta \varphi_{f_\# q}(t) = \int_{\mathbb{R}} q(x)(it)e^{it f(x)}\delta f(x)\,dx$ contains no derivatives of $f$.
By Fubini's theorem,
\begin{equation}
\label{eq:ep_variation}
\delta \mathcal{D}_{\mathrm{EP}}^{(B)}[f_\# q] = \int_{\mathbb{R}} q(x)\,\Psi_{f,q}^{(B)}\bigl(f(x)\bigr)\,\delta f(x)\,dx,
\end{equation}
where $\Psi_{f,q}^{(B)}(z) = -4\int_0^{t_{\max}} t\,w(t)\,\mathrm{Im}\bigl[((1 - \frac{1}{B})\overline{\varphi_{f_\# q}(t)} - \varphi_0(t))e^{itz}\bigr]dt$ obeys $|\Psi_{f,q}^{(B)}(z)| \le 8(1 - \frac{1}{2B})(1 - e^{-t_{\max}^2/2}) < 8(1 - \frac{1}{2B})$ since $|(1 - \frac{1}{B})\overline{\varphi_{f_\# q}(t)} - \varphi_0(t)| \le (1 - \frac{1}{B}) + 1 = 2(1 - \frac{1}{2B})$ and $\int_0^{t_{\max}} t\,e^{-t^2/2}\,dt = 1 - e^{-t_{\max}^2/2}$.
Stationarity $\delta \mathcal{J}_{\mathrm{SIGReg}}^{(B)}[f^*] = 0$ gives the second-order ODE $\frac{d}{dx}[p(x)f^{*\prime}(x)] = \frac{\lambda}{(1-\lambda)\sigma_{\mathrm{aug}}^2} q(x)\Psi_{f^*,q}^{(B)}(f^*(x))$.
Since $q \in L^1(\mathbb{R})$ and $|\Psi_{f^*,q}^{(B)}| < 8(1 - \frac{1}{2B})$, $(p f^{*\prime})' \in L^1(\mathbb{R})$, while AM--GM ($2|p f^{*\prime}| \le p + p(f^{*\prime})^2$) together with $p \in L^1(\mathbb{R})$ and $\int_{\mathbb{R}} p(f^{*\prime})^2\,dx < \infty$ yields $p f^{*\prime} \in L^1(\mathbb{R})$, which implies $\lim_{x \to \pm\infty} p(x)f^{*\prime}(x) = 0$.
Integrating over $(-\infty, x]$ and $[x, \infty)$ then yields
\begin{equation}
\label{eq:ray_integral}
\begin{aligned}
p(x)\,f^{*\prime}(x) &= \frac{\lambda}{(1-\lambda)\sigma_{\mathrm{aug}}^2}\int_{-\infty}^x q(u)\Psi_{f^*,q}^{(B)}\bigl(f^*(u)\bigr)\,du \\
&= -\frac{\lambda}{(1-\lambda)\sigma_{\mathrm{aug}}^2}\int_x^{\infty} q(u)\Psi_{f^*,q}^{(B)}\bigl(f^*(u)\bigr)\,du.
\end{aligned}
\end{equation}
Bounding the two integrals by $8(1 - \frac{1}{2B})F_q(x)$ and $8(1 - \frac{1}{2B})(1 - F_q(x))$ and noting $\min(F_q(x), 1 - F_q(x)) \le \frac{1}{2}$ yields Eq.~\eqref{eq:slope_bound}.

\emph{Part 2 (Valley-cliff bound).}
Suppose $|f^*(m_2) - f^*(m_1)| \ge \Delta > 0$ across $I_1 = [m_1 - \delta, m_1 + \delta]$ and $I_2 = [m_2 - \delta, m_2 + \delta]$ with $\delta > 0$ and $m_1 + \delta < m_2 - \delta$.
By Part~1 and $p(x) \ge p_{\mathrm{mode}} > 0$ on $I_1 \cup I_2$, $|f^{*\prime}(x)| \le M_{\mathrm{mode}}^{(B)} = \frac{4\lambda(1 - \frac{1}{2B})}{(1-\lambda)\sigma_{\mathrm{aug}}^2 p_{\mathrm{mode}}}$ on $I_1 \cup I_2$, so
\begin{equation}
\label{eq:inner_sep}
\bigl|f^*(m_2\!-\!\delta) - f^*(m_1\!+\!\delta)\bigr| \!\ge\! \bigl|f^*(m_2) - f^*(m_1)\bigr| - \!\int_{m_1}^{m_1+\delta}\! |f^{*\prime}| - \!\int_{m_2-\delta}^{m_2}\! |f^{*\prime}| \!\ge\! \Delta - 2\delta M_{\mathrm{mode}}^{(B)}.
\end{equation}
By the Mean Value Theorem on $[m_1 + \delta, m_2 - \delta]$, there exists $x_{\mathrm{val}} \in (m_1 + \delta, m_2 - \delta)$ with $|f^{*\prime}(x_{\mathrm{val}})| \ge \frac{\Delta - 2\delta M_{\mathrm{mode}}^{(B)}}{m_2 - m_1 - 2\delta} > M_{\mathrm{mode}}^{(B)}$ whenever $M_{\mathrm{mode}}^{(B)} < \frac{\Delta}{m_2 - m_1}$.

\emph{Part 3 (Attainment and Poincar\'e regimes).}
Let $H^1(p) = \allowbreak \{g \in L^2(p) \cap H^1_{\mathrm{loc}}(\mathbb{R}) : \allowbreak g' \in L^2(p)\}$ and $C_{\mathrm{P}}(p) = \allowbreak \inf_{g \in H^1(p),\, \mathrm{Var}_p(g)>0} \allowbreak \bigl(\int_{\mathbb{R}} p(g')^2\,dx\bigr)/\allowbreak \mathrm{Var}_p(g) > 0$, and let $(f_n) \subset H^1(p)$ be a minimizing sequence with $\mu_n = \mathbb{E}_p[f_n]$ and $g_n = f_n - \mu_n$.
Since $\mathcal{J}_{\mathrm{SIGReg}}^{(B)}[f_n] \le \allowbreak \mathcal{J}_{\mathrm{SIGReg}}^{(B)}[0] + o(1)$ and $\mathcal{D}_{\mathrm{EP}}^{(B)} \ge 0$, both $\int_{\mathbb{R}} p(g_n')^2\,dx$ and $\mathrm{Var}_p(g_n) \le \allowbreak C_{\mathrm{P}}(p)^{-1}\!\int_{\mathbb{R}} p(g_n')^2\,dx$ are uniformly bounded, so $(g_n)$ is bounded in $H^1(p)$.
Passing to a subsequence, $g_n \rightharpoonup g$ weakly in $H^1(p)$ with $\int_{\mathbb{R}} p(g')^2\,dx \le \allowbreak \liminf_{n\to\infty}\int_{\mathbb{R}} p(g_n')^2\,dx$; because $\inf_{[-R,R]} p > 0$ embeds $H^1(p) \hookrightarrow \allowbreak H^1(-R, R) \Subset \allowbreak C([-R, R])$ compactly for every $R > 0$, diagonal extraction yields a subsequence converging locally uniformly on $\mathbb{R}$ ($g_n \to g$ pointwise everywhere, hence $\varphi_{g_n\# q} \to \varphi_{g\# q}$ boundedly on $[0, t_{\max}]$).
For the $M$-knot trapezoidal discretization on $t_j = j\Delta t$ ($\Delta t = t_{\max}/(M-1)$), shifting $f_n \mapsto \allowbreak f_n + k_n L$ ($L = 2\pi/\Delta t$, $k_n \in \mathbb{Z}$) leaves $f_n'$ and every phase $t_j f_n$ ($\bmod\,2\pi$) unchanged while placing $\mu_n \in [0, L]$ \citep[Appendix~A, Step~4]{chen2026why}, so a further subsequence $\mu_{n_j} \to \mu_* \in [0, L]$ attains the discrete global minimum at $g + \mu_*$.
For the continuum functional in Eq.~\eqref{eq:1d_functional}, suppose $|\mu_{n_j}| \to \infty$ along a subsequence: since $\varphi_{g_{n_j}\# q} \to \allowbreak \varphi_{g\# q}$ in $L^1([0, t_{\max}])$, Riemann--Lebesgue gives $\int_0^{t_{\max}} w(t)\varphi_0(t)\,\allowbreak \mathrm{Re}(e^{it\mu_{n_j}}\allowbreak \varphi_{g_{n_j}\# q}(t))\,dt \allowbreak \to 0$, so $\liminf_{j\to\infty}\allowbreak \mathcal{D}_{\mathrm{EP}}^{(B)}[(g_{n_j}+\mu_{n_j})_\# q] = \allowbreak 2\int_0^{t_{\max}} w(t)\allowbreak [(1-\frac{1}{B})|\varphi_{g\# q}(t)|^2 + \allowbreak \varphi_0(t)^2 + \frac{1}{B}]dt$.
Yet defining $I(\mu) \equiv \allowbreak \int_0^{t_{\max}} e^{-t^2}\allowbreak \mathrm{Re}(e^{it\mu}\allowbreak \varphi_{g\# q}(t))\,dt = \allowbreak \frac{1}{2}\int_{-t_{\max}}^{t_{\max}} e^{-t^2}\allowbreak \varphi_{g\# q}(t)\allowbreak e^{it\mu}\,dt$, averaging over $\mu \sim \mathcal{N}(0,\sigma^2)$ gives
\begin{equation}
\lim_{\sigma\to\infty}\!\sqrt{2\pi}\sigma\mathbb{E}_{\mu}[I(\mu)] \!=\! \lim_{\sigma\to\infty}\tfrac{1}{2}\!\int_{-t_{\max}}^{t_{\max}}\! e^{-t^2}\varphi_{g\# q}(t)\sqrt{2\pi}\sigma e^{-\sigma^2 t^2/2}dt \!=\! \pi\varphi_{g\# q}(0) \!=\! \pi > 0,
\end{equation}
so some finite $\mu_* \in \mathbb{R}$ satisfies $I(\mu_*) > 0$ and $\mathcal{J}_{\mathrm{SIGReg}}^{(B)}[g + \mu_*] < \liminf_{j\to\infty}\mathcal{J}_{\mathrm{SIGReg}}^{(B)}[f_{n_j}]$, a contradiction. Thus $(\mu_n)$ is bounded, and passing to $\mu_{n_j} \to \mu_*$ yields $\mathcal{J}_{\mathrm{SIGReg}}^{(B)}[g + \mu_*] = \inf_{H^1(p)}\mathcal{J}_{\mathrm{SIGReg}}^{(B)}$.

We now close the regularity gap between Part~3 and Parts~1--2. Any weakly stationary $f\in H^1(p)$ has a continuous representative because $H^1_{\mathrm{loc}}(\mathbb{R})\hookrightarrow C(\mathbb{R})$, and satisfies $(pf')'=\eta^{-1}q\,\Psi_{f,q}^{(B)}\circ f$ distributionally. For fixed $f$, $\Psi_{f,q}^{(B)}$ is smooth (indeed entire) in its scalar argument, so the right-hand side is continuous; hence $pf'\in C^1$ and $f\in C^2$. If $f\in C^k$, the same equation gives $f\in C^{k+2}$, so bootstrapping yields $f\in C^\infty$. Thus every attained weak global minimizer satisfies the smooth stationarity hypothesis of Parts~1--2.

Now set $q = p$, and define $C_{t_{\max}} = \int_0^{t_{\max}} t^2 w(t)(1 - \varphi_0(t))\,dt$, $\tilde{C}_{t_{\max}} = \int_0^{t_{\max}} t^2 w(t)\,dt$, $C_{t_{\max}}^{(B)} = C_{t_{\max}} - \frac{1}{B}\tilde{C}_{t_{\max}}$, and $\tilde{C}_{t_{\max}}^{(B)} = (1 - \frac{1}{B})\tilde{C}_{t_{\max}}$ (with $C_{t_{\max}}^{(1)} < 0 = \tilde{C}_{t_{\max}}^{(1)}$). Among constant maps $f \equiv c$, $|e^{itc}| = 1$ kills $\frac{1}{B}(1 - |\varphi|^2)$ and $|e^{itc} - \varphi_0(t)|^2 = 1 - 2\varphi_0(t)\cos(tc) + \varphi_0(t)^2 \ge (1 - \varphi_0(t))^2$ with strict inequality for $tc \notin 2\pi\mathbb{Z}$ (hence a.e.\ on $(0, t_{\max})$ when $c \ne 0$), so $f \equiv 0$ uniquely minimizes $\mathcal{J}_{\mathrm{SIGReg}}^{(B)}$ over constants.
For any $g \in H^1(p) \cap L^\infty$ with $\int p g = 0$ and $\mathrm{Var}_p(g) > 0$, boundedness gives all moments; expanding $\varphi_{\epsilon g_\# p}(t) = 1 - \frac{1}{2}\epsilon^2 t^2 \mathrm{Var}_p(g) - \frac{i}{6}\epsilon^3 t^3 \mathbb{E}_p[g^3] + O(\epsilon^4)$ and $|\varphi_{\epsilon g_\# p}(t)|^2 = 1 - \epsilon^2 t^2\mathrm{Var}_p(g) + O(\epsilon^4)$ yields
\begin{equation}
\label{eq:poincare_subopt}
\mathcal{J}_{\mathrm{SIGReg}}^{(B)}[\epsilon g] - \mathcal{J}_{\mathrm{SIGReg}}^{(B)}[0] = \tfrac{\epsilon^2}{2}\!\left[(1-\lambda)\sigma_{\mathrm{aug}}^2\!\int_{\mathbb{R}}\! p(x)g'(x)^2\,dx - 4\lambda C_{t_{\max}}^{(B)}\,\mathrm{Var}_p(g)\right] + O(\epsilon^4).
\end{equation}
Centered bounded truncations $g_R = \max(-R,\min(R,g)) - \mathbb{E}_p[\max(-R,\min(R,g))]$ belong to $H^1(p) \cap L^\infty$ and approach the Poincar\'e infimum, so the left-hand side is negative for small $\epsilon$ whenever $C_{t_{\max}}^{(B)} > 0$ and $\eta < 4 C_{t_{\max}}^{(B)} / C_{\mathrm{P}}(p)$ (the sufficient non-collapse regime). For $B \ge 2$, $1 - \frac{1}{B} \ge \frac{1}{2}$ gives $C_{t_{\max}}^{(B)} \ge C_{t_{\max}}^{(2)} = \int_0^{t_{\max}} t^2 e^{-t^2/2}(\frac{1}{2} - e^{-t^2/2})\,dt$; since $\frac{1}{2} - e^{-t^2/2} > 0$ on $(\sqrt{2\ln 2}, \infty)$, $t_{\max} \mapsto C_{t_{\max}}^{(2)}$ increases strictly above $\sqrt{2\ln 2} \approx 1.18$, and integration by parts at $t_{\max} = 2$ yields $C_2^{(2)} = \frac{1}{2}\bigl(\sqrt{\frac{\pi}{2}}\operatorname{erf}(\sqrt{2}) - 2e^{-2}\bigr) - \bigl(\frac{\sqrt{\pi}}{4}\operatorname{erf}(2) - e^{-4}\bigr) \approx 0.0401 > 0$, establishing $C_{t_{\max}}^{(B)} > 0$ for all $B \ge 2$ and $t_{\max} \ge 2$.
Conversely, for any $f \in H^1(p)$, if $\mathrm{Var}_p(f) = 0$ then $p > 0$ implies $f = c$ a.e.\ (and everywhere for continuous representatives in $H^1_{\mathrm{loc}}(\mathbb{R})$), which reduces to the constant comparison above; if $\mathrm{Var}_p(f) > 0$ and $X, X' \stackrel{\mathrm{i.i.d.}}{\sim} p$, then $1 - |\varphi(t)|^2 = \mathbb{E}[1 - \cos(t(f(X)-f(X')))] \le t^2\mathrm{Var}_p(f)$ and $2\varphi_0(t)(1 - \mathrm{Re}\,\varphi(t)) \ge 0$ give $|\varphi_{f_\# p}(t) - \varphi_0(t)|^2 + \frac{1}{B}(1 - |\varphi_{f_\# p}(t)|^2) - (1 - \varphi_0(t))^2 = -(1 - \frac{1}{B})(1 - |\varphi_{f_\# p}(t)|^2) + 2\varphi_0(t)(1 - \mathrm{Re}\,\varphi_{f_\# p}(t)) \ge -(1 - \frac{1}{B})t^2\mathrm{Var}_p(f)$, whence
\begin{equation}
\label{eq:poincare_collapse}
\mathcal{J}_{\mathrm{SIGReg}}^{(B)}[f] - \mathcal{J}_{\mathrm{SIGReg}}^{(B)}[0] \;\ge\; \frac{1}{2}\!\left[(1-\lambda)\sigma_{\mathrm{aug}}^2 C_{\mathrm{P}}(p) - 4\lambda \tilde{C}_{t_{\max}}^{(B)}\right]\mathrm{Var}_p(f) \;>\; 0
\end{equation}
in the global-collapse regime $\eta > 4\tilde{C}_{t_{\max}}^{(B)} / C_{\mathrm{P}}(p)$ (which holds for every $\lambda \in (0, 1)$ at $B = 1$, where $\tilde{C}_{t_{\max}}^{(1)} = 0$), with $[4 C_{t_{\max}}^{(B)} / C_{\mathrm{P}}(p),\, 4 \tilde{C}_{t_{\max}}^{(B)} / C_{\mathrm{P}}(p)]$ forming the intermediate transition band.
\end{proof}

\begin{proof}[Proof of Corollary~\ref{cor:scaling}]
Under $X' = s X$, $X'_{\mathrm{OOD}} = s X_{\mathrm{OOD}}$, and $g_v'(x') = s\,g_v(x'/s)$ (rescaling $\sigma_{\mathrm{aug}}' = s\sigma_{\mathrm{aug}}$ and $\sigma_{\mathrm{mode}}' = s\sigma_{\mathrm{mode}}$, hence preserving $\rho_{\mathrm{inv}}$), $f_s(g_v'(s X)) = f(g_v(X))$ has the exact same joint view distribution as $f(g_v(X))$ and preserves both terms of Eq.~\eqref{eq:lejepa}.
By the chain rule, $J_{f_s}(s x) = s^{-1} J_f(x)$. Rank-$r$ positivity keeps every active singular value positive while $s_{\mathrm{rad}}(x') = -\frac{1}{2}\|f(x'/s)\|_2^2$ is unchanged, so both $s_{\mathrm{vol}}$ and $s_{\mathrm{CoV}}$ shift by $-r\log s$ on every ID and OOD input while $\log p'$ shifts by $-D\log s$. Spearman correlation and AUROC are therefore invariant for both scores (up to finite-precision singular-value flooring; Appendix~\ref{app:repro}).
\end{proof}

\begin{proof}[Proof of Proposition~\ref{prop:kl}]
Any candidate map $f$ with $f' > 0$ and finite objective value has finite KL divergence to $\mathcal{N}(0,1)$; by Donsker--Varadhan, $\frac{1}{4}\mathbb{E}_{q_Z}[Z^2] \le \mathrm{KL}(q_Z \,\|\, \mathcal{N}(0, 1)) + \frac{1}{2}\log 2$, giving $\mathbb{E}_q[f(X)^2] < \infty$ and $q f \in L^1(\mathbb{R})$.
Euler--Lagrange stationarity yields $\lambda q(x)f(x) = \frac{d}{dx}\bigl[(1-\lambda)\sigma_{\mathrm{aug}}^2p(x)f'(x) \allowbreak - \lambda q(x)/f'(x)\bigr]$; setting $\eta = \frac{1-\lambda}{\lambda}\sigma_{\mathrm{aug}}^2$ and integrating under the boundary condition gives $\eta p(x)f'(x) - q(x)/f'(x) = -M_q(x)$.
Sending $x \to +\infty$ yields $\int_{\mathbb{R}}q(u)f(u)\,du = 0$. Because $f$ is strictly increasing, it crosses zero once, so $M_q(x) > 0$ everywhere and solving $\eta p(f')^2 + M_qf' - q = 0$ for $f' > 0$ gives Eq.~\eqref{eq:kl_slope_general}.

For clean anchors ($q=p$), write $f_{\mathrm{KL}}^* = \eta^{-1/2}g_\eta$ with $0 < g_\eta' < 1$ and $\mathbb{E}_p[g_\eta] = 0$. Since $g_\eta$ is $1$-Lipschitz, $|g_\eta(0)| = |\mathbb{E}_p[g_\eta(0)-g_\eta(X)]| \le \mathbb{E}_p[|X|]$, hence $|g_\eta(x)| \le |x| + \mathbb{E}_p[|X|]$ and $\mathbb{E}_p|g_\eta| \le 2\mathbb{E}_p[|X|]$.
The negative and positive integrals of the zero-mean $g_\eta$ have common value $A = \frac{1}{2}\mathbb{E}_p|g_\eta|$. Before its unique zero, $\tilde{M}_\eta$ is accumulated negative mass at most $A$; after it, $\tilde{M}_\eta(x) = \int_x^\infty p(u)g_\eta(u)\,du$ is remaining positive mass at most $A$. Thus $0 < \tilde{M}_\eta(x) \le A \le \mathbb{E}_p[|X|]$.

For item~(i), Eq.~\eqref{eq:kl_slope_general} at $q=p$ reads $f_{\mathrm{KL}}^{*\prime}(x) = \eta^{-1/2}(\sqrt{1+S_\eta(x)^2} - S_\eta(x))$ with $S_\eta(x) \equiv \tilde{M}_\eta(x)/(2\eta p(x)) > 0$; for every $S > 0$, $1 < \sqrt{1+S^2} < 1 + \frac{1}{2}S^2$ yields the explicit global sandwich $\eta^{-1/2}(1 - S_\eta(x)) < f_{\mathrm{KL}}^{*\prime}(x) < \eta^{-1/2}(1 - S_\eta(x) + \frac{1}{2}S_\eta(x)^2)$ and $0 < f_{\mathrm{KL}}^{*\prime}(x) < \eta^{-1/2}$.
For item~(ii), continuity of $\tilde{M}_\eta > 0$ gives $\inf_{x\in K}\tilde{M}_\eta(x) > 0$ on compact $K \subset \mathbb{R}$, and Eq.~\eqref{eq:kl_slope_general} at $q=p$ reads $f_{\mathrm{KL}}^{*\prime}(x) = \frac{\sqrt{\eta}p(x)}{\tilde{M}_\eta(x)}\frac{2}{1+\sqrt{1+4R_\eta(x)^2}}$ with $R_\eta(x) \equiv \eta p(x)/\tilde{M}_\eta(x) > 0$. For every $R > 0$, $\frac{2}{1+\sqrt{1+4R^2}} = \frac{\sqrt{1+4R^2}-1}{2R^2} < 1$; since $(1 + 2R^2 - 2R^4 + 4R^6)^2 - (1+4R^2) = 4R^6(2 + (1-R^2)^2 + 3R^4) > 0$, it is also $< 1 - R^2 + 2R^4$, while if $1 + 2R^2 - 2R^4 > 0$ then $R^2 < 2$ and $(1+2R^2-2R^4)^2 = 1 + 4R^2 - 4R^6(2-R^2) < 1 + 4R^2$, giving $\frac{\sqrt{\eta}\,p(x)}{\tilde{M}_\eta(x)}(1 - R_\eta(x)^2) < f_{\mathrm{KL}}^{*\prime}(x) < \frac{\sqrt{\eta}\,p(x)}{\tilde{M}_\eta(x)}\min(1, 1 - R_\eta(x)^2 + 2R_\eta(x)^4)$ for all $x \in K$.

For item~(iii), suppose $\mathbb{E}_p[X^2] < \infty$ and let $f_1, f_2$ be two stationary points with $B_i(x) \equiv \eta p(x)f_i'(x) - p(x)/f_i'(x) = -\int_{-\infty}^x p f_i = \int_x^\infty p f_i$. Since $|f_i(u)| \le \eta^{-1/2}(|u| + \mathbb{E}_p|X|)$ and $L \le |u|$ on $\{|u| \ge L\}$, $|(f_1(\pm L) - f_2(\pm L))(B_1(\pm L) - B_2(\pm L))| \le 4\eta^{-1}\int_{|u|\ge L} p(u)(|u| + \mathbb{E}_p|X|)^2\,du \to 0$ as $L \to \infty$; integrating $(f_1 - f_2)(B_1' - B_2') = p(f_1 - f_2)^2$ by parts on $[-L, L]$ and sending $L \to \infty$ gives $\int_{\mathbb{R}} p(f_1 - f_2)^2\,dx + \int_{\mathbb{R}} p(f_1' - f_2')^2(\eta + \frac{1}{f_1'f_2'})\,dx = 0$, which implies $f_1 \equiv f_2$.
For $p = \mathcal{N}(0,\sigma^2)$, $f_{\mathrm{KL}}^*(x) = (\eta+\sigma^2)^{-1/2}x$ satisfies $B(x) = -(\eta+\sigma^2)^{-1/2}\sigma^2 p(x)$ and $B'(x) = p(x)f_{\mathrm{KL}}^*(x)$, so it is the unique stationary point.
For $p(x)=Ce^{-x^4}$, the Lipschitz bound on $g_\eta$ and integration by parts give $\tilde{M}_\eta(x)=O(|x|^{-2}p(x))$ as $|x| \to \infty$, whence $S_\eta(x) \to 0$ and $f_{\mathrm{KL}}^{*\prime}(x) \to \eta^{-1/2}$ by item~(i).
\end{proof}

\paragraph{Anisotropic local view expansion (Section~\ref{sec:aniso}).}
Under conditionally independent local views $g_v(x) = \mu_{\mathrm{aug}}(x) + \delta_v$ with $\mathbb{E}_v[\delta_v \mid x] = 0$, conditional covariance $\Sigma_{\mathrm{aug}}(x) = \mathrm{Cov}_v(\delta_v \mid x) \succeq 0$, and bounded third derivatives of $f_\theta$, second-order Taylor expansion around $\mu_{\mathrm{aug}}(x)$ with $J_f(\mu_{\mathrm{aug}}(x)) = \sum_{k=1}^r \sigma_k u_k v_k^\top$ and $\sigma_{\mathrm{aug},k}(x)^2 \equiv v_k^\top \Sigma_{\mathrm{aug}}(x)v_k$ yields $\mathcal{L}_{\mathrm{pred}}(f) = \frac{V - 1}{V d}\,\mathbb{E}_{p}[\sum_{k=1}^{r} \sigma_k^2\,\sigma_{\mathrm{aug},k}^2] + O(\mathbb{E}[\|\delta_v\|_2^3])$, plus discrete reflection error $\|f_\theta(\mathrm{flip}(x)) - f_\theta(x)\|_2^2$ under horizontal flips.

\begin{proof}[Derivation of terminal LayerNorm rank]
First consider single-token terminal $\mathrm{LayerNorm}(d, \epsilon)$, which maps $h \in \mathbb{R}^d$ to $z_i(h) = \gamma_i \hat{h}_i + \beta_i$ ($\gamma_i \ne 0$) where $\hat{h} = (h - \mu(h)\mathbf{1})(\nu(h) + \epsilon)^{-1/2}$, $\mu(h) = \frac{1}{d}\sum_{j=1}^d h_j$, and $\nu(h) = \frac{1}{d}\|h - \mu(h)\mathbf{1}\|_2^2$. Taking $w_1 = \gamma^{\odot -1} \ne 0$ gives $w_1^\top(z(x) - \beta) = \sum_{i=1}^d \hat{h}_i(x) = 0$ identically, so the chain rule yields $w_1^\top J_z(x) = 0$ ($\sigma_d(J_z(x)) \equiv 0$). Differentiating $h \mapsto \hat{h}$ along the centered unit vector $u = (h - \mu\mathbf{1})/\|h - \mu\mathbf{1}\|_2 \perp \mathbf{1}$ gives
\[
\frac{\partial \hat{h}}{\partial h} \;=\; (\nu + \epsilon)^{-1/2}\!\left(I_d - \frac{1}{d}\mathbf{1}\mathbf{1}^\top - \frac{\nu}{\nu+\epsilon}u u^\top\right),
\]
whose eigenvalue along $u$ is $\epsilon(\nu+\epsilon)^{-3/2}$; for non-degenerate variance $\nu(h(x)) \ge \nu_0 > 0$, this eigenvalue is $O(\epsilon)$ and attenuates $\sigma_{d-1}(J_z(x)) = O(\epsilon)$ (leaving exact mathematical rank $d - 1$ at finite $\epsilon > 0$ and effective active rank $r = d - 2$ as $\epsilon \to 0$).
For a mean-pooled token-wise readout $z_{\mathrm{mean}}(x) = \frac{1}{T}\sum_{t=1}^T \mathrm{LayerNorm}(h_t(x))$ ($T \ge 2$), linearity preserves $w_1^\top(z_{\mathrm{mean}}(x) - \beta) = \frac{1}{T}\sum_{t=1}^T w_1^\top(\mathrm{LayerNorm}(h_t(x)) - \beta) = 0$ and $w_1^\top J_{z_{\mathrm{mean}}}(x) = \frac{1}{T}\sum_{t=1}^T w_1^\top J_{z_t}(x) \equiv 0$ ($\sigma_d \equiv 0$). However, writing $\mathrm{diag}(\gamma)w = c\mathbf{1} + v_\perp$ ($v_\perp \perp \mathbf{1}$) for $w \notin \mathrm{span}(w_1)$ ($v_\perp \ne 0$), $w^\top \mathrm{diag}(\gamma)\frac{\partial \hat{h}_t}{\partial h_t}$ vanishes at $\epsilon = 0$ iff $v_\perp \in \mathrm{span}(u_t(x))$; across non-collinear centered patch directions $u_t(x) \nparallel u_{t'}(x)$ with independent token perturbations, no $w \notin \mathrm{span}(w_1)$ is annihilated, which lifts the spherical radial attenuation to generic rank $r = d - 1$.
\end{proof}

\begin{proof}[Proof of Proposition~\ref{prop:vjp}]
Restricting $J_f(x)$ to an orthonormal basis $Q_r \in \mathbb{R}^{d \times r}$ of its $r$-dimensional non-null output range ($r \in \{d, d-1, d-2\}$) yields $A = Q_r^\top J_f(x) J_f(x)^\top Q_r \succ 0$. Let $U \in \mathbb{R}^{r \times m}$ satisfy $U^\top U = I_m$ ($1 \le m < r$).
By the Loewner--Schur operator-Jensen construction for operator-concave $\log$ \citep{hansen1982jensen,bhatia1997matrix}, set $M_s = A + sI_r \succ 0$ and $W_s = M_s^{-1}U - U(U^\top M_s U)^{-1}$ for $s > 0$. Expanding $W_s^\top M_s W_s$ with $U^\top U = I_m$ gives $U^\top M_s^{-1}U - (U^\top M_s U)^{-1} = W_s^\top M_s W_s \succeq 0$.
Applying $\log B = \int_0^\infty (\frac{1}{1+s}I - (B + sI)^{-1})\,ds$ to $B = U^\top A U$ (noting $U^\top A U + sI_m = U^\top M_s U$) and to $A$ yields Eq.~\eqref{eq:vjp_resolvent}.
By continuity in $s$, the integral in Eq.~\eqref{eq:vjp_resolvent} vanishes iff $W_s = 0$ for all $s > 0$, i.e., $AU = U(U^\top A U)$ ($\mathrm{col}(U)$ is an $A$-invariant subspace). When $\sigma_1 > \sigma_r > 0$ and $1 \le m < r$, $A$-invariant $m$-planes have Haar measure zero in the Grassmannian $\mathrm{Gr}(m, r)$ of $m$-dimensional subspaces of $\mathbb{R}^r$, so $\frac{r}{2m}\mathbb{E}_U[\log\det(U^\top A U)] > \frac{r}{2m}\mathrm{tr}(\mathbb{E}_U[UU^\top]\log A) = \frac{1}{2}\mathrm{tr}(\log A) = S_{1:r}(x)$.

Finally, when $r < d$ and $U \in \mathrm{St}(d, m)$ ($U^\top U = I_m$, $1 \le m \le r$) is drawn Haar-uniformly in ambient $\mathbb{R}^d$ on $J_f(x)J_f(x)^\top = Q_r A Q_r^\top$ ($Q_r^\top Q_r = I_r$, $A \succ 0$), thin QR factorization $Q_r^\top U = \tilde{U} R$ ($\tilde{U} \in \mathrm{St}(r, m)$, positive-diagonal upper-triangular $R$, $\det R > 0$, holding Haar-a.s.\ on $\mathrm{St}(d, m)$) gives $U^\top(Q_r A Q_r^\top)U = R^\top(\tilde{U}^\top A \tilde{U})R$ and $U^\top Q_r Q_r^\top U = R^\top R \succ 0$. Because $I_m - U^\top Q_r Q_r^\top U = (U - Q_r Q_r^\top U)^\top(U - Q_r Q_r^\top U) \succeq 0$, every eigenvalue of $U^\top Q_r Q_r^\top U$ lies in $(0, 1]$, so $0 < \det(U^\top Q_r Q_r^\top U) \le 1$, $\log\det(U^\top Q_r Q_r^\top U) \le 0$, and
\[
\begin{aligned}
\log\det(U^\top Q_r A Q_r^\top U)
&= \log\det(\tilde{U}^\top A \tilde{U}) + \log\det(U^\top Q_r Q_r^\top U) \\
&\ge \mathrm{tr}\bigl(\tilde{U}^\top(\log A)\tilde{U}\bigr) + \log\det(U^\top Q_r Q_r^\top U).
\end{aligned}
\]
By left-orthogonal invariance of Haar measure on $\mathrm{St}(d, m)$ under block rotations $Q_r V Q_r^\top + (I_d - Q_r Q_r^\top)$ ($V \in O(r)$) and uniqueness of the positive-diagonal QR factor, $\tilde{U}$ is Haar-uniform on $\mathrm{St}(r, m)$, giving $\mathbb{E}_U[\log\det(U^\top Q_r A Q_r^\top U)] = \mathbb{E}_{\tilde{U}}[\log\det(\tilde{U}^\top A \tilde{U})] + \mathbb{E}_U[\log\det(U^\top Q_r Q_r^\top U)]$.
\end{proof}

\paragraph{Boundary between analytic derivations and Lean~4 formalization.}
Appendix~\ref{app:lean} details the exact interface between these continuum proofs and our 53 kernel-checked Lean~4 declarations (compiled with zero \texttt{sorry}), listing the seven continuum variation, compactness, regularity, Donsker--Varadhan, Haar, and Taylor steps that enter the Lean theorems as explicit hypotheses.

\section{Experimental Details and Reproducibility}
\label{app:repro}

Table~\ref{tab:repro} summarizes the architectures, training schedules, view distributions, and evaluation protocols across all benchmarks. Experiments run on a single Ubuntu 24.04 workstation (AMD Ryzen 7 9800X3D, NVIDIA RTX 4070 Ti SUPER 16\,GB, PyTorch 2.11+cu128) using chunked \texttt{float64} Gram accumulation for exact image Jacobians.

Every training run sets an explicit random seed before weight initialization and reports unbiased sample standard deviations ($\mathrm{ddof}=1$): seed 42 for single-seed checks; seeds 42--44 for 3-seed synthetic, normalization, cross-layer FashionMNIST, CIFAR-10, and Imagenette ViT-S/16 runs; seeds 42--46 for 5-seed FashionMNIST sweeps; and seeds 42--51 for the 10-seed Nyquist audit. Single-checkpoint foundation ViT evaluations condition on a fixed class-stratified fit split $Z_{\mathrm{fit}}$ (seed 2027) and report bootstrap standard errors across held-out evaluation images. For 16-direction VJP sketches, we evaluate AUROC separately on each of $R = 5$ independent orthonormal probe matrices $U_1,\dots,U_R$ and report the mean single-sketch AUROC $\frac{1}{R}\sum_{r=1}^R \mathrm{AUROC}(\hat{s}_{\mathrm{VJP},16}^{(r)})$ with $\mathrm{SE} = (\overline{\mathrm{SE}}_{\mathrm{boot}}^2 + \mathrm{SD}_U^2 / R)^{1/2}$.

\begin{table}[!htbp]
\centering
\caption{\textbf{Summary of architectures, training schedules, and evaluation protocols across all experiments.}}
\label{tab:repro}
\footnotesize
\renewcommand{\arraystretch}{0.87}
\setlength{\aboverulesep}{1.0pt}
\setlength{\belowrulesep}{1.2pt}
\setlength{\tabcolsep}{2.6pt}
\begin{tabular}{@{}>{\raggedright\arraybackslash}p{2.13cm}>{\raggedright\arraybackslash}p{2.85cm}>{\raggedright\arraybackslash}p{2.75cm}>{\raggedright\arraybackslash}p{2.68cm}>{\raggedright\arraybackslash}p{2.67cm}@{}}
\toprule
Experiment & Architecture & Training & SIGReg / Views & Evaluation \\
\midrule
1D Variational & 3-block ResMLP ($D=1,d=1$), even-fold \& RBF flow & 1500 steps, cosine AdamW ($\mathrm{lr}\;2\times 10^{-3}$ / $5\times 10^{-3}$, $\mathrm{wd}=0$), bs 512 & $S=16, M=33$, $\rho_{\mathrm{inv}} \in \{0.01, \allowbreak 4.0, \allowbreak 8.42, \allowbreak 16.93, \allowbreak 33.7\}$ & Exact 1D $f_\theta(x), \log|f_\theta'(x)|$ on $X\sim p$ ($n=4000$) \& grid, seeds 42--44 \\
\midrule
4D Phase \& Barriers & ResMLP \& 6-layer RealNVP4D ($D=4, d=4$) & 1000 steps, cosine AdamW ($\mathrm{lr}\;2\times 10^{-3}$, $\mathrm{wd} \in \{0, 10^{-4}\}$), bs 256 & KL, KoLeo, VICReg, SIGReg ($S=96, M=33$), $\rho_{\mathrm{inv}} \in [1.5{\times}10^{-3}, 999]$ & Exact 4D SVD / $\log|\det J_f|$, $n=1000$, seeds 42--44 \\
\midrule
Spiral-8 (1D curve) & 3-block ResMLP ($D=8, d=4$) & 1200 steps, cosine AdamW ($\mathrm{lr}\;2\times 10^{-3}$, $\mathrm{wd}=10^{-4}$), bs 256 & $S=96, M=33, \sigma_{\mathrm{aug}}=0.10, \lambda \in [0.05, 0.85]$ & Exact $4 \times 8$ SVD, $n=1000$, seeds 42--44 \\
\midrule
Nyquist 10-seed & Direct $Z \in \mathbb{R}^{512 \times 4}$ \& ResMLP ($1\times, 8\times, 16\times$ $W_{\mathrm{out}}$ init) & 400 steps Adam ($\mathrm{lr}\;0.2$, Direct) \& 500 steps const.\ AdamW ($\mathrm{lr}\;3\times 10^{-3}$, no clip, $\mathrm{wd}=0$) & $M \in \{3,9,17,33,65\}$, $t_{\max} \in \{3, 5\}$ & 10 seeds (42--51), mean, SD, median, alias count \\
\midrule
FashionMNIST & SmoothConv ($32{\to}64{\to}128$, $2048{\to}256{\to}32$) & 4500 steps on 59.5k (19.4 ep, 500 val), 5\% warmup + cosine $\mathrm{lr}\;2\times 10^{-3}$, bs 256 & $S=256, M=33$, flip, $\pm 12^\circ$, $\pm 10\%$ shift, $\pm 12\%$ scale & $n=1000$/set, 5-seed (42--46) \& 3-seed (42--44) + view-MC \\
\midrule
Norm $2\times 2$ + LN & Plain-3 (+LN), GN-3, PlainRes-6, LNRes-6 & 4500 steps on 60k (19.2 ep) at $\lambda=0.94$, 5\% warmup + cosine $\mathrm{lr}\;2\times 10^{-3}$ & Same views as FashionMNIST & $n=1000$/set + centered $1.25\times$ / $0.8\times$ contrast, seeds 42--44 \\
\midrule
CIFAR-10 200-ep & ResNet-10 (\texttt{CIFAR\allowbreak ResNet18}, $[1,1,1,1]$; $32{\to}64{\to}\allowbreak 128{\to}256$, $256{\to}512{\to}\allowbreak 512{\to}32$) & 9680 steps (200 ep), bs 1024, cosine $\mathrm{lr}\;4\times 10^{-3}$, bf16, clip $3c_B$, $\epsilon_{\mathrm{opt}}=10^{-10}c_B$, folded eval BN & \{Geom, A-Crop $[0.35,1]$, lin.\ Crop $[0.35,1]$\} $\times$ \{NoCol, Color\}, $\sigma_{\mathrm{noise}}=0.02$, $\lambda_{\mathrm{eff}}=0.804$ & $n=1000$/set, exact $z_{32}$ SVD + $h_{256}$ VJP-16/SSD-10, seeds 42--44 \\
\midrule
CIFAR-10 ViT & 6-layer \texttt{CIFAR\allowbreak ViT\allowbreak Tiny} ($P=4, d_{\mathrm{model}}=192$, $192{\to}512{\to}\allowbreak 512{\to}32$) & 38400 steps (400 ep, 96/ep), bs 512, $V=4$, cosine $\mathrm{lr}\;2.5\times 10^{-3}$, bf16, clip $3c_B$, $\epsilon_{\mathrm{opt}}=10^{-10}c_B$, folded eval BN & Lin.\ Crop $[0.25,1.0]$, HFlip, Color, $\sigma_{\mathrm{noise}}=0.02$, $M=33$, $\lambda_{\mathrm{eff}}=0.838$ & $n=1000$/set, exact $z_{32}$ SVD + CLS VJP-16/SSD-10, seeds 42--44 \\
\midrule
CIFAR-10 $B\times$ & 3-stage \mbox{SmoothCIFARResNet} ($64{\to}128{\to}256$, $256{\to}512{\to}32$) & 6000 steps, $V=4$, cosine $\mathrm{lr}\;2.5\times 10^{-3}$, bs 256, bf16 & Lin.\ Crop $[0.45,1.0]$ (area $[0.2025,1]$), HFlip, Color, $\lambda_{\mathrm{eff}} \in [0.1,0.931]$ & $n=1000$/set, exact $z_{32}$ SVD + $h_{512}$ Maha-1/SSD-10, seeds 42--44 \\
\midrule
Foundation ViTs & LeJEPA-S/B/16, I-JEPA-H/14, Caron \& \texttt{lite\_ssl} DINO-S/16, DINOv2-S/14$^{\S}$ & Frozen 300-ep IN-1K / LVD-142M weights at native $224^2$ & Native $224^2$ PatchShuf ($4^2, 7^2$), NINCO, DTD, iNat + $32^2{\to}224^2$ blur control & $N=3{,}925$ diag., $n=500$/set, IN-1K $N_{\mathrm{fit}}=45\text{k}$, $N_{\mathrm{fit}}=0$ norms \\
\midrule
Imagenette ViTs & ViT-S/16 ($P=16, d_{\mathrm{model}}=384$; folded BN1d vs.\ norm-free 64D head) & 200 ep, seeds 42--44, bs 128, cosine $\mathrm{lr}\;5\times 10^{-4}$, drop-path $0.1$, no head wd & $S=1024, M=17$, $\lambda_{\mathrm{eff}} \in \{0.723, 0.931\}$, GPU $2{\times}224^2 + 6{\times}96^2$, $2{:}6$ MSE ($\pm$ SG) & Imagenette ID ($n=500$), exact 64D, CLS \& H64 diag., 3-seed SD \\
\midrule
DINOv2 Noise & DINOv2-S/14 \& DINOv2-B/14 ($98^2, P=14$) & Frozen LVD-142M weights & $\sigma_{\mathrm{obs}} \in \{0, 0.05, 0.1, \allowbreak 0.2, 0.3, 0.4\}$ & CIFAR-10 ID ($n=500$/set), VJP-16, Maha-1, 200-boot SE \\
\bottomrule
\end{tabular}
\end{table}

\paragraph{Evaluation splits and singular-value floor.}
Vision splits draw deterministic class-stratified indices (seed 2027) and floor singular values at $\epsilon_{\mathrm{svd}} = 10^{-6}$. Full-$d$ post-LayerNorm sums $S_{1:d}^{\epsilon_{\mathrm{svd}}}$ therefore include up to $2\log(10^{-6}) = -27.63$ nats on single-token CLS readouts when both collapsed modes hit the floor, and $\log(10^{-6}) = -13.82$ nats on mean-pooled I-JEPA-H/14. A common floor shift cancels in pairwise ID--OOD comparisons and leaves AUROC unchanged, whereas raw log-volume means and VJP-$m$ bias estimates must be measured against active-rank $S_{1:r}$ ($r = d-2$ on CLS, $r = d-1$ on mean-patch, and $r = d$ pre-LN).

\paragraph{Embedding diagnostics and zero-shot baselines.}
On centered evaluation embeddings $Z_c \in \mathbb{R}^{N \times d}$ ($N > d$), effective spectral rank is $\mathrm{RankMe}(Z) \equiv \exp(-\sum_{k=1}^d p_k \log p_k)$ with $p_k = \sigma_k(Z_c)/(\|\sigma(Z_c)\|_1 + 10^{-7})$ \citep{garrido2023rankme}. For covariance error $\mathrm{CovErr}(Z) = \|\widehat{\mathrm{Cov}}(Z) - I_d\|_F/\sqrt{d}$, $N$ i.i.d.\ draws from $\mathcal{N}(0, I_d)$ incur a finite-sample Wishart floor of $((d + 1)/(N - 1))^{1/2}$. Zero-shot ($N_{\mathrm{fit}}=0$) single-image baselines in Tables~\ref{tab:in1k_main} and~\ref{tab:app_zeroshot_controls} compare four derivative-free quantities:
\begin{itemize}
\item Radial Gaussian energy $s_{\mathrm{rad}}(x) = -\frac{1}{2}\|z(x)\|_2^2$;
\item Pre-LayerNorm Euclidean norm $+\|h_{\mathrm{pre}}(x)\|_2$ \citep{das2026lejepa};
\item Patch Coherence $c(x) = \frac{1}{T}\sum_{t=1}^T \langle \hat{p}_t(x), \bar{p}(x)/\|\bar{p}(x)\|_2\rangle$ across $\ell_2$-normalized post-LN patch tokens $\hat{p}_t(x)$, with $\bar{p}(x) = \frac{1}{T}\sum_{t=1}^T \hat{p}_t(x)$; and
\item Patch Dispersion $1 - c(x)$ (equivalently $-c(x)$ up to an additive constant), whose AUROC equals $1$ minus Patch Coherence AUROC.
\end{itemize}

\paragraph{Fitted detectors and BatchNorm folding.}
Unimodal label-free Mahalanobis (Maha-1) fits a single global Gaussian to unnormalized ID features---unlike the supervised class-conditional Gaussians of \citet{lee2018simple}---using trace-shrunk covariance $\hat{\Sigma} + 0.1(\mathrm{tr}\,\hat{\Sigma}/d)I_d$. Multi-cluster SSD \citep{sehwag2021ssd} fits $K$ $k$-means clusters on $\ell_2$-normalized features (or unnormalized features in factorized controls) with either per-cluster trace-shrunk precision matrices or one shared pooled precision matrix (Tied-SSD). Deep $k$-NN \citep{sun2022out} uses $k = 50$ nearest neighbors on $\ell_2$-normalized features. On BatchNorm models (CIFAR-10 ResNet-10, CIFAR-10 ViT-Tiny/4, and the BatchNorm Imagenette ViT-S/16 controls), running mean and variance are folded into adjacent convolutional or linear weights before evaluation so test-time Jacobians are deterministic and strictly per-image.

\paragraph{Vision preprocessing, CIFAR-10 pixel jitter, and Imagenette GPU multi-crop recipe.}
On foundation ViTs, native splits (Imagenette, NINCO, DTD, and iNaturalist-OOD) use standard \texttt{Resize(256) + CenterCrop(224)}. Diagnostic low-resolution splits (CIFAR-100, SVHN, and 3-channel MNIST) are bilinearly upsampled to $224 \times 224$ under ImageNet RGB normalization, or to $98 \times 98$ ($7 \times 7$ patches at $P = 14$) in the DINOv2 noise and exact-SVD audit to keep exact \texttt{float64} SVD and six-level noise sweeps tractable. On CIFAR-10, all six ResNet-10 view arms (Geom, A-Crop, Crop, G+Col, C+Col, and A-C+Col) and ViT-Tiny/4 include identical mild Gaussian pixel jitter ($\sigma_{\mathrm{noise}} = 0.02$) alongside their spatial and color transforms.

All five 3-seed Imagenette ViT-S/16 runs (Table~\ref{tab:lejepa224_ablation}; seeds 42--44) train for 200 epochs with $B=128$, $S=1{,}024$, $M=17$, stochastic depth $0.1$, AdamW ($\mathrm{lr}=5\times 10^{-4}$, $\beta_2=0.999$), zero weight decay on the final 64D linear head, and symmetric $2{:}6$ 8-view MSE around the two-global-view mean \citep[Eq.~7]{balestriero2025lejepa}. Starting from our reference ViT-S/16 baseline Ref-H64 ($\lambda_{\mathrm{ref}}=0.02 \implies \lambda_{\mathrm{eff}}=0.723$, evaluation-folded \texttt{BatchNorm1d} projector $384{\to}2048{\to}2048{\to}64$, attached target center), Ref-NoBN removes projector BatchNorm, Ref-$\lambda_{.931}$ raises $\lambda_{\mathrm{ref}}$ to $2/21$ ($\lambda_{\mathrm{eff}}=256/275 \approx 0.931$, $c_{128} \approx 13.10$), Ref-NoBN-$\lambda_{.931}$ combines both changes, and Ref-StopGrad detaches the two-global-view target mean. To train all 15 200-epoch ViT-S/16 checkpoints without CPU data-loader bottlenecks, views are sampled on GPU from a RAM-cached image bank with the following exact approximations relative to CPU \texttt{torchvision} pipelines:
\begin{itemize}
\item Training images are pre-cropped once into a \texttt{uint8} RAM bank via \texttt{Resize(320) + CenterCrop(320)} prior to stochastic multi-crop sampling ($[0.30, 1.0]$ global $224^2$ area, $[0.05, 0.30]$ local $96^2$ area, log-uniform aspect ratio in $[3/4, 4/3]$).
\item Horizontal and vertical affine crop scales $(s_w, s_h)$ are clamped independently to $[0.05, 1.0]$ and resampled via bilinear \texttt{grid\_\allowbreak sample} with border padding (\texttt{align\_\allowbreak corners=\allowbreak False}) and no antialiasing.
\item Color jitter ($p=0.8$) applies brightness and contrast scaling in $[0.6, 1.4]$, luma saturation in $[0.8, 1.2]$, and multiplicative per-channel RGB gain in $[0.9, 1.1]$ in place of HSV hue rotation, followed by grayscale ($p=0.2$), a separable $5\times 5$ binomial blur ($\sigma=1.0$\,px, $p=0.5$), and solarize above $0.5$ ($p=0.2$) uniformly across all 8 views.
\end{itemize}
Frozen linear probes use standardized multinomial logistic regression on FashionMNIST and the 3-stage CIFAR-10 ResNet, and 80-epoch \texttt{LayerNorm + Linear} probes \citep[matching][]{balestriero2025lejepa} on CIFAR-10 ResNet-10, CIFAR-10 ViT-Tiny/4, and all $224^2$ Imagenette ViT backbones and heads. Under Remark~\ref{rem:batch_d}'s $B\times$ scaling, CUDA vision runs use native \texttt{bfloat16} autocast and scale gradient-clipping thresholds and AdamW $\epsilon_{\mathrm{opt}} = 10^{-10} c_B$ by $c_B$ (Figure~\ref{fig:app_confounders}a, Table~\ref{tab:app_cifar_b}).

\paragraph{Synthetic benchmarks and RealNVP4D high-invariance rebound.}
In 1D, the equal-width bimodal mixture is $p(x) = 0.6\mathcal{N}(-1.5, 0.25^2) + 0.4\mathcal{N}(1.5, 0.25^2)$, the unequal-width mixture is $0.5\mathcal{N}(-1.5, 0.12^2) + 0.5\mathcal{N}(1.5, 0.60^2)$, and the symmetric folding control parameterizes $f_{\mathrm{fold}}(x) = \mathrm{MLP}(\sqrt{x^2 + 10^{-6}})$. In 4D, AnisotropicGMM is a 6-component Gaussian mixture with weights $(0.28, 0.24, 0.18, 0.14, 0.09, 0.07)$ and component scales $(0.22, 0.28, 0.55, 0.65, 1.15, 1.40)$, whose sharpest modes lie at $(\pm 1.6, 0, 0, 0)$ ($\sigma_{\mathrm{mode}}=0.22$). Spiral-8 ($D=8$) embeds a 3-mode 1D Gaussian mixture along $u \mapsto ((0.6+0.35u)\cos 1.3u, \allowbreak (0.6+0.35u)\sin 1.3u, \allowbreak 0.7\cos 0.55u, \allowbreak 0.45u-1.2)$ orthogonally into $\mathbb{R}^8$ with isotropic $\sigma=0.18$ Gaussian noise, evaluating marginal $\log p(x)$ via 1,600-point quadrature on $u \in [-2, 9.5]$. RealNVP4D composes six alternating masked affine coupling layers with coupling log-scales bounded in $(-8, 8)$ via $8\tanh(\cdot/8)$, followed by a learnable diagonal output scale-and-shift $z = h \odot e^\gamma + \beta$ ($\gamma, \beta \in \mathbb{R}^4$). At $\rho_{\mathrm{inv}} \ge 249$ in Figure~\ref{fig:phase}c, strong invariance drives the bounded coupling layers back toward the identity ($h(x) \approx x$) while $e^\gamma$ absorbs global amplitude shrinkage with a spatially constant log-determinant, restoring the input density ordering.

\paragraph{Alternative regularizers (KoLeo, VICReg) and PatchShuf grids.}
In Table~\ref{tab:app_koleo_vicreg}, Euclidean Gaussian KoLeo \citep[adapted from spherical KoLeo in][]{sablayrolles2019spreading} pairs quadratic Gaussian confinement with Kozachenko--Leonenko nearest-neighbor repulsion, $\mathcal{R}_{\mathrm{KoLeo}}(Z) = \frac{1}{2 B d}\sum_{b=1}^B \|z_b\|_2^2 - \allowbreak \frac{1}{B}\sum_{b=1}^B \log\max(\min_{b' \ne b}\|z_b - z_{b'}\|_2, 10^{-6})$, while VICReg \citep{bardes2022vicreg} uses $\mathcal{R}_{\mathrm{VICReg}}(Z) = \frac{1}{d}\sum_{k=1}^d \max(0, 1 - \sqrt{\mathrm{Var}(z_k) + 10^{-4}}) + \allowbreak \frac{1}{25\,d}\sum_{j \ne k}\widehat{\mathrm{Cov}}(Z)_{jk}^2$.
PatchShuf permutes non-overlapping $4 \times 4$ tile grids per image ($7^2$-px on FashionMNIST, $8^2$-px on CIFAR-10, $56^2$-px on $224^2$ Imagenette, plus a token-aligned $7 \times 7$ grid of $32^2$-px tiles on $P=16$ ViTs), preserving exact per-image pixel histograms.

\section{Additional Experimental Notes for Section~\ref{sec:experiments}}
\label{app:detail}

This appendix records the quantitative checks and supplementary details for Section~\ref{sec:experiments} without repeating the schedules in Appendix~\ref{app:repro}.

\paragraph{1D folding and multi-scale mixtures (Section~\ref{sec:exp_synth}).}
On the equal-width $0.6/0.4$ mixture at $\pm 1.5$ ($\sigma_{\mathrm{mode}}=0.25$, $\sigma_{\mathrm{aug}}=0.065$, $\rho_{\mathrm{inv}}=33.7 > c_1(-1.5)=27.9$, tail-mass cap $+0.17$ from Eq.~\eqref{eq:slope_bound}; 3 seeds), unfolded ResMLP + SIGReg keeps the embedded modes $\Delta = 1.58$ apart and produces $\rho_{\mathrm{grid}} = -0.883 \pm 0.075$, whereas bijective KL yields $\rho_{\mathrm{grid}} = +0.753 \pm 0.005$ and $\rho_{X\sim p} = +0.349 \pm 0.022$.

For the symmetric fold $f_{\mathrm{fold}}(x) = g(|x|)$ at $B=512$ and $t_{\max}=3.0$, the folded input $|X|$ has Poincar\'e constant $C_{\mathrm{P}}(p_{|X|}) \approx \sigma_{\mathrm{mode}}^{-2} = 16$ ($\sigma_{\mathrm{mode}}^2 C_{\mathrm{P}}(p_{|X|}) \approx 1.00$). Proposition~\ref{prop:ceiling} Part~(3) then places the clean-anchor thresholds at $4 C_{3.0}^{(512)} / (\sigma_{\mathrm{mode}}^2 C_{\mathrm{P}}(p_{|X|})) \approx 3.09$ and $4\tilde{C}_{3.0}^{(512)} / (\sigma_{\mathrm{mode}}^2 C_{\mathrm{P}}(p_{|X|})) \approx 4.86$. Empirically, $f_{\mathrm{fold}}$ stays aligned inside the transition band under noisy views at $\rho_{\mathrm{inv}} = 4.0$ ($\rho_{X\sim p} = +0.829 \pm 0.011$) and collapses at $\rho_{\mathrm{inv}} = 33.7 > 4.86$ (mode log-slope $-9.28$). On the multi-scale mixture $0.5\mathcal{N}(-1.5, 0.12^2) + 0.5\mathcal{N}(1.5, 0.60^2)$, SIGReg gives $\rho_{X\sim p} = -0.865 \pm 0.028$ at $\rho_{\mathrm{inv}} = 8.42$ and $-0.461 \pm 0.091$ at $\rho_{\mathrm{inv}} = 16.93$, while KL gives $+0.639$ and $+0.609$.

\paragraph{4D and 8D mixtures (Section~\ref{sec:exp_synth}).}
On 4D AnisotropicGMM, rescaling $X' = sX$ ($s \in \{1, 2\}$; Corollary~\ref{cor:scaling}) shrinks the mean discrepancy between the two curves from $0.177$ when plotted against raw $\sigma_{\mathrm{aug}}$ to $|\Delta\rho| = 0.011$ when plotted against $\rho_{\mathrm{inv}}$ (Figure~\ref{fig:phase}c). Across $\rho_{\mathrm{inv}} \in [1.5\times 10^{-3}, 999]$, RealNVP4D + KL reaches $+0.939 \pm 0.008$ at $\rho_{\mathrm{inv}} = 2.30$ in the sweep and $+0.938 \pm 0.002$ in the separate 3-seed regularizer comparison of Table~\ref{tab:app_koleo_vicreg}. RealNVP4D + SIGReg drops to $-0.312 \pm 0.071$ before rebounding at $\rho_{\mathrm{inv}} \ge 249$ (Appendix~\ref{app:repro}), while ResMLP + SIGReg reaches $-0.895 \pm 0.009$ before its embedding variance collapses to $\mathrm{tr}\,\widehat{\mathrm{Cov}}(Z)/d = 7.4\times 10^{-7}$ at $\rho_{\mathrm{inv}} = 999$. In Table~\ref{tab:app_koleo_vicreg}, $4 \to 4$ Gaussian KoLeo scores $+0.912$ on RealNVP4D and $+0.960$ on ResMLP; reducing Spiral-8 from $8$ dimensions to $4$ drops KoLeo to $+0.297$, VICReg to $-0.542$, and SIGReg to $-0.528$.

\paragraph{FashionMNIST and CIFAR-10 supplements (Sections~\ref{sec:exp_vision}--\ref{sec:exp_cifar}).}
On FashionMNIST at $\lambda = 0.50$, Top-1 reaches $0.884$ on KMNIST and the validation-gap prefix averages $\bar{m}_{\mathrm{ID}}^* = 1.4$ (Table~\ref{tab:app_fmnist_spec}). On 200-epoch CIFAR-10 ResNet-10 under C+Col (Table~\ref{tab:app_cifar200}), $h_{256}$ VJP-16 scores $0.032$ on SVHN; on PatchShuf, $h_{256}$ VJP-16 still detects $8\times 8$ tile seams ($0.805$), whereas global average pooling leaves $h_{256}$ SSD-10 near chance ($0.478$). On 400-epoch CIFAR-10 ViT-Tiny/4 (Table~\ref{tab:app_clean_vit}), $z_{32}$ Top-1 inverts alongside Full across SVHN ($0.024$), token-aligned PatchShuf ($0.270$), and CIFAR-100 ($0.288$).

\paragraph{$224^2$ ViT protocol, active-rank SVD floors, and ImageNet-1K clustering (Section~\ref{sec:exp_foundation}).}
Tables~\ref{tab:foundation} and~\ref{tab:lejepa224_ablation} evaluate OOD AUROC on $n=500$ images per split and embedding diagnostics on all $N=3{,}925$ Imagenette validation images. Log-volume uses no ID fit set ($N_{\mathrm{fit}}=0$), while SSD fits on $N_{\mathrm{fit}}=1{,}000$ $\ell_2$-normalized ID embeddings. Imagenette CLS linear-probe accuracies on frozen backbones, with published or online ImageNet-1K accuracies in brackets, are: LJ-S $97.0\%$ [$66.0\%$], LJ-B $98.3\%$ [$72.0\%$], DINO-K/16 $98.6\%$ [$73.9\%$], DINO-S/16 $98.9\%$ [$77.0\%$], IJ-H/14 $98.2\%$ [$79.3\%$], and Dv2-S/14$^{\S}$ $99.3\%$ [$81.1\%$]. In Table~\ref{tab:foundation}, Parts~A1--A3 of Table~\ref{tab:app_l2_cluster_controls}, and Table~\ref{tab:app_grid7}, as well as Figure~\ref{fig:vit}a, 3-seed Ref uncertainties combine cross-seed SD ($\approx .000\text{--}.011$, with $.049$ on Ref-NoBN-$\lambda_{.931}$ raw SSD-10 DTD) with per-seed test-set SE ($\approx .012\text{--}.020$) in quadrature ($\mathrm{SE}_{\mathrm{tot}} = (\mathrm{SD}_{\mathrm{seed}}^2 + \overline{\mathrm{SE}}_{\mathrm{boot}}^2)^{1/2}$) so they are directly comparable to single-checkpoint SEs, whereas Table~\ref{tab:lejepa224_ablation} and the remaining multi-seed tables in Appendix~\ref{app:tables} report pure cross-seed SDs on trained runs.

In the exact \texttt{float64} active-rank audit on $n=100$ images (Table~\ref{tab:app_cls_exact384}), single-token post-LN CLS readouts hit the singular-value floor $\mathrm{mean}_{\mathrm{ID}}(\log\sigma_{384}) = -13.82 = \log(10^{-6})$ on the exact null direction and $\mathrm{mean}_{\mathrm{ID}}(\log\sigma_{383}) \in [-13.82, -8.78]$ on the $O(\epsilon)$ radial direction. Mean-pooled post-LN I-JEPA-H/14 hits $\mathrm{mean}_{\mathrm{ID}}(\log\sigma_{1280}) = -13.81$ while keeping $\mathrm{mean}_{\mathrm{ID}}(\log\sigma_{1279}) = -6.08$ active; increasing sketch size to VJP-64 on I-JEPA-H/14 still leaves a $+3{,}506.0$-nat upward bias relative to $S_{1:1279}$ and $.405/.384/.619$ AUROC on PatchShuf, NINCO, and DTD. Pre-LN Jacobians remain full-rank throughout, with $\mathrm{mean}_{\mathrm{ID}}(\log\sigma_{384}) \in [-6.69, -5.20]$ on CLS backbones and $\mathrm{mean}_{\mathrm{ID}}(\log\sigma_{1280}) = -3.83$ on I-JEPA-H/14.

In the 1,000-class ImageNet-1K fit of Tables~\ref{tab:in1k_main} and~\ref{tab:app_imagenet1k_controls} ($N_{\mathrm{fit}}=45{,}000$, $n_{\mathrm{ID}}=1{,}000$), $K=10$ averages $n_c = 4{,}500 > d$ samples per cluster on every readout, so SSD-10's near-chance scores ($0.511\text{--}0.527$ on LJ-S/B H64 and DINO-K/16) stem from merging 1,000 classes into 10 coarse centroids rather than ill-conditioned covariance estimates. Raising $K$ to $50\text{--}100$ or switching to Deep $k$-NN recovers $0.531\text{--}0.717$ across the ImageNet-1K LeJEPA and DINO readouts ($0.528\text{--}0.661$ under Tied-SSD-100, and $0.738\text{--}0.777$ on DINOv2-S/14$^{\S}$), whereas $\ell_2$-normalized fitted detectors stay at $0.490$ or below on mean-pooled I-JEPA-H/14 because radial projection removes the patch-agreement norm captured by $+\|h_{\mathrm{pre}}\|_2$ ($0.850$) and $s_{\mathrm{rad}}$ ($0.651$).

\section{Quadrature, Normalization, and Observation-Noise Audits}
\label{app:confounders}

\begin{figure}[htb]
\centering
\includegraphics[width=\linewidth]{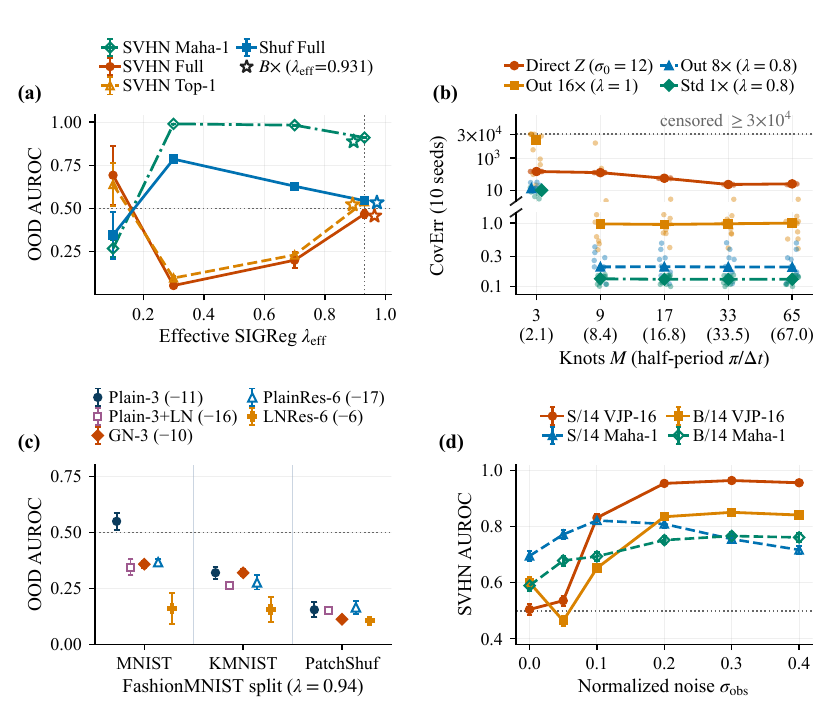}
\caption{\textbf{Minibatch-$B$ scaling equivalence and controlled implementation/architectural audits.}
\textbf{(a)} CIFAR-10 $\lambda_{\mathrm{eff}}$-sweep overlaying matched $B\times$-scaled runs ($\star$, offset horizontally for legibility) at $\lambda_{\mathrm{eff}} = 0.931$ ($c_{256}=13.75$).
\textbf{(b)} 10-seed Epps--Pulley Nyquist audit at $t_{\max}=3$ showing Nyquist half-period $\pi/\Delta t$ in parentheses; points on the dotted $3\times 10^4$ line are right-censored (individual $M=3, 16\times$ seeds exceed $6\times 10^8$): \texttt{lite\_ssl}'s $M=3$ grid ($2.1$) aliases at $1\times$ initialization, whereas \texttt{lejepa}'s default $M=17$ ($16.8$) is alias-free across $1\times$ and $8\times$.
\textbf{(c)} FashionMNIST normalization audit at $\lambda=0.94$ across Plain-3, Plain-3 + LN, GN-3, PlainRes-6, and LNRes-6 (legend parentheses give centered contrast shifts $\Delta s_{\mathrm{ctr}}$ in nats).
\textbf{(d)} Frozen Pre-LN DINOv2 observation-noise sweep ($\sigma_{\mathrm{obs}} \in [0, 0.40]$) on $98^2$ ($7\times 7$ patch) CIFAR-10 vs.\ SVHN.}
\label{fig:app_confounders}
\end{figure}

\paragraph{Diagnostic 1: Quadrature aliasing on coarse SIGReg grids.}
A 3-point Epps--Pulley grid on $[0, 3]$ aliases at standard encoder initialization, whereas $M \ge 17$ eliminates aliasing across normal initialization scales. Uniform $M$-knot trapezoidal quadrature on $[0, t_{\max}]$ ($\Delta t = t_{\max}/(M-1)$) samples $\cos(h t_j)$ at harmonics of $\Delta t$, introducing a Nyquist half-period $\pi/\Delta t$ and exact $(2\pi/\Delta t)\mathbb{Z}$ translation periodicity in 1D (Appendix~\ref{app:lean}; \citealp{chen2026why}). An early snippet in \citet{balestriero2025lejepa} used \texttt{linspace(-5,5,17)} ($t_{\max}=5, M=9$ folded knots, $\pi/\Delta t = 5.03$), while the official \texttt{galilai-group/lejepa} library defaults to \texttt{linspace(0,3,17)} ($t_{\max}=3, M=17$, $\pi/\Delta t = 16.76$) and Open-Knowledge-AI's \texttt{lite\_ssl} uses a 5-point $[-3, 3]$ grid ($t_{\max}=3, M=3$ folded knots, $\pi/\Delta t = 2.09$).

We benchmark these grids on 4D AnisotropicGMM ResMLPs at $1\times$, $8\times$, and $16\times$ output-layer initialization and on directly optimized free particles $Z \in \mathbb{R}^{512 \times 4}$ drawn from $\mathcal{N}(0, 12^2 I_4)$ (Direct $Z$; Figure~\ref{fig:app_confounders}b, Table~\ref{tab:app_nyquist}). Across 10 seeds, \texttt{lite\_ssl}'s $M=3$ grid aliases on $10/10$ ResMLP seeds even at unscaled $1\times$ initialization ($\mathrm{CovErr} = 9.32 \pm 3.99$, median $10.31$), whereas \texttt{lejepa}'s $t_{\max}=3, M=17$ grid produces $0/10$ aliased seeds at both $1\times$ ($0.129 \pm 0.020$) and $8\times$ ($0.245 \pm 0.115$). At $t_{\max}=5$, $M=9$ is alias-free at $1\times$ ($0.136 \pm 0.023$) and aliases only under unclipped $8\times$--$16\times$ weight inflation or on Direct $Z$. On Direct $Z$, $M \ge 33$ cuts lattice escapes from $97.9\%$ to $11.6\%$; the remaining $\mathrm{CovErr} \approx 23\text{--}25$ plateau at $M \in \{33, 65\}$ reflects slow $O(1/|z|)$ Riemann--Lebesgue gradient decay on far $\sigma_0=12$ outliers within 400 Adam steps.

\paragraph{Diagnostic 2: Normalization contrast scaling vs.\ view contraction.}
Normalization-free ConvNets already invert strongly on PatchShuf, while inserting a post-hoc LayerNorm adds a secondary $1/\mathrm{std}(h)$ contrast penalty against high-contrast OOD digits. Dividing centered activations by per-sample standard deviation in GroupNorm \citep{wu2018group} and LayerNorm \citep{ba2016layernorm} scales $J_f$ inversely with feature contrast: mean-preserving $\alpha\in\{1.25,0.80\}$ rescaling predicts $-32\ln(1.25/0.80)=-14.28$ nats on a homogeneous 32D head, whereas raw $2\times$ pixel scaling of $[-1,1]$ inputs also drives PlainRes-6 into SiLU saturation ($-99.5$ nats vs.\ $-17.4$ under centered contrast).

Figure~\ref{fig:app_confounders}c and Table~\ref{tab:app_norm} compare normalization-free Plain-3 and PlainRes-6 against GroupNorm (GN-3: 4/8/8 groups; LNRes-6: pre-activation \texttt{GroupNorm(1, C)} across $(C,H,W)$) and a parameter-free LayerNorm inserted before the frozen Plain-3 head (Plain-3 + LN). At fixed representation quality ($\mathrm{LP}_{32}=70.0\%$ vs.\ $69.8\%$), Plain-3 + LN shifts $\Delta s_{\mathrm{ctr}}$ from $-11.2$ to $-16.1$ nats, strengthens contrast anti-correlation from $-0.278$ to $-0.361$, and lowers MNIST AUROC from $0.549$ to $0.344$, yet PatchShuf is already inverted on unnormalized Plain-3 ($0.155$). Retrained GN-3 and LNRes-6 soften $\Delta s_{\mathrm{ctr}}$ ($-9.7$ and $-6.0$ nats) because learned biases and residual skips break scale homogeneity, while retraining normalized layers under $\sigma=0.08$ view noise lowers $\mathrm{LP}_{32}$ to $57.2\%$ and $47.7\%$ and MNIST AUROC to $0.358$ and $0.160$.

\begin{table}[htb]
\centering
\caption{\textbf{FashionMNIST normalization and centered-contrast audit at $\lambda = 0.94$.} Mean $\pm$ SD across 3 seeds ($n=1{,}000$/split). $\Delta s_{\mathrm{ctr}} \equiv \mathbb{E}[s_{\mathrm{vol}}(X^{(1.25)}) - s_{\mathrm{vol}}(X^{(0.80)})]$ measures mean-preserving contrast sensitivity ($X^{(\alpha)} = \bar{X} + \alpha(X - \bar{X})$); Plain-3 + LN applies parameter-free LayerNorm to frozen Plain-3 features before the 32D linear head, and LNRes-6 applies pre-activation \texttt{GroupNorm(1, C)} across $(C,H,W)$.}
\label{tab:app_norm}
\footnotesize
\setlength{\tabcolsep}{2.6pt}
\begin{tabular}{@{}lccccccc@{}}
\toprule
Architecture & MN $S_{1:32}$ & KM $S_{1:32}$ & Shuf $S_{1:32}$ & $\mathrm{LP}_{32}$ (\%) & $\mathrm{LP}_{2048}$ (\%) & $\rho(s_{\mathrm{vol}}, \log\mathrm{std})$ & $\Delta s_{\mathrm{ctr}}$ (nats) \\
\midrule
Plain-3 & $.549{\pm}.038$ & $.320{\pm}.026$ & $.155{\pm}.033$ & $70.0{\pm}1.5$ & $88.2{\pm}0.1$ & $-.278{\pm}.165$ & $-11.2{\pm}1.0$ \\
Plain-3 + LN & $.344{\pm}.035$ & $.264{\pm}.009$ & $.152{\pm}.006$ & $69.8{\pm}1.5$ & $88.2{\pm}0.1$ & $-.361{\pm}.109$ & $-16.1{\pm}1.0$ \\
GN-3 & $.358{\pm}.016$ & $.319{\pm}.015$ & $.112{\pm}.007$ & $57.2{\pm}2.7$ & $89.0{\pm}0.1$ & $-.046{\pm}.039$ & $-9.7{\pm}0.4$ \\
PlainRes-6 & $.366{\pm}.015$ & $.276{\pm}.032$ & $.165{\pm}.030$ & $62.1{\pm}1.5$ & $88.2{\pm}0.1$ & $-.271{\pm}.161$ & $-17.4{\pm}3.0$ \\
LNRes-6 & $.160{\pm}.070$ & $.155{\pm}.057$ & $.105{\pm}.005$ & $47.7{\pm}3.2$ & $88.1{\pm}0.4$ & $-.067{\pm}.041$ & $-6.0{\pm}1.1$ \\
\bottomrule
\end{tabular}
\end{table}

\paragraph{Diagnostic 3: Input noise and upsampling blur on Pre-LN ViTs.}
Adding post-hoc Gaussian input noise to Pre-LN ViTs floors low-contrast patch variance and creates spurious OOD separation on smooth SVHN digits, whereas bilinear upsampling blur inflates $1/\mathrm{std}(h_0)$ in the opposite direction. Sweeping additive evaluation noise $x+\sigma_{\mathrm{obs}}\xi$ ($\xi \sim \mathcal{N}(0, I_D)$, $\sigma_{\mathrm{obs}}\in[0,0.40]$) on frozen DINOv2-S/14 and B/14 with $98^2$ CIFAR-10 ID ($7\times 7$ patches; Figure~\ref{fig:app_confounders}d, Table~\ref{tab:app_vit_noise}) cleanly separates VJP-16 sketch bias at $\sigma_{\mathrm{obs}}=0$ from Pre-LN contrast attenuation under noise. At $\sigma_{\mathrm{obs}} = 0$, DINOv2-S/14's near-chance SVHN VJP-16 score ($0.482 \pm 0.042$ at $n=100$; $0.505 \pm 0.018$ at $n=500$) is a sketch artifact: exact \texttt{float64} post-LN $S_{1:382}$ already reaches $0.816 \pm 0.030$ and pre-LN $S_{1:384}$ reaches $0.749 \pm 0.034$ ($0.590 \pm 0.039$ on $98^2$ PatchShuf).

When $\sigma_{\mathrm{obs}} \ge 0.10$ (following a small $\sigma_{\mathrm{obs}} = 0.05$ dip on B/14 from $0.601$ to $0.464$), observation noise floors the first-block token standard deviation $s_0 = (\mathrm{Var}(h_0) + c_W\sigma_{\mathrm{obs}}^2)^{1/2}$ ($c_W > 0$), shrinking $1/s_0$ much faster on smooth SVHN digits than on textured CIFAR-10 scenes. As a result, SVHN VJP-16 jumps to $0.965$ on S/14 and $0.851$ on B/14 at $\sigma_{\mathrm{obs}} = 0.30$ while contrast-matched CIFAR-100 barely moves ($0.554 \to 0.600$ and $0.574 \to 0.579$) and $\rho(s_{\mathrm{vol}}, s_{\mathrm{rad}})$ turns negative ($-0.311, -0.433$). At $224\times 224$ on DINOv2-S/14, $\sigma_{\mathrm{obs}}=0.30$ likewise lifts upsampled SVHN VJP-16 from $0.004\pm0.002$ to $0.524\pm0.026$, whereas $32^2 \to 224^2$ interpolation blur acts in reverse by suppressing high-frequency patch variance $\mathrm{Var}(h_0)$ and inflating Pre-LN $1/\mathrm{std}(h_0)$ by $+334$ to $+837$ nats across CLS and patch backbones, shifting upsampled OOD AUROCs until ID images are matched-blurred (Table~\ref{tab:app_upsampled_blur}, Parts~A--B).

\section{Extended Empirical Tables}
\label{app:tables}

Tables~\ref{tab:app_koleo_vicreg}--\ref{tab:app_vit_noise} report the complete multi-seed mean $\pm$ SD and bootstrap SE results referenced in Sections~\ref{sec:exp_synth}--\ref{sec:exp_foundation} and Appendix~\ref{app:confounders}.

\begin{table}[!htbp]
\centering
\caption{\textbf{Dimension-preserving ($D=d=4$) vs.\ dimension-reducing ($D=8, d=4$) regularizer controls across exact KL, Gaussian KoLeo, VICReg, and SIGReg.} Mean $\pm$ SD across seeds 42--44 ($n=1{,}000$, $\lambda=0.15$; $\rho_{\mathrm{inv}}=2.30$ on $4{\to}4$, and the last two columns have SD $\le .02$).}
\label{tab:app_koleo_vicreg}
\footnotesize
\setlength{\tabcolsep}{4.8pt}
\begin{tabular}{@{}lccccc@{}}
\toprule
Model + Regularizer & $\rho(s_{\mathrm{vol}}, \log p)\uparrow$ & $\rho(s_{\mathrm{CoV}}, \log p)\uparrow$ & RankMe $\uparrow$ & $\mathrm{tr}\,\widehat{\mathrm{Cov}}/d$ & CovErr $\downarrow$ \\
\midrule
\multicolumn{6}{@{}l}{\emph{Part A: AnisotropicGMM ($D = 4 \to d = 4$, $\rho_{\mathrm{inv}}=2.30$)}} \\
RealNVP4D + Exact KL & $+.938{\pm}.002$ & $+.976{\pm}.001$ & $3.99{\pm}0.00$ & $0.69$ & $0.32$ \\
RealNVP4D + KoLeo & $+.912{\pm}.002$ & $+.946{\pm}.003$ & $3.99{\pm}0.01$ & $0.65$ & $0.36$ \\
RealNVP4D + SIGReg & $-.312{\pm}.071$ & $-.025{\pm}.065$ & $4.00{\pm}0.00$ & $0.79$ & $0.22$ \\
ResMLP + KoLeo & $+.960{\pm}.004$ & $+.967{\pm}.002$ & $4.00{\pm}0.00$ & $0.66$ & $0.35$ \\
ResMLP + VICReg & $-.792{\pm}.024$ & $-.420{\pm}.090$ & $4.00{\pm}0.00$ & $1.14$ & $0.18$ \\
ResMLP + SIGReg & $-.867{\pm}.021$ & $-.720{\pm}.089$ & $4.00{\pm}0.00$ & $0.80$ & $0.22$ \\
\midrule
\multicolumn{6}{@{}l}{\emph{Part B: Spiral-8 ($D = 8 \to d = 4$, $\lambda=0.15$)}} \\
ResMLP + KoLeo & $+.297{\pm}.024$ & $+.639{\pm}.007$ & $3.97{\pm}0.02$ & $0.59$ & $0.43$ \\
ResMLP + VICReg & $-.542{\pm}.024$ & $-.145{\pm}.098$ & $3.87{\pm}0.19$ & $1.19$ & $0.41$ \\
ResMLP + SIGReg & $-.528{\pm}.052$ & $-.022{\pm}.082$ & $3.99{\pm}0.02$ & $0.79$ & $0.25$ \\
\bottomrule
\end{tabular}
\end{table}

\begin{table}[!htbp]
\centering
\caption{\textbf{FashionMNIST spectral-truncation sweep.} Mean $\pm$ SD across 5 seeds ($n=1{,}000$/split, $\lambda_{\mathrm{eff}}=\lambda$).}
\label{tab:app_fmnist_spec}
\footnotesize
\setlength{\tabcolsep}{5.5pt}
\begin{tabular}{@{}rc cccc@{}}
\toprule
Part A: MNIST ($\uparrow$) & $\bar{m}_{\mathrm{ID}}^*$ & Top-1 & $S_{1:m_{\mathrm{ID}}^*}$ & VJP-8 & $h_{256}$ Maha-1 \\
\midrule
$\lambda = 0.10$ & $1.0$ & $.960{\pm}.010$ & $.960{\pm}.010$ & $.361{\pm}.058$ & $.927{\pm}.005$ \\
$\lambda = 0.25$ & $1.0$ & $.957{\pm}.012$ & $.957{\pm}.012$ & $.415{\pm}.042$ & $.931{\pm}.007$ \\
$\lambda = 0.50$ & $1.4$ & $.927{\pm}.025$ & $.903{\pm}.074$ & $.307{\pm}.079$ & $.920{\pm}.013$ \\
$\lambda = 0.70$ & $3.6$ & $.893{\pm}.026$ & $.783{\pm}.035$ & $.383{\pm}.048$ & $.919{\pm}.034$ \\
$\lambda = 0.85$ & $4.8$ & $.909{\pm}.037$ & $.805{\pm}.066$ & $.540{\pm}.089$ & $.892{\pm}.033$ \\
$\lambda = 0.94$ & $5.4$ & $.909{\pm}.030$ & $.875{\pm}.036$ & $.727{\pm}.084$ & $.818{\pm}.027$ \\
$\lambda = 0.98$ & $3.0$ & $.840{\pm}.025$ & $.838{\pm}.024$ & $.787{\pm}.047$ & $.865{\pm}.023$ \\
\bottomrule
\end{tabular}
\vspace{4pt}

\begin{tabular}{@{}rc cccc@{}}
\toprule
Part B: PatchShuf ($\uparrow$) & $\bar{m}_{\mathrm{ID}}^*$ & Top-1 & $S_{1:m_{\mathrm{ID}}^*}$ & VJP-8 & $h_{256}$ Maha-1 \\
\midrule
$\lambda = 0.10$ & $1.0$ & $.909{\pm}.006$ & $.909{\pm}.006$ & $.284{\pm}.051$ & $.921{\pm}.009$ \\
$\lambda = 0.25$ & $1.0$ & $.906{\pm}.017$ & $.906{\pm}.017$ & $.242{\pm}.038$ & $.944{\pm}.005$ \\
$\lambda = 0.50$ & $1.4$ & $.870{\pm}.019$ & $.846{\pm}.060$ & $.279{\pm}.075$ & $.929{\pm}.006$ \\
$\lambda = 0.70$ & $3.6$ & $.824{\pm}.014$ & $.695{\pm}.033$ & $.313{\pm}.030$ & $.913{\pm}.006$ \\
$\lambda = 0.85$ & $4.8$ & $.795{\pm}.011$ & $.629{\pm}.064$ & $.302{\pm}.036$ & $.905{\pm}.015$ \\
$\lambda = 0.94$ & $5.4$ & $.760{\pm}.032$ & $.607{\pm}.075$ & $.348{\pm}.061$ & $.896{\pm}.012$ \\
$\lambda = 0.98$ & $3.0$ & $.695{\pm}.051$ & $.642{\pm}.125$ & $.402{\pm}.066$ & $.929{\pm}.005$ \\
\bottomrule
\end{tabular}
\end{table}

\begin{table}[!htbp]
\centering
\caption{\textbf{Monte Carlo view-averaged JEPA-SCORE control.} Evaluated on $n=200$/split (3 seeds 42--44 on FashionMNIST, CIFAR-10, and Imagenette Ref controls; $1{,}000$-bootstrap SEs on frozen LJ-S H64). Compares clean plug-in $s_{\mathrm{vol}}(x)$ against arithmetic view-averaging $\frac{1}{V_{\mathrm{eval}}}\sum_{v=1}^{V_{\mathrm{eval}}} s_{\mathrm{vol}}(g_v(x))$ and \citet[Eq.~4]{balestriero2025gaussian}'s log-harmonic estimator $-\log(\frac{1}{V_{\mathrm{eval}}}\allowbreak\sum_{v=1}^{V_{\mathrm{eval}}} e^{-s_{\mathrm{vol}}(g_v(x))})$ across $V_{\mathrm{eval}}$ stochastic training views. CIFAR-10 ResNet-10 (200 ep) evaluates the A-C+Col checkpoint (Table~\ref{tab:app_cifar200}; $0.069$ plug-in SVHN on $n=200$), and CIFAR-10 3-stage ($\lambda_{\mathrm{eff}}=0.931$) serves as a near-chance non-inverted boundary control.}
\label{tab:app_view_avg}
\footnotesize
\setlength{\tabcolsep}{3.0pt}
\begin{tabular}{@{}llcccc@{}}
\toprule
Benchmark & OOD Split & Views $V_{\mathrm{eval}}$ & Plug-in $s_{\mathrm{vol}}$ & View-Mean & Log-Harmonic MC \\
\midrule
FashionMNIST ($\lambda=0.50$) & MNIST & $16$ & $.139{\pm}.017$ & $.120{\pm}.022$ & $.173{\pm}.031$ \\
FashionMNIST ($\lambda=0.50$) & PatchShuf & $16$ & $.065{\pm}.005$ & $.074{\pm}.008$ & $.101{\pm}.009$ \\
CIFAR-10 ResNet-10 (200 ep) & SVHN & $16$ & $.069{\pm}.003$ & $.111{\pm}.011$ & $.106{\pm}.005$ \\
CIFAR-10 ResNet-10 (200 ep) & PatchShuf & $16$ & $.305{\pm}.012$ & $.321{\pm}.010$ & $.319{\pm}.014$ \\
CIFAR-10 3-stage ($\lambda_{\mathrm{eff}}=0.931$) & SVHN & $16$ & $.517{\pm}.034$ & $.471{\pm}.014$ & $.462{\pm}.020$ \\
CIFAR-10 3-stage ($\lambda_{\mathrm{eff}}=0.931$) & PatchShuf & $16$ & $.574{\pm}.006$ & $.575{\pm}.021$ & $.574{\pm}.018$ \\
LJ-S H64 ($224^2$) & PatchShuf & $8$ & $.260{\pm}.026$ & $.225{\pm}.024$ & $.254{\pm}.025$ \\
LJ-S H64 ($224^2$) & NINCO & $8$ & $.346{\pm}.029$ & $.347{\pm}.027$ & $.370{\pm}.027$ \\
Ref-H64 (3s, $224^2$) & PatchShuf & $8$ & $.419{\pm}.003$ & $.392{\pm}.004$ & $.423{\pm}.002$ \\
Ref-H64 (3s, $224^2$) & NINCO & $8$ & $.357{\pm}.008$ & $.356{\pm}.006$ & $.378{\pm}.007$ \\
Ref-$\lambda_{.931}$ (3s, $224^2$) & PatchShuf & $8$ & $.388{\pm}.002$ & $.339{\pm}.002$ & $.379{\pm}.001$ \\
Ref-$\lambda_{.931}$ (3s, $224^2$) & NINCO & $8$ & $.354{\pm}.006$ & $.346{\pm}.003$ & $.379{\pm}.004$ \\
Ref-NoBN-$\lambda_{.931}$ (3s, $224^2$) & PatchShuf & $8$ & $.461{\pm}.004$ & $.436{\pm}.004$ & $.452{\pm}.008$ \\
Ref-NoBN-$\lambda_{.931}$ (3s, $224^2$) & NINCO & $8$ & $.474{\pm}.006$ & $.491{\pm}.010$ & $.495{\pm}.011$ \\
\bottomrule
\end{tabular}
\end{table}

\begin{table}[!htbp]
\centering
\caption{\textbf{Same-layer comparison on FashionMNIST 32D head $z_{32}$ and 256D pre-head features $h_{256}$.} Mean $\pm$ SD across 5 seeds 42--46 ($n=1{,}000$/split), contrasting unimodal Maha-1 with 10-cluster SSD-10 in a separate 5-seed run with $N_{\mathrm{fit}}=2{,}000$ training images held out to fit Maha-1, SSD-10, and $k$-NN.}
\label{tab:app_same_layer}
\footnotesize
\setlength{\tabcolsep}{5.2pt}
\begin{tabular}{@{}lr ccccc@{}}
\toprule
Part A: 32D SIGReg Head $z_{32}$ & $\lambda$ & Full ($S_{1:32}$) & Top-1 & Maha-1 & SSD-10 & $k$-NN \\
\midrule
MNIST OOD ($\uparrow$) & 0.10 & $.272{\pm}.024$ & $.961{\pm}.008$ & $.207{\pm}.065$ & $.959{\pm}.009$ & $.874{\pm}.015$ \\
 & 0.50 & $.146{\pm}.047$ & $.925{\pm}.019$ & $.231{\pm}.078$ & $.964{\pm}.015$ & $.613{\pm}.107$ \\
 & 0.85 & $.267{\pm}.067$ & $.910{\pm}.029$ & $.212{\pm}.049$ & $.954{\pm}.013$ & $.673{\pm}.065$ \\
 & 0.98 & $.682{\pm}.041$ & $.843{\pm}.022$ & $.264{\pm}.042$ & $.864{\pm}.046$ & $.704{\pm}.024$ \\
\midrule
FMNIST-PatchShuf ($\uparrow$) & 0.10 & $.180{\pm}.020$ & $.910{\pm}.006$ & $.263{\pm}.049$ & $.872{\pm}.013$ & $.843{\pm}.006$ \\
 & 0.50 & $.088{\pm}.011$ & $.868{\pm}.020$ & $.300{\pm}.033$ & $.866{\pm}.014$ & $.680{\pm}.045$ \\
 & 0.85 & $.120{\pm}.018$ & $.790{\pm}.007$ & $.360{\pm}.027$ & $.888{\pm}.021$ & $.806{\pm}.015$ \\
 & 0.98 & $.237{\pm}.052$ & $.696{\pm}.044$ & $.556{\pm}.059$ & $.893{\pm}.024$ & $.868{\pm}.015$ \\
\bottomrule
\end{tabular}
\vspace{4pt}

\begin{tabular}{@{}lr ccccc@{}}
\toprule
Part B: 256D Pre-Head $h_{256}$ & $\lambda$ & Full ($S_{1:256}$) & Top-1 & Maha-1 & SSD-10 & $k$-NN \\
\midrule
MNIST OOD ($\uparrow$) & 0.10 & $.267{\pm}.029$ & $.944{\pm}.016$ & $.929{\pm}.009$ & $.988{\pm}.004$ & $.928{\pm}.014$ \\
 & 0.50 & $.291{\pm}.034$ & $.826{\pm}.056$ & $.923{\pm}.019$ & $.991{\pm}.003$ & $.852{\pm}.035$ \\
 & 0.85 & $.478{\pm}.043$ & $.738{\pm}.082$ & $.891{\pm}.034$ & $.987{\pm}.003$ & $.871{\pm}.016$ \\
 & 0.98 & $.645{\pm}.035$ & $.749{\pm}.038$ & $.867{\pm}.024$ & $.980{\pm}.007$ & $.927{\pm}.012$ \\
\midrule
FMNIST-PatchShuf ($\uparrow$) & 0.10 & $.136{\pm}.007$ & $.873{\pm}.012$ & $.922{\pm}.012$ & $.959{\pm}.003$ & $.869{\pm}.014$ \\
 & 0.50 & $.096{\pm}.019$ & $.786{\pm}.048$ & $.929{\pm}.007$ & $.972{\pm}.005$ & $.874{\pm}.017$ \\
 & 0.85 & $.142{\pm}.022$ & $.666{\pm}.022$ & $.902{\pm}.016$ & $.970{\pm}.007$ & $.906{\pm}.014$ \\
 & 0.98 & $.295{\pm}.046$ & $.583{\pm}.073$ & $.929{\pm}.006$ & $.980{\pm}.005$ & $.943{\pm}.018$ \\
\bottomrule
\end{tabular}
\end{table}

\begin{table}[!htbp]
\centering
\caption{\textbf{200-epoch CIFAR-10 ResNet-10 augmentation ablation across all four OOD splits.} Mean $\pm$ SD across 3 seeds in \texttt{bfloat16} (folded evaluation BatchNorm, $\sigma_{\mathrm{noise}}=0.02$, $\lambda_{\mathrm{eff}} = 0.804$, $\bar{m}_{\mathrm{ID}}^* = 1.0$). Crop and C+Col use linear side-scale $[0.35, 1.0]$ (area $[0.1225, 1.0]$), while A-Crop and A-C+Col use area-fraction $[0.35, 1.0]$ ($\sqrt{\text{area}} \in [0.592, 1.0]$). All four OOD blocks report exact $z_{32}$ Full/Top-1 and $h_{256}$ VJP-16/SSD-10 uniformly.}
\label{tab:app_cifar200}
\footnotesize
\setlength{\tabcolsep}{6.0pt}
\begin{tabular}{@{}lcccc@{}}
\toprule
Views & $\mathrm{LP}_{256}$ (\%) & $\mathrm{LP}_{32}$ (\%) & $\mathrm{RankMe}$ ($z_{32}$) & $\mathrm{CovErr}$ ($z_{32}$) \\
\midrule
Geom & $54.1{\pm}0.4$ & $27.8{\pm}0.3$ & $31.8{\pm}0.0$ & $0.21{\pm}0.00$ \\
Crop & $61.8{\pm}0.4$ & $45.9{\pm}0.6$ & $31.8{\pm}0.0$ & $0.23{\pm}0.01$ \\
A-Crop & $60.4{\pm}0.4$ & $38.2{\pm}0.7$ & $31.9{\pm}0.0$ & $0.19{\pm}0.01$ \\
G+Col & $70.8{\pm}0.2$ & $54.9{\pm}0.9$ & $31.8{\pm}0.0$ & $0.22{\pm}0.01$ \\
C+Col & $80.0{\pm}0.2$ & $75.6{\pm}0.2$ & $31.7{\pm}0.0$ & $0.28{\pm}0.00$ \\
A-C+Col & $78.8{\pm}0.4$ & $69.6{\pm}0.5$ & $31.8{\pm}0.0$ & $0.20{\pm}0.00$ \\
\bottomrule
\end{tabular}
\vspace{4pt}

\setlength{\tabcolsep}{2.25pt}
\begin{tabular}{@{}l@{\hspace{4pt}}cccc@{\hspace{4pt}}cccc@{}}
\toprule
& \multicolumn{4}{c@{\hspace{4pt}}}{\textbf{Part A: SVHN AUROC ($\uparrow$)}} & \multicolumn{4}{c@{}}{\textbf{Part B: PatchShuf AUROC ($\uparrow$)}} \\
\cmidrule(r{4pt}){2-5} \cmidrule(l{0pt}){6-9}
Views & $z$ Full & $z$ T-1 & $h$ V16 & $h$ SSD & $z$ Full & $z$ T-1 & $h$ V16 & $h$ SSD \\
\midrule
Geom & $.585{\pm}.033$ & $.737{\pm}.006$ & $.945{\pm}.011$ & $.729{\pm}.017$ & $.568{\pm}.014$ & $.497{\pm}.007$ & $.376{\pm}.027$ & $.551{\pm}.009$ \\
Crop & $.127{\pm}.008$ & $.238{\pm}.014$ & $.080{\pm}.012$ & $.924{\pm}.009$ & $.504{\pm}.009$ & $.634{\pm}.008$ & $.698{\pm}.009$ & $.569{\pm}.005$ \\
A-Crop & $.169{\pm}.017$ & $.551{\pm}.024$ & $.365{\pm}.060$ & $.823{\pm}.018$ & $.485{\pm}.007$ & $.687{\pm}.004$ & $.570{\pm}.022$ & $.687{\pm}.007$ \\
G+Col & $.231{\pm}.016$ & $.192{\pm}.011$ & $.168{\pm}.015$ & $.924{\pm}.013$ & $.367{\pm}.012$ & $.545{\pm}.003$ & $.613{\pm}.011$ & $.625{\pm}.009$ \\
C+Col & $.050{\pm}.002$ & $.071{\pm}.003$ & $.032{\pm}.002$ & $.975{\pm}.004$ & $.347{\pm}.017$ & $.554{\pm}.020$ & $.805{\pm}.021$ & $.478{\pm}.117$ \\
A-C+Col & $.078{\pm}.002$ & $.082{\pm}.004$ & $.066{\pm}.008$ & $.910{\pm}.027$ & $.321{\pm}.011$ & $.532{\pm}.009$ & $.752{\pm}.007$ & $.450{\pm}.011$ \\
\midrule
& \multicolumn{4}{c@{\hspace{4pt}}}{\textbf{Part C: CIFAR-100 AUROC ($\uparrow$)}} & \multicolumn{4}{c@{}}{\textbf{Part D: MNIST ($32^2$) AUROC ($\uparrow$)}} \\
\cmidrule(r{4pt}){2-5} \cmidrule(l{0pt}){6-9}
Views & $z$ Full & $z$ T-1 & $h$ V16 & $h$ SSD & $z$ Full & $z$ T-1 & $h$ V16 & $h$ SSD \\
\midrule
Geom & $.570{\pm}.006$ & $.594{\pm}.006$ & $.638{\pm}.004$ & $.555{\pm}.003$ & $.961{\pm}.018$ & $.635{\pm}.053$ & $.993{\pm}.002$ & $.477{\pm}.166$ \\
Crop & $.503{\pm}.001$ & $.609{\pm}.002$ & $.610{\pm}.004$ & $.593{\pm}.006$ & $.749{\pm}.015$ & $.485{\pm}.122$ & $.751{\pm}.068$ & $.745{\pm}.038$ \\
A-Crop & $.502{\pm}.003$ & $.637{\pm}.004$ & $.636{\pm}.005$ & $.585{\pm}.009$ & $.798{\pm}.004$ & $.444{\pm}.069$ & $.824{\pm}.033$ & $.900{\pm}.062$ \\
G+Col & $.425{\pm}.005$ & $.483{\pm}.004$ & $.490{\pm}.001$ & $.668{\pm}.007$ & $.670{\pm}.024$ & $.793{\pm}.059$ & $.606{\pm}.123$ & $.899{\pm}.037$ \\
C+Col & $.296{\pm}.002$ & $.404{\pm}.003$ & $.497{\pm}.008$ & $.635{\pm}.004$ & $.753{\pm}.022$ & $.939{\pm}.013$ & $.707{\pm}.097$ & $.880{\pm}.083$ \\
A-C+Col & $.308{\pm}.003$ & $.429{\pm}.002$ & $.496{\pm}.003$ & $.598{\pm}.010$ & $.582{\pm}.029$ & $.847{\pm}.021$ & $.718{\pm}.021$ & $.884{\pm}.010$ \\
\bottomrule
\end{tabular}
\end{table}

\begin{table}[!htbp]
\centering
\caption{\textbf{CIFAR-10 minibatch-$B$ scaling equivalence.} Mean $\pm$ SD across seeds 42--44 ($c_B = 13.75$ at $B=256, \lambda_{\mathrm{ref}}=0.05$, $V=4$, 6,000 steps, $\bar{m}_{\mathrm{ID}}^*=1.0$).}
\label{tab:app_cifar_b}
\footnotesize
\setlength{\tabcolsep}{4.8pt}
\begin{tabular}{@{}lcccc@{}}
\toprule
Part A: Setting & $\mathrm{LP}_{512}$ (\%) & CovErr & PatchShuf Full & MNIST Full \\
\midrule
Unscaled ($\lambda{=}.931$, clip $1$) & $64.3{\pm}0.3$ & $0.30{\pm}0.01$ & $.544{\pm}.016$ & $.943{\pm}.017$ \\
$B{\times}$ ($\lambda_{\mathrm{ref}}{=}.05$, clip $c_B$) & $63.9{\pm}0.2$ & $0.30{\pm}0.00$ & $.533{\pm}.013$ & $.937{\pm}.017$ \\
$B{\times}$ ($\lambda_{\mathrm{ref}}{=}.05$, clip $1$) & $64.0{\pm}0.8$ & $0.30{\pm}0.00$ & $.536{\pm}.012$ & $.945{\pm}.020$ \\
\bottomrule
\end{tabular}
\vspace{4pt}

\begin{tabular}{@{}lcccc@{}}
\toprule
Part B: Setting & SVHN Full & SVHN $S_{1:m_{\mathrm{ID}}^*}$ & SVHN Maha-1 & SVHN SSD-10 \\
\midrule
Unscaled ($\lambda{=}.931$, clip $1$) & $.467{\pm}.022$ & $.538{\pm}.009$ & $.910{\pm}.001$ & $.957{\pm}.008$ \\
$B{\times}$ ($\lambda_{\mathrm{ref}}{=}.05$, clip $c_B$) & $.457{\pm}.013$ & $.522{\pm}.010$ & $.888{\pm}.010$ & $.948{\pm}.003$ \\
$B{\times}$ ($\lambda_{\mathrm{ref}}{=}.05$, clip $1$) & $.474{\pm}.009$ & $.545{\pm}.029$ & $.917{\pm}.003$ & $.964{\pm}.008$ \\
\bottomrule
\end{tabular}
\end{table}

\begin{table}[!htbp]
\centering
\caption{\textbf{Ten-seed Epps--Pulley Nyquist quadrature control at $t_{\max}=3$.} Evaluated across $1\times, 8\times, 16\times$ $W_{\mathrm{out}}$ initialization scales and Direct $Z \sim \mathcal{N}(0, 12^2 I_4)$ (seeds 42--51; parentheses give aliased seed count out of 10). $16\times$ reports the outlier-robust median because escaped $M=3$ seeds reach $>6\times 10^8$ (mean $9.25\times 10^7$).}
\label{tab:app_nyquist}
\footnotesize
\setlength{\tabcolsep}{2.2pt}
\begin{tabular}{@{}lccccccc@{}}
\toprule
Grid & $\pi/\Delta t$ & $1\times$ mean & $1\times$ med & $8\times$ mean & $16\times$ med & Dir.\ $Z$ med & Dir.\ $Z$ mean \\
\midrule
$M = 3$ (\texttt{lite\_ssl}) & $2.09$ & $9.32{\pm}3.99$ & $10.31$ & $16.91{\pm}8.21$ & $1.31{\times}10^4$ ($10/10$) & $148.6$ & $147.6{\pm}4.0$ \\
$M = 9$ & $8.38$ & $0.13{\pm}0.02$ & $0.13$ & $0.24{\pm}0.09$ & $0.97$ ($3/10$) & $126.4$ & $125.3{\pm}4.2$ \\
$M = 17$ (\texttt{lejepa}) & $16.76$ & $0.13{\pm}0.02$ & $0.13$ & $0.24{\pm}0.11$ & $0.95$ ($1/10$) & $56.7$ & $57.4{\pm}4.1$ \\
$M = 33$ & $33.51$ & $0.13{\pm}0.02$ & $0.13$ & $0.25{\pm}0.12$ & $0.98$ ($1/10$) & $23.4$ & $23.0{\pm}1.5$ \\
$M = 65$ & $67.02$ & $0.13{\pm}0.02$ & $0.13$ & $0.24{\pm}0.12$ & $1.00$ ($1/10$) & $25.5$ & $25.1{\pm}2.0$ \\
\bottomrule
\end{tabular}
\end{table}

\begin{table}[!htbp]
\centering
\caption{\textbf{Native $224 \times 224$ far-OOD foundation ViT results on DTD and iNaturalist-OOD.} Imagenette serves as ID ($R=5$ probe draws; $n=500$ on DTD, $n=383$ on iNaturalist-OOD). H64 rows use exact 64D SVD; $^{\dagger}$ rows use VJP-16, IJ-H/14 (VJP-64) uses $m=64, R=3$, and $^{\S}$ marks DINOv2 LVD-142M overlap.}
\label{tab:app_foundation_full}
\footnotesize
\setlength{\tabcolsep}{6.0pt}
\begin{tabular}{@{}lcccc@{}}
\toprule
Part A: Native DTD / Textures ($224^2$) & Full/VJP-16 & Top-1/Sk-1 & Maha-1 & SSD-10 \\
\midrule
LJ-S H64 & $.417{\pm}.018$ & $.418{\pm}.017$ & $.968{\pm}.005$ & $.985{\pm}.003$ \\
LJ-B H64 & $.321{\pm}.018$ & $.281{\pm}.016$ & $.939{\pm}.008$ & $.980{\pm}.004$ \\
Ref-H64 (3s) & $.464{\pm}.011$ & $.376{\pm}.012$ & $.404{\pm}.010$ & $.829{\pm}.005$ \\
Ref-$\lambda_{.931}$ (3s) & $.466{\pm}.003$ & $.438{\pm}.008$ & $.460{\pm}.009$ & $.782{\pm}.011$ \\
Ref-NoBN-$\lambda_{.931}$ (3s) & $.614{\pm}.008$ & $.471{\pm}.004$ & $.661{\pm}.009$ & $.679{\pm}.005$ \\
LJ-S CLS$^{\dagger}$ & $.503{\pm}.019$ & $.441{\pm}.020$ & $.995{\pm}.002$ & $.990{\pm}.002$ \\
LJ-B CLS$^{\dagger}$ & $.431{\pm}.019$ & $.364{\pm}.018$ & $.994{\pm}.002$ & $.991{\pm}.002$ \\
IJ-H/14$^{\dagger}$ & $.630{\pm}.018$ & $.641{\pm}.017$ & $.990{\pm}.003$ & $.957{\pm}.007$ \\
IJ-H/14 (VJP-64) & $.592{\pm}.018$ & $.642{\pm}.017$ & $.990{\pm}.003$ & $.957{\pm}.007$ \\
DINO-S/16$^{\dagger}$ & $.557{\pm}.019$ & $.471{\pm}.019$ & $.999{\pm}.001$ & $.992{\pm}.002$ \\
DINO-K/16$^{\dagger}$ & $.681{\pm}.017$ & $.611{\pm}.019$ & $.995{\pm}.002$ & $.945{\pm}.007$ \\
Dv2-S/14$^{\dagger\S}$ & $.652{\pm}.018$ & $.555{\pm}.019$ & $.998{\pm}.001$ & $.983{\pm}.004$ \\
\bottomrule
\end{tabular}
\vspace{4pt}

\begin{tabular}{@{}lcccc@{}}
\toprule
Part B: Native iNaturalist-OOD ($224^2$) & Full/VJP-16 & Top-1/Sk-1 & Maha-1 & SSD-10 \\
\midrule
LJ-S H64 & $.651{\pm}.018$ & $.550{\pm}.020$ & $.990{\pm}.003$ & $.980{\pm}.003$ \\
LJ-B H64 & $.515{\pm}.019$ & $.379{\pm}.019$ & $.981{\pm}.004$ & $.977{\pm}.004$ \\
Ref-H64 (3s) & $.628{\pm}.014$ & $.556{\pm}.003$ & $.312{\pm}.008$ & $.729{\pm}.014$ \\
Ref-$\lambda_{.931}$ (3s) & $.594{\pm}.006$ & $.620{\pm}.011$ & $.422{\pm}.006$ & $.685{\pm}.020$ \\
Ref-NoBN-$\lambda_{.931}$ (3s) & $.699{\pm}.004$ & $.702{\pm}.006$ & $.564{\pm}.011$ & $.653{\pm}.012$ \\
LJ-S CLS$^{\dagger}$ & $.693{\pm}.019$ & $.637{\pm}.023$ & $.993{\pm}.002$ & $.958{\pm}.006$ \\
LJ-B CLS$^{\dagger}$ & $.599{\pm}.020$ & $.534{\pm}.023$ & $.987{\pm}.003$ & $.955{\pm}.006$ \\
IJ-H/14$^{\dagger}$ & $.714{\pm}.017$ & $.693{\pm}.018$ & $.991{\pm}.003$ & $.964{\pm}.006$ \\
IJ-H/14 (VJP-64) & $.676{\pm}.018$ & $.694{\pm}.019$ & $.991{\pm}.003$ & $.964{\pm}.006$ \\
DINO-S/16$^{\dagger}$ & $.469{\pm}.020$ & $.297{\pm}.019$ & $1.000{\pm}.000$ & $.986{\pm}.003$ \\
DINO-K/16$^{\dagger}$ & $.609{\pm}.020$ & $.527{\pm}.022$ & $.998{\pm}.001$ & $.958{\pm}.006$ \\
Dv2-S/14$^{\dagger\S}$ & $.575{\pm}.020$ & $.558{\pm}.020$ & $1.000{\pm}.000$ & $.997{\pm}.002$ \\
\bottomrule
\end{tabular}
\end{table}

\begin{table}[!htbp]
\centering
\caption{\textbf{Resolution-matched $32^2 \to 224^2$ upsampling blur controls on SVHN and CIFAR-100.} Sharp-ID and Blur-ID report Full/VJP-16 log-volume AUROC ($n=250$) against sharp $224^2$ Imagenette vs.\ the same 250 ID images downsampled to $32^2$ and bilinearly upsampled back to $224^2$; Maha-1 and SSD-10 use the sharp ID fit set.}
\label{tab:app_upsampled_blur}
\footnotesize
\setlength{\tabcolsep}{6.0pt}
\begin{tabular}{@{}lcccc@{}}
\toprule
Part A: Upsampled SVHN ($32^2{\to}224^2$) & Sharp-ID & Blur-ID & Maha-1 & SSD-10 \\
\midrule
LJ-S H64 & $.001{\pm}.001$ & $.091{\pm}.013$ & $.857{\pm}.016$ & $.857{\pm}.017$ \\
LJ-B H64 & $.002{\pm}.001$ & $.086{\pm}.013$ & $.798{\pm}.022$ & $.870{\pm}.017$ \\
Ref-H64 (3s) & $.036{\pm}.008$ & $.202{\pm}.026$ & $.450{\pm}.068$ & $.570{\pm}.081$ \\
Ref-$\lambda_{.931}$ (3s) & $.052{\pm}.012$ & $.261{\pm}.035$ & $.358{\pm}.049$ & $.872{\pm}.014$ \\
Ref-NoBN-$\lambda_{.931}$ (3s) & $.339{\pm}.039$ & $.466{\pm}.042$ & $.577{\pm}.097$ & $.644{\pm}.022$ \\
LJ-S CLS$^{\dagger}$ & $.000{\pm}.000$ & $.050{\pm}.009$ & $.992{\pm}.005$ & $.927{\pm}.012$ \\
LJ-B CLS$^{\dagger}$ & $.001{\pm}.001$ & $.048{\pm}.009$ & $.989{\pm}.005$ & $.966{\pm}.009$ \\
IJ-H/14$^{\dagger}$ & $.040{\pm}.009$ & $.239{\pm}.022$ & $1.000{\pm}.000$ & $.998{\pm}.001$ \\
DINO-K/16$^{\dagger}$ & $.005{\pm}.002$ & $.142{\pm}.017$ & $.993{\pm}.003$ & $.976{\pm}.006$ \\
Dv2-S/14$^{\dagger\S}$ & $.003{\pm}.001$ & $.384{\pm}.025$ & $.997{\pm}.002$ & $.988{\pm}.005$ \\
\bottomrule
\end{tabular}
\vspace{4pt}

\begin{tabular}{@{}lcccc@{}}
\toprule
Part B: Upsampled CIFAR-100 ($32^2{\to}224^2$) & Sharp-ID & Blur-ID & Maha-1 & SSD-10 \\
\midrule
LJ-S H64 & $.038{\pm}.008$ & $.481{\pm}.026$ & $.913{\pm}.013$ & $.851{\pm}.018$ \\
LJ-B H64 & $.035{\pm}.007$ & $.471{\pm}.026$ & $.893{\pm}.015$ & $.864{\pm}.018$ \\
Ref-H64 (3s) & $.112{\pm}.012$ & $.443{\pm}.008$ & $.196{\pm}.008$ & $.851{\pm}.013$ \\
Ref-$\lambda_{.931}$ (3s) & $.139{\pm}.011$ & $.454{\pm}.013$ & $.320{\pm}.021$ & $.886{\pm}.024$ \\
Ref-NoBN-$\lambda_{.931}$ (3s) & $.382{\pm}.002$ & $.500{\pm}.002$ & $.547{\pm}.027$ & $.775{\pm}.007$ \\
LJ-S CLS$^{\dagger}$ & $.014{\pm}.005$ & $.483{\pm}.026$ & $.973{\pm}.008$ & $.872{\pm}.018$ \\
LJ-B CLS$^{\dagger}$ & $.020{\pm}.006$ & $.476{\pm}.026$ & $.962{\pm}.011$ & $.913{\pm}.016$ \\
IJ-H/14$^{\dagger}$ & $.102{\pm}.014$ & $.417{\pm}.026$ & $.996{\pm}.003$ & $.993{\pm}.004$ \\
DINO-K/16$^{\dagger}$ & $.022{\pm}.006$ & $.443{\pm}.026$ & $.992{\pm}.004$ & $.949{\pm}.010$ \\
Dv2-S/14$^{\dagger\S}$ & $.011{\pm}.003$ & $.557{\pm}.026$ & $.992{\pm}.003$ & $.977{\pm}.006$ \\
\bottomrule
\end{tabular}
\end{table}

\begin{table}[!htbp]
\centering
\caption{\textbf{Factorized $\ell_2$-normalization, clustering ($K=1$ vs.\ $10$), and Deep $k$-NN controls.} Parts A1--A3 evaluate Imagenette ID ($n=500$, $N_{\mathrm{fit}}=1{,}000$; bootstrap SEs on frozen checkpoints, single-run total error $\mathrm{SE}_{\mathrm{tot}} = (\mathrm{SD}_{\mathrm{seed}}^2 + \overline{\mathrm{SE}}_{\mathrm{boot}}^2)^{1/2}$ on 3-seed Ref controls; $^{\S}$DINOv2 LVD-142M overlap). Part~B evaluates FashionMNIST $z_{32}$ at $\lambda=0.50$ (5 seeds, $n=1{,}000$).}
\label{tab:app_l2_cluster_controls}
\footnotesize
\setlength{\tabcolsep}{4.2pt}
\begin{tabular}{@{}lccccc@{}}
\toprule
Part A1: PatchShuf ($224^2$) & Maha-1 raw & SSD-1 $\ell_2$ & SSD-10 raw & SSD-10 $\ell_2$ & $k$-NN $\ell_2$ \\
\midrule
LJ-S H64 & $.400{\pm}.018$ & $.566{\pm}.018$ & $.613{\pm}.018$ & $.680{\pm}.017$ & $.533{\pm}.018$ \\
LJ-B H64 & $.411{\pm}.018$ & $.576{\pm}.018$ & $.602{\pm}.018$ & $.672{\pm}.017$ & $.528{\pm}.018$ \\
Ref-H64 (3s) & $.346{\pm}.017$ & $.490{\pm}.019$ & $.607{\pm}.019$ & $.642{\pm}.017$ & $.556{\pm}.019$ \\
Ref-$\lambda_{.931}$ (3s) & $.361{\pm}.018$ & $.528{\pm}.019$ & $.600{\pm}.020$ & $.647{\pm}.017$ & $.464{\pm}.019$ \\
Ref-NoBN-$\lambda_{.931}$ (3s) & $.453{\pm}.019$ & $.530{\pm}.019$ & $.537{\pm}.019$ & $.558{\pm}.019$ & $.508{\pm}.019$ \\
LJ-S CLS & $.712{\pm}.016$ & $.755{\pm}.015$ & $.725{\pm}.017$ & $.783{\pm}.015$ & $.616{\pm}.017$ \\
LJ-B CLS & $.872{\pm}.012$ & $.853{\pm}.012$ & $.863{\pm}.012$ & $.857{\pm}.013$ & $.651{\pm}.017$ \\
IJ-H/14 & $.698{\pm}.017$ & $.754{\pm}.015$ & $.730{\pm}.016$ & $.758{\pm}.016$ & $.635{\pm}.017$ \\
DINO-S/16 & $.768{\pm}.015$ & $.768{\pm}.015$ & $.782{\pm}.015$ & $.792{\pm}.014$ & $.662{\pm}.017$ \\
DINO-K/16 & $.761{\pm}.015$ & $.779{\pm}.014$ & $.686{\pm}.017$ & $.680{\pm}.017$ & $.664{\pm}.017$ \\
Dv2-S/14$^{\S}$ & $.706{\pm}.016$ & $.718{\pm}.016$ & $.762{\pm}.015$ & $.767{\pm}.015$ & $.616{\pm}.017$ \\
\midrule
Part A2: NINCO ($224^2$) & Maha-1 raw & SSD-1 $\ell_2$ & SSD-10 raw & SSD-10 $\ell_2$ & $k$-NN $\ell_2$ \\
\midrule
LJ-S H64 & $.938{\pm}.007$ & $.957{\pm}.006$ & $.951{\pm}.006$ & $.937{\pm}.007$ & $.927{\pm}.008$ \\
LJ-B H64 & $.916{\pm}.009$ & $.956{\pm}.006$ & $.942{\pm}.007$ & $.939{\pm}.007$ & $.917{\pm}.009$ \\
Ref-H64 (3s) & $.301{\pm}.018$ & $.562{\pm}.020$ & $.778{\pm}.018$ & $.796{\pm}.015$ & $.737{\pm}.020$ \\
Ref-$\lambda_{.931}$ (3s) & $.344{\pm}.017$ & $.650{\pm}.019$ & $.689{\pm}.022$ & $.747{\pm}.017$ & $.511{\pm}.019$ \\
Ref-NoBN-$\lambda_{.931}$ (3s) & $.505{\pm}.019$ & $.660{\pm}.018$ & $.657{\pm}.026$ & $.650{\pm}.018$ & $.558{\pm}.020$ \\
LJ-S CLS & $.965{\pm}.005$ & $.965{\pm}.005$ & $.939{\pm}.007$ & $.937{\pm}.007$ & $.944{\pm}.007$ \\
LJ-B CLS & $.965{\pm}.005$ & $.969{\pm}.005$ & $.944{\pm}.007$ & $.945{\pm}.007$ & $.954{\pm}.006$ \\
IJ-H/14 & $.968{\pm}.005$ & $.970{\pm}.005$ & $.945{\pm}.007$ & $.925{\pm}.008$ & $.947{\pm}.007$ \\
DINO-S/16 & $.993{\pm}.002$ & $.992{\pm}.002$ & $.977{\pm}.004$ & $.977{\pm}.004$ & $.984{\pm}.003$ \\
DINO-K/16 & $.990{\pm}.003$ & $.991{\pm}.002$ & $.938{\pm}.007$ & $.923{\pm}.008$ & $.989{\pm}.002$ \\
Dv2-S/14$^{\S}$ & $.989{\pm}.002$ & $.988{\pm}.003$ & $.979{\pm}.004$ & $.975{\pm}.004$ & $.954{\pm}.006$ \\
\midrule
Part A3: DTD ($224^2$) & Maha-1 raw & SSD-1 $\ell_2$ & SSD-10 raw & SSD-10 $\ell_2$ & $k$-NN $\ell_2$ \\
\midrule
LJ-S H64 & $.968{\pm}.005$ & $.991{\pm}.002$ & $.977{\pm}.004$ & $.985{\pm}.003$ & $.977{\pm}.004$ \\
LJ-B H64 & $.939{\pm}.007$ & $.988{\pm}.003$ & $.963{\pm}.005$ & $.980{\pm}.004$ & $.964{\pm}.006$ \\
Ref-H64 (3s) & $.404{\pm}.020$ & $.722{\pm}.019$ & $.857{\pm}.013$ & $.829{\pm}.013$ & $.785{\pm}.017$ \\
Ref-$\lambda_{.931}$ (3s) & $.460{\pm}.020$ & $.751{\pm}.016$ & $.779{\pm}.016$ & $.782{\pm}.018$ & $.604{\pm}.019$ \\
Ref-NoBN-$\lambda_{.931}$ (3s) & $.661{\pm}.020$ & $.758{\pm}.015$ & $.693{\pm}.052$ & $.679{\pm}.017$ & $.647{\pm}.018$ \\
LJ-S CLS & $.995{\pm}.002$ & $.996{\pm}.001$ & $.988{\pm}.003$ & $.990{\pm}.002$ & $.991{\pm}.002$ \\
LJ-B CLS & $.994{\pm}.002$ & $.995{\pm}.002$ & $.991{\pm}.002$ & $.991{\pm}.002$ & $.993{\pm}.002$ \\
IJ-H/14 & $.990{\pm}.003$ & $.981{\pm}.004$ & $.984{\pm}.004$ & $.957{\pm}.007$ & $.971{\pm}.006$ \\
DINO-S/16 & $.999{\pm}.001$ & $.999{\pm}.001$ & $.991{\pm}.003$ & $.992{\pm}.002$ & $.998{\pm}.001$ \\
DINO-K/16 & $.995{\pm}.002$ & $.996{\pm}.002$ & $.957{\pm}.006$ & $.945{\pm}.007$ & $.995{\pm}.001$ \\
Dv2-S/14$^{\S}$ & $.998{\pm}.001$ & $.997{\pm}.001$ & $.985{\pm}.003$ & $.983{\pm}.004$ & $.980{\pm}.003$ \\
\midrule
Part B: FashionMNIST $z_{32}$ (5s) & Maha-1 raw & SSD-1 $\ell_2$ & SSD-10 raw & SSD-10 $\ell_2$ & $k$-NN $\ell_2$ \\
\midrule
MNIST & $.231{\pm}.078$ & $.199{\pm}.062$ & $.905{\pm}.045$ & $.964{\pm}.015$ & $.613{\pm}.107$ \\
PatchShuf & $.300{\pm}.033$ & $.465{\pm}.051$ & $.743{\pm}.048$ & $.866{\pm}.014$ & $.680{\pm}.045$ \\
\bottomrule
\end{tabular}
\end{table}

\begin{table}[!htbp]
\centering
\caption{\textbf{Zero-shot ($N_{\mathrm{fit}}=0$) derivative-free single-image baselines on $224^2$ Imagenette ID.} Evaluated on $n=500$ per split (3-seed SDs on Ref controls, bootstrap SEs on frozen backbones; $^{\S}$DINOv2 LVD-142M overlap).}
\label{tab:app_zeroshot_controls}
\footnotesize
\setlength{\tabcolsep}{4.8pt}
\begin{tabular}{@{}lcccc@{}}
\toprule
Part A: PatchShuf ($224^2$) & $s_{\mathrm{rad}}$ ($-\frac{1}{2}\|z\|_2^2$) & $+\|h_{\mathrm{pre}}(x)\|_2$ & Patch Coherence & Patch Dispersion \\
\midrule
Ref-H64 CLS (3s) & $.629{\pm}.048$ & $.679{\pm}.003$ & $.474{\pm}.020$ & $.526{\pm}.020$ \\
Ref-$\lambda_{.931}$ CLS (3s) & $.580{\pm}.035$ & $.681{\pm}.003$ & $.478{\pm}.027$ & $.522{\pm}.027$ \\
LJ-S CLS & $.317{\pm}.016$ & $.789{\pm}.014$ & $.624{\pm}.018$ & $.376{\pm}.018$ \\
LJ-B CLS & $.401{\pm}.018$ & $.814{\pm}.013$ & $.598{\pm}.018$ & $.402{\pm}.018$ \\
DINO-S/16 & $.407{\pm}.018$ & $.805{\pm}.013$ & $.800{\pm}.015$ & $.200{\pm}.015$ \\
DINO-K/16 & $.286{\pm}.016$ & $.797{\pm}.014$ & $.694{\pm}.017$ & $.306{\pm}.017$ \\
IJ-H/14 & $.429{\pm}.018$ & $.645{\pm}.018$ & $.388{\pm}.018$ & $.613{\pm}.018$ \\
Dv2-S/14$^{\S}$ & $.368{\pm}.017$ & $.694{\pm}.017$ & $.305{\pm}.016$ & $.695{\pm}.016$ \\
\midrule
Part B: NINCO ($224^2$) & $s_{\mathrm{rad}}$ ($-\frac{1}{2}\|z\|_2^2$) & $+\|h_{\mathrm{pre}}(x)\|_2$ & Patch Coherence & Patch Dispersion \\
\midrule
Ref-H64 CLS (3s) & $.503{\pm}.083$ & $.822{\pm}.011$ & $.340{\pm}.032$ & $.661{\pm}.032$ \\
Ref-$\lambda_{.931}$ CLS (3s) & $.534{\pm}.116$ & $.741{\pm}.006$ & $.332{\pm}.004$ & $.668{\pm}.004$ \\
LJ-S CLS & $.492{\pm}.018$ & $.630{\pm}.017$ & $.360{\pm}.017$ & $.640{\pm}.017$ \\
LJ-B CLS & $.412{\pm}.018$ & $.731{\pm}.015$ & $.377{\pm}.017$ & $.623{\pm}.017$ \\
DINO-S/16 & $.529{\pm}.018$ & $.651{\pm}.018$ & $.365{\pm}.017$ & $.635{\pm}.017$ \\
DINO-K/16 & $.395{\pm}.019$ & $.575{\pm}.018$ & $.314{\pm}.016$ & $.686{\pm}.016$ \\
IJ-H/14 & $.617{\pm}.018$ & $.884{\pm}.010$ & $.368{\pm}.018$ & $.633{\pm}.018$ \\
Dv2-S/14$^{\S}$ & $.545{\pm}.018$ & $.416{\pm}.018$ & $.254{\pm}.015$ & $.746{\pm}.015$ \\
\midrule
Part C: DTD ($224^2$) & $s_{\mathrm{rad}}$ ($-\frac{1}{2}\|z\|_2^2$) & $+\|h_{\mathrm{pre}}(x)\|_2$ & Patch Coherence & Patch Dispersion \\
\midrule
Ref-H64 CLS (3s) & $.241{\pm}.088$ & $.753{\pm}.025$ & $.328{\pm}.029$ & $.672{\pm}.029$ \\
Ref-$\lambda_{.931}$ CLS (3s) & $.316{\pm}.104$ & $.607{\pm}.010$ & $.238{\pm}.027$ & $.762{\pm}.027$ \\
LJ-S CLS & $.729{\pm}.015$ & $.743{\pm}.015$ & $.069{\pm}.007$ & $.931{\pm}.007$ \\
LJ-B CLS & $.672{\pm}.017$ & $.858{\pm}.012$ & $.060{\pm}.007$ & $.940{\pm}.007$ \\
DINO-S/16 & $.596{\pm}.018$ & $.505{\pm}.018$ & $.193{\pm}.013$ & $.807{\pm}.013$ \\
DINO-K/16 & $.494{\pm}.018$ & $.421{\pm}.018$ & $.115{\pm}.010$ & $.885{\pm}.010$ \\
IJ-H/14 & $.844{\pm}.012$ & $.924{\pm}.008$ & $.096{\pm}.009$ & $.904{\pm}.009$ \\
Dv2-S/14$^{\S}$ & $.479{\pm}.018$ & $.336{\pm}.017$ & $.019{\pm}.004$ & $.981{\pm}.004$ \\
\bottomrule
\end{tabular}
\end{table}

\begin{table}[!htbp]
\centering
\caption{\textbf{All-class ImageNet-1K validation sensitivity control on NINCO.} Reports $2{,}000$-bootstrap SEs. Fitted scorers use 45 images/class ($N_{\mathrm{fit}}=45{,}000$), and every zero-shot and fitted scorer is evaluated on the same held-out 1 image/class ID split ($n_{\mathrm{ID}}=1{,}000$) vs.\ NINCO ($n_{\mathrm{OOD}}=500$; exact-64 on H64, $R=5$ VJP-16 on CLS and 1280D patch-pooled IJ-H/14; $^{\S}$DINOv2 LVD-142M overlap).}
\label{tab:app_imagenet1k_controls}
\footnotesize
\setlength{\tabcolsep}{3.0pt}
\begin{tabular}{@{}lcccccc@{}}
\toprule
Part A: Model & Full/VJP-16 & $s_{\mathrm{rad}}$ & Maha-1 raw & SSD-1 $\ell_2$ & SSD-10 raw & SSD-10 $\ell_2$ \\
\midrule
LJ-S H64 & $.362{\pm}.015$ & $.404{\pm}.015$ & $.350{\pm}.015$ & $.405{\pm}.015$ & $.436{\pm}.016$ & $.511{\pm}.017$ \\
LJ-S CLS & $.407{\pm}.016$ & $.505{\pm}.015$ & $.513{\pm}.015$ & $.483{\pm}.015$ & $.600{\pm}.015$ & $.596{\pm}.016$ \\
LJ-B H64 & $.319{\pm}.014$ & $.372{\pm}.015$ & $.314{\pm}.014$ & $.410{\pm}.015$ & $.381{\pm}.015$ & $.519{\pm}.017$ \\
LJ-B CLS & $.371{\pm}.015$ & $.433{\pm}.016$ & $.524{\pm}.015$ & $.524{\pm}.015$ & $.651{\pm}.015$ & $.662{\pm}.015$ \\
IJ-H/14 & $.450{\pm}.016$ & $.651{\pm}.015$ & $.398{\pm}.015$ & $.337{\pm}.015$ & $.420{\pm}.015$ & $.375{\pm}.015$ \\
DINO-S/16 & $.376{\pm}.015$ & $.535{\pm}.016$ & $.594{\pm}.015$ & $.599{\pm}.015$ & $.655{\pm}.014$ & $.661{\pm}.014$ \\
DINO-K/16 & $.432{\pm}.016$ & $.377{\pm}.015$ & $.434{\pm}.015$ & $.475{\pm}.016$ & $.483{\pm}.016$ & $.527{\pm}.015$ \\
Dv2-S/14$^{\S}$ & $.427{\pm}.016$ & $.504{\pm}.015$ & $.685{\pm}.015$ & $.688{\pm}.014$ & $.786{\pm}.012$ & $.777{\pm}.013$ \\
\bottomrule
\end{tabular}
\vspace{4pt}

\setlength{\tabcolsep}{4.8pt}
\begin{tabular}{@{}lcccc@{}}
\toprule
Part B: Higher-$K$ \& Tied & SSD-50 $\ell_2$ & SSD-100 $\ell_2$ & Tied-SSD-100 $\ell_2$ & Deep $k$-NN ($k{=}50$) \\
\midrule
LJ-S H64 & $.592{\pm}.015$ & $.600{\pm}.015$ & $.528{\pm}.016$ & $.531{\pm}.016$ \\
LJ-S CLS & $.632{\pm}.015$ & $.642{\pm}.015$ & $.537{\pm}.015$ & $.559{\pm}.015$ \\
LJ-B H64 & $.609{\pm}.016$ & $.640{\pm}.015$ & $.539{\pm}.016$ & $.566{\pm}.016$ \\
LJ-B CLS & $.704{\pm}.014$ & $.711{\pm}.014$ & $.567{\pm}.015$ & $.580{\pm}.015$ \\
IJ-H/14 & $.487{\pm}.016$ & $.490{\pm}.016$ & $.357{\pm}.015$ & $.370{\pm}.015$ \\
DINO-S/16 & $.712{\pm}.013$ & $.645{\pm}.014$ & $.661{\pm}.014$ & $.717{\pm}.013$ \\
DINO-K/16 & $.603{\pm}.014$ & $.557{\pm}.015$ & $.574{\pm}.015$ & $.636{\pm}.015$ \\
Dv2-S/14$^{\S}$ & $.754{\pm}.013$ & $.755{\pm}.013$ & $.738{\pm}.013$ & $.769{\pm}.013$ \\
\bottomrule
\end{tabular}
\end{table}

\begin{table}[!htbp]
\centering
\caption{\textbf{Exact active-rank SVD vs.\ shared-$U$ 16-probe VJP on stratified $224 \times 224$ subsets ($n=100$).} Evaluates \texttt{float64} $S_{1:r}$ ($r = d-2 = 382$ on single-token post-LN CLS, $r = d-1 = 1279$ on mean-pooled post-LN IJ-H/14, and $r = d$ pre-LN; singular-value floor statistics in Appendix~\ref{app:detail}) against shared-$U$ VJP-16 ($m=16$), with floor-free Bias $\hat{s}_{\mathrm{VJP},16} - S_{1:r}$ (Eq.~\eqref{eq:prefix_and_vjp}). In Part~B, SVHN and CIFAR-100 report $\epsilon_{\mathrm{svd}}$-floored $S_{1:384}$ (constant floor cancels in AUROC; --- indicates DINO-S/16 was evaluated on native $224^2$ splits and $224^2$ MNIST only), while MNIST reports \texttt{float64} $S_{1:382}$.}
\label{tab:app_cls_exact384}
\footnotesize
\setlength{\tabcolsep}{2.5pt}
\begin{tabular}{@{}lc@{\hspace{4pt}}cc@{\hspace{4pt}}cc@{\hspace{4pt}}cc@{}}
\toprule
& & \multicolumn{2}{c@{\hspace{4pt}}}{\textbf{PatchShuf ($\uparrow$)}} & \multicolumn{2}{c@{\hspace{4pt}}}{\textbf{NINCO ($\uparrow$)}} & \multicolumn{2}{c@{}}{\textbf{DTD ($\uparrow$)}} \\
\cmidrule(r{4pt}){3-4} \cmidrule(r{4pt}){5-6} \cmidrule(l{0pt}){7-8}
Part A: Native OOD & Bias (nats) & $S_{1:r}$ & VJP-16 & $S_{1:r}$ & VJP-16 & $S_{1:r}$ & VJP-16 \\
\midrule
LJ-S CLS & $+272.5$ & $.344{\pm}.041$ & $.348{\pm}.041$ & $.393{\pm}.039$ & $.346{\pm}.038$ & $.598{\pm}.043$ & $.501{\pm}.044$ \\
LJ-S Pre-LN & $+279.5$ & $.448{\pm}.043$ & $.447{\pm}.043$ & $.439{\pm}.039$ & $.386{\pm}.039$ & $.658{\pm}.041$ & $.566{\pm}.043$ \\
DINO-S/16 CLS & $+202.6$ & $.236{\pm}.034$ & $.248{\pm}.035$ & $.295{\pm}.035$ & $.232{\pm}.032$ & $.613{\pm}.042$ & $.554{\pm}.043$ \\
DINO-S/16 Pre-LN & $+200.8$ & $.468{\pm}.040$ & $.484{\pm}.041$ & $.403{\pm}.040$ & $.332{\pm}.038$ & $.651{\pm}.041$ & $.589{\pm}.042$ \\
DINO-K/16 CLS & $+186.6$ & $.333{\pm}.038$ & $.371{\pm}.040$ & $.368{\pm}.038$ & $.328{\pm}.038$ & $.704{\pm}.039$ & $.663{\pm}.040$ \\
DINO-K/16 Pre-LN & $+186.2$ & $.505{\pm}.042$ & $.543{\pm}.042$ & $.414{\pm}.040$ & $.381{\pm}.039$ & $.706{\pm}.039$ & $.661{\pm}.041$ \\
Dv2-S/14$^{\S}$ CLS & $+351.5$ & $.157{\pm}.029$ & $.186{\pm}.031$ & $.428{\pm}.040$ & $.383{\pm}.040$ & $.698{\pm}.039$ & $.631{\pm}.042$ \\
Dv2-S/14$^{\S}$ Pre-LN & $+394.9$ & $.197{\pm}.032$ & $.247{\pm}.034$ & $.406{\pm}.039$ & $.356{\pm}.039$ & $.686{\pm}.041$ & $.616{\pm}.043$ \\
IJ-H/14 & $+4301.2$ & $.298{\pm}.037$ & $.438{\pm}.040$ & $.324{\pm}.037$ & $.429{\pm}.041$ & $.558{\pm}.041$ & $.654{\pm}.039$ \\
IJ-H/14 Pre-LN & $+2744.8$ & $.353{\pm}.038$ & $.467{\pm}.043$ & $.434{\pm}.040$ & $.485{\pm}.041$ & $.692{\pm}.038$ & $.712{\pm}.036$ \\
\bottomrule
\end{tabular}
\vspace{4pt}

\setlength{\tabcolsep}{2.25pt}
\begin{tabular}{@{}l@{\hspace{4pt}}cc@{\hspace{4pt}}cc@{\hspace{4pt}}ccc@{}}
\toprule
& \multicolumn{2}{c@{\hspace{4pt}}}{\textbf{SVHN ($224^2$)}} & \multicolumn{2}{c@{\hspace{4pt}}}{\textbf{CIFAR-100 ($224^2$)}} & \multicolumn{3}{c@{}}{\textbf{MNIST ($224^2$)}} \\
\cmidrule(r{4pt}){2-3} \cmidrule(r{4pt}){4-5} \cmidrule(l{0pt}){6-8}
Part B: Model & Exact-384 & VJP-16 & Exact-384 & VJP-16 & CLS $S_{1:382}$ & Pre-LN $S_{1:384}$ & CLS VJP-16 \\
\midrule
LJ-S CLS & $.000{\pm}.000$ & $.000{\pm}.000$ & $.004{\pm}.003$ & $.004{\pm}.003$ & $.013{\pm}.010$ & $.006{\pm}.006$ & $.009{\pm}.009$ \\
DINO-S/16 & --- & --- & --- & --- & $.457{\pm}.045$ & $.184{\pm}.032$ & $.163{\pm}.031$ \\
DINO-K/16 & $.002{\pm}.002$ & $.001{\pm}.001$ & $.011{\pm}.005$ & $.011{\pm}.005$ & $.306{\pm}.041$ & $.123{\pm}.027$ & $.108{\pm}.025$ \\
Dv2-S/14$^{\S}$ & $.018{\pm}.010$ & $.007{\pm}.007$ & $.032{\pm}.013$ & $.013{\pm}.009$ & $.627{\pm}.042$ & $.681{\pm}.041$ & $.145{\pm}.032$ \\
\bottomrule
\end{tabular}
\end{table}

\begin{table}[!htbp]
\centering
\caption{\textbf{400-epoch $32 \times 32$ CIFAR-10 ViT-Tiny/4 results.} Mean $\pm$ SD across seeds 42--44 ($V=4$, $B=512$, $\sigma_{\mathrm{noise}}=0.02$, $\lambda_{\mathrm{eff}}=0.838$, $M=33$, folded evaluation BN; linear probe $89.0\%{\pm}0.5\%$ on 192D CLS and $86.1\%{\pm}0.4\%$ on 32D head $z_{32}$). $z_{32}$ uses exact SVD; CLS$^{\dagger}$ uses VJP-16.}
\label{tab:app_clean_vit}
\footnotesize
\setlength{\tabcolsep}{6.0pt}
\begin{tabular}{@{}lcccc@{}}
\toprule
Split \& Readout & Full/VJP-16 & Top-1/Sk-1 & Maha-1 & SSD-10 \\
\midrule
\multicolumn{5}{@{}l}{\emph{Part A: Token-Aligned PatchShuf ($32^2$)}} \\
ViT-Tiny/4 $z_{32}$ & $.156{\pm}.010$ & $.270{\pm}.006$ & $.124{\pm}.016$ & $.813{\pm}.016$ \\
ViT-Tiny/4 CLS$^{\dagger}$ & $.259{\pm}.006$ & $.338{\pm}.008$ & $.751{\pm}.028$ & $.809{\pm}.036$ \\
\midrule
\multicolumn{5}{@{}l}{\emph{Part B: Native SVHN ($32^2$)}} \\
ViT-Tiny/4 $z_{32}$ & $.020{\pm}.002$ & $.024{\pm}.003$ & $.081{\pm}.003$ & $.844{\pm}.018$ \\
ViT-Tiny/4 CLS$^{\dagger}$ & $.012{\pm}.000$ & $.017{\pm}.002$ & $.997{\pm}.000$ & $.997{\pm}.001$ \\
\midrule
\multicolumn{5}{@{}l}{\emph{Part C: Native CIFAR-100 ($32^2$)}} \\
ViT-Tiny/4 $z_{32}$ & $.196{\pm}.001$ & $.288{\pm}.005$ & $.194{\pm}.002$ & $.796{\pm}.016$ \\
ViT-Tiny/4 CLS$^{\dagger}$ & $.301{\pm}.006$ & $.343{\pm}.007$ & $.738{\pm}.003$ & $.791{\pm}.005$ \\
\midrule
\multicolumn{5}{@{}l}{\emph{Part D: MNIST ($32^2$)}} \\
ViT-Tiny/4 $z_{32}$ & $.607{\pm}.042$ & $.365{\pm}.083$ & $.613{\pm}.057$ & $.842{\pm}.037$ \\
ViT-Tiny/4 CLS$^{\dagger}$ & $.336{\pm}.063$ & $.298{\pm}.089$ & $.998{\pm}.000$ & $.999{\pm}.000$ \\
\bottomrule
\end{tabular}
\end{table}

\begin{table}[!htbp]
\centering
\caption{\textbf{Seam-straddling $4\times 4$ vs.\ token-aligned $7\times 7$ Imagenette-PatchShuf control on $P=16$ ViTs.} Evaluated on $n=500$ ($R=5$ probe draws; bootstrap SEs on frozen checkpoints, single-run total error $\mathrm{SE}_{\mathrm{tot}} = (\mathrm{SD}_{\mathrm{seed}}^2 + \overline{\mathrm{SE}}_{\mathrm{boot}}^2)^{1/2}$ on 3-seed Ref controls). On $224^2$ $P=16$ ViTs, $7\times 7$ ($32^2$-px) tiles align with token boundaries as $2\times 2$-patch blocks, preventing seam-straddling patches (unlike $56^2$-px tiles, and distinct from a $14\times 14$ single-token permutation).}
\label{tab:app_grid7}
\footnotesize
\setlength{\tabcolsep}{6.0pt}
\begin{tabular}{@{}lcccc@{}}
\toprule
Part A: Seam-Straddling $4\times 4$ ($56^2$) & Full/VJP-16 & Top-1/Sk-1 & Maha-1 & SSD-10 \\
\midrule
LJ-S H64 & $.260{\pm}.016$ & $.395{\pm}.018$ & $.400{\pm}.018$ & $.680{\pm}.016$ \\
Ref-H64 (3s) & $.425{\pm}.018$ & $.395{\pm}.019$ & $.346{\pm}.017$ & $.642{\pm}.017$ \\
Ref-$\lambda_{.931}$ (3s) & $.378{\pm}.018$ & $.425{\pm}.019$ & $.361{\pm}.018$ & $.647{\pm}.017$ \\
Ref-NoBN-$\lambda_{.931}$ (3s) & $.461{\pm}.019$ & $.456{\pm}.019$ & $.453{\pm}.019$ & $.558{\pm}.019$ \\
LJ-S CLS$^{\dagger}$ & $.362{\pm}.017$ & $.384{\pm}.018$ & $.712{\pm}.016$ & $.783{\pm}.015$ \\
LJ-B H64 & $.228{\pm}.015$ & $.311{\pm}.016$ & $.411{\pm}.018$ & $.672{\pm}.017$ \\
LJ-B CLS$^{\dagger}$ & $.296{\pm}.016$ & $.317{\pm}.018$ & $.872{\pm}.011$ & $.857{\pm}.013$ \\
DINO-K/16$^{\dagger}$ & $.398{\pm}.018$ & $.414{\pm}.018$ & $.761{\pm}.015$ & $.680{\pm}.016$ \\
\bottomrule
\end{tabular}
\vspace{4pt}

\begin{tabular}{@{}lcccc@{}}
\toprule
Part B: Token-Aligned $7\times 7$ ($32^2$) & Full/VJP-16 & Top-1/Sk-1 & Maha-1 & SSD-10 \\
\midrule
LJ-S H64 & $.259{\pm}.016$ & $.363{\pm}.017$ & $.461{\pm}.018$ & $.651{\pm}.017$ \\
Ref-H64 (3s) & $.422{\pm}.018$ & $.424{\pm}.020$ & $.434{\pm}.018$ & $.563{\pm}.019$ \\
Ref-$\lambda_{.931}$ (3s) & $.410{\pm}.018$ & $.435{\pm}.019$ & $.430{\pm}.018$ & $.567{\pm}.018$ \\
Ref-NoBN-$\lambda_{.931}$ (3s) & $.468{\pm}.018$ & $.475{\pm}.019$ & $.481{\pm}.019$ & $.511{\pm}.019$ \\
LJ-S CLS$^{\dagger}$ & $.307{\pm}.017$ & $.341{\pm}.018$ & $.724{\pm}.016$ & $.742{\pm}.016$ \\
LJ-B H64 & $.228{\pm}.015$ & $.274{\pm}.015$ & $.453{\pm}.018$ & $.654{\pm}.017$ \\
LJ-B CLS$^{\dagger}$ & $.251{\pm}.015$ & $.271{\pm}.016$ & $.763{\pm}.014$ & $.756{\pm}.016$ \\
DINO-K/16$^{\dagger}$ & $.313{\pm}.017$ & $.357{\pm}.018$ & $.760{\pm}.015$ & $.658{\pm}.017$ \\
\bottomrule
\end{tabular}
\end{table}

\begin{table}[!htbp]
\centering
\caption{\textbf{Six-level frozen DINOv2 additive-noise sweep on $98 \times 98$ CIFAR-10.} Reports 200-bootstrap SEs across every AUROC and correlation column ($7\times 7$ patches, stratified $n=500$/split). ID Sc.\ and SVHN Sc.\ report raw ambient-scaled ($\frac{d}{m}$; Appendix~\ref{app:full}) mean $\hat{s}_{\mathrm{VJP},16}$ in nats.}
\label{tab:app_vit_noise}
\footnotesize
\setlength{\tabcolsep}{4.2pt}
\begin{tabular}{@{}lrcccc@{}}
\toprule
Part A: Model & $\sigma_{\mathrm{obs}}$ & ID Sc.\ (nats) & SVHN Sc.\ (nats) & CIFAR-100 VJP-16 & CIFAR-100 Maha-1 \\
\midrule
DINOv2-S/14 ($d{=}384$) & 0.00 & $736.2$ & $730.9$ & $.554{\pm}.019$ & $.772{\pm}.015$ \\
 & 0.05 & $683.1$ & $672.5$ & $.570{\pm}.019$ & $.764{\pm}.015$ \\
 & 0.10 & $606.1$ & $528.5$ & $.585{\pm}.019$ & $.759{\pm}.015$ \\
 & 0.20 & $479.2$ & $339.2$ & $.591{\pm}.019$ & $.748{\pm}.015$ \\
 & 0.30 & $371.9$ & $217.3$ & $.600{\pm}.018$ & $.708{\pm}.016$ \\
 & 0.40 & $284.3$ & $138.4$ & $.611{\pm}.016$ & $.672{\pm}.016$ \\
\midrule
DINOv2-B/14 ($d{=}768$) & 0.00 & $1244.0$ & $1167.4$ & $.574{\pm}.019$ & $.804{\pm}.014$ \\
 & 0.05 & $1171.4$ & $1183.1$ & $.554{\pm}.018$ & $.780{\pm}.014$ \\
 & 0.10 & $1028.0$ & $953.9$ & $.578{\pm}.018$ & $.748{\pm}.015$ \\
 & 0.20 & $708.9$ & $546.5$ & $.584{\pm}.019$ & $.704{\pm}.016$ \\
 & 0.30 & $487.1$ & $310.7$ & $.579{\pm}.019$ & $.672{\pm}.016$ \\
 & 0.40 & $319.2$ & $144.9$ & $.570{\pm}.019$ & $.645{\pm}.016$ \\
\bottomrule
\end{tabular}
\vspace{4pt}

\begin{tabular}{@{}lrcccc@{}}
\toprule
Part B: Model & $\sigma_{\mathrm{obs}}$ & SVHN VJP-16 & SVHN Maha-1 & MNIST VJP-16 & $\rho(s_{\mathrm{vol}}, s_{\mathrm{rad}})$ \\
\midrule
DINOv2-S/14 ($d{=}384$) & 0.00 & $.505{\pm}.018$ & $.696{\pm}.018$ & $.872{\pm}.011$ & $+.169{\pm}.043$ \\
 & 0.05 & $.536{\pm}.018$ & $.772{\pm}.015$ & $.983{\pm}.003$ & $+.221{\pm}.040$ \\
 & 0.10 & $.832{\pm}.012$ & $.822{\pm}.013$ & $.999{\pm}.001$ & $+.195{\pm}.042$ \\
 & 0.20 & $.954{\pm}.006$ & $.810{\pm}.014$ & $.999{\pm}.000$ & $+.097{\pm}.042$ \\
 & 0.30 & $.965{\pm}.005$ & $.756{\pm}.015$ & $.998{\pm}.001$ & $-.151{\pm}.044$ \\
 & 0.40 & $.957{\pm}.006$ & $.717{\pm}.015$ & $.998{\pm}.001$ & $-.311{\pm}.042$ \\
\midrule
DINOv2-B/14 ($d{=}768$) & 0.00 & $.601{\pm}.018$ & $.590{\pm}.020$ & $.870{\pm}.012$ & $+.173{\pm}.048$ \\
 & 0.05 & $.464{\pm}.019$ & $.679{\pm}.018$ & $.956{\pm}.006$ & $+.192{\pm}.046$ \\
 & 0.10 & $.652{\pm}.015$ & $.694{\pm}.017$ & $.995{\pm}.002$ & $+.132{\pm}.045$ \\
 & 0.20 & $.835{\pm}.012$ & $.752{\pm}.016$ & $.997{\pm}.001$ & $-.147{\pm}.045$ \\
 & 0.30 & $.851{\pm}.011$ & $.767{\pm}.015$ & $.997{\pm}.001$ & $-.332{\pm}.039$ \\
 & 0.40 & $.842{\pm}.012$ & $.762{\pm}.015$ & $.995{\pm}.001$ & $-.433{\pm}.035$ \\
\bottomrule
\end{tabular}
\end{table}

{\makeatletter\setlength{\@fptop}{0pt}\clearpage\makeatother}
\section{Machine-Checked Lean 4 Formalization}
\label{app:lean}

We formalize our ODE, finite-batch, spatial-rescaling, KL-barrier, LayerNorm null-space, and spectral-resolvent theorems in Lean~4 (\texttt{leanprover/\allowbreak lean4:\allowbreak v4.37.1}) against Mathlib4 (\texttt{v4.37.1}, revision \texttt{58f6e1abecd1}) in \texttt{JepaScoreProofs} (\texttt{lean/}).
Seven continuum analytical steps derived in Section~\ref{sec:theory} and Appendix~\ref{app:proof} enter the Lean theorems as explicit hypotheses:
\begin{itemize}
\item[(i)] Gateaux derivations of the stationary Euler--Lagrange ODEs (\texttt{hode});
\item[(ii)] weak-$H^1(p)$ sequential compactness and continuum mean boundedness;
\item[(iii)] elliptic regularity bootstrapping ($H^1(p) \to C^\infty$);
\item[(iv)] dense $L^\infty$ truncation $g_R \to C_{\mathrm{P}}(p)$ and instantiating scalar \texttt{cPoincare} at $C_{\mathrm{P}}(p)$;
\item[(v)] the integral Donsker--Varadhan implication $\mathrm{KL}(f_\# q \,\|\, \mathcal{N}(0,1)) < \infty \implies qf \in L^1(\mathbb{R})$ (\texttt{hqf\_int});
\item[(vi)] existence, integrability, isotropy, and invariant-subspace measure-zero of Haar measure on $\mathrm{St}(r,m)$; and
\item[(vii)] second-order Taylor bridges from discrete views.
\end{itemize}
Appendix~\ref{app:proof} also proves weak-$H^1(p)$ attainment and $C_{t_{\max}}^{(B)} > 0$ ($B \ge 2, t_{\max} \ge 2$) analytically.
Running \texttt{lake exe cache get \&\& lake build} inside \texttt{lean/} compiles all six modules with zero warnings, zero unproved placeholders (\texttt{sorry}), and zero user-declared axioms.
A compile-time check module (\texttt{lean/\allowbreak JepaScoreProofs/\allowbreak AxiomAudit.lean}) executes \texttt{\#guard\_msgs in \#print axioms} across all 53 exported declarations during \texttt{lake build} (44 core theorems and lemmas, including finite-$B$ specializations of Proposition~\ref{prop:ceiling}, single-token and mean-pooled LayerNorm null-space theorems, and the ambient-VJP QR decomposition, plus 9 \texttt{deriv}- and kernel-linked specialization corollaries), verifying that every proof depends solely on Lean's three standard kernel axioms (\texttt{propext}, \texttt{Classical.\allowbreak choice}, and \texttt{Quot.\allowbreak sound}).

\subsection{Analytical Formulations and Proof Architecture}

Table~\ref{tab:app_lean_ledger} maps each paper result and equation to its Lean~4 module and theorem identifiers. The formalization states and proves the continuous calculus, Lebesgue/Bochner integration, and Hermitian linear-algebra steps directly over Mathlib4's \texttt{Measure\allowbreak Theory}, \texttt{HasDerivAt}/\allowbreak\texttt{HasFDerivAt}, and \texttt{Matrix.\allowbreak PosDef} libraries:
\begin{itemize}
\item \textbf{Automatic boundary-flux vanishing and ray FTC (Proposition~\ref{prop:ceiling}, Part~1).} Given a positive integrable density $p \in L^1(\mathbb{R})$, finite Dirichlet energy $\int_{\mathbb{R}} p(x)f^{*\prime}(x)^2\,dx < \infty$, and the stationary Euler--Lagrange ODE $\frac{d}{dx}[p(x)f^{*\prime}(x)] = \frac{\lambda}{(1-\lambda)\sigma_{\mathrm{aug}}^2}q(x)\Psi_{f^*,q}(f^*(x))$, AM--GM ($2|p f^{*\prime}| \le p + p(f^{*\prime})^2$) establishes $p f^{*\prime} \in L^1(\mathbb{R})$. Together with $(p f^{*\prime})' \in L^1(\mathbb{R})$, Mathlib's improper ray FTC lemmas (\texttt{tendsto\_\allowbreak zero\_\allowbreak of\_\allowbreak hasDerivAt\_\allowbreak of\_\allowbreak integrableOn\_\allowbreak Iic} and \texttt{\_Ioi}) prove $\lim_{x \to \pm\infty} p(x)f^{*\prime}(x) = 0$ without assuming boundary conditions a priori, yielding Eq.~\eqref{eq:ray_integral} and Eq.~\eqref{eq:slope_bound}, including direct instantiations on the Epps--Pulley kernel (\texttt{prop1\_\allowbreak part1\_\allowbreak slope\_\allowbreak ceiling\_\allowbreak psiKernel} and \texttt{\_psiKernelBatch}).
\item \textbf{Non-asymptotic population and finite-batch Poincar\'e bounds (Proposition~\ref{prop:ceiling}, Part~3).} Writing $\varphi_{f_\# p}(t) = \alpha(t) + i\beta(t)$ with $\alpha(t) = \int p\cos(tf)$ and $\beta(t) = \int p\sin(tf)$, \texttt{FiniteBatch.lean} proves the exact $B$-sample bias identity $\mathbb{E}[|\hat{\varphi}_h - \varphi_0|^2] = |\varphi - \varphi_0|^2 + \frac{1}{B}(1 - |\varphi|^2)$, replaces asymptotic $O(\epsilon^4)$ notation in Eq.~\eqref{eq:poincare_subopt} with an explicit two-sided quartic/sextic Taylor bound handling the sign change of $1 - \frac{1}{B} - \varphi_0(t)$ on $[0, t_{\max}]$, proves unconditional $B=1$ collapse ($\tilde{C}_{t_{\max}}^{(1)} = 0$), and certifies 1D $(2\pi/\Delta t)\mathbb{Z}$ Nyquist translation invariance and $[0, 2\pi/\Delta t)$ mean gauge-fixing. Above $4\tilde{C}_{t_{\max}}^{(B)}/C_{\mathrm{P}}(p)$, Cauchy--Schwarz on $\cos(t(f - \mu_f)) = \cos(tf)\cos(t\mu_f) + \sin(tf)\sin(t\mu_f)$ proves $1 - (\alpha(t)^2 + \beta(t)^2) \le t^2\mathrm{Var}_p(f)$ on a single probability space, establishing Eq.~\eqref{eq:poincare_collapse}.
\item \textbf{KL barrier sandwiches, monotone Lyapunov uniqueness, and tails (Proposition~\ref{prop:kl}).} Strict monotonicity ($f' > 0$) and $\int q f = 0$ prove $M_q(x) = -\int_{-\infty}^x q f = \int_x^\infty q f > 0$ on $(-\infty, x)$ and $(x, \infty)$ by support positivity on atom-free Lebesgue rays. At $q = p$, adding the two ray representations directly yields $2\tilde{M}_\eta(x) \le \int p|g_\eta| \le 2\mathbb{E}_p[|X|]$. For uniqueness under $\mathbb{E}_p[X^2] < \infty$, differentiating $\Phi(x) = (f_1(x) - f_2(x))(B_1(x) - B_2(x))$ gives $\Phi'(x) = p(f_1' - f_2')^2(\eta + \frac{1}{f_1'f_2'}) + p(f_1 - f_2)^2 \ge 0$; dominated convergence on tail indicators forces $\lim_{|x|\to\infty}\Phi(x) = 0$, so monotonicity forces $\Phi \equiv 0$, $\Phi' \equiv 0$, and $f_1 \equiv f_2$.
\item \textbf{Spectral resolvent $\log\det$, ambient-probe QR, and LayerNorm null spaces (Proposition~\ref{prop:vjp}, Appendix~\ref{app:full}).} Using Mathlib's Hermitian spectral theorem (\texttt{Matrix.\allowbreak Is\allowbreak Hermitian.\allowbreak spectral\_\allowbreak theorem}), \texttt{Subspace\allowbreak VJP.lean} defines the symmetric matrix logarithm $\operatorname{symLog} B = \allowbreak Q\,\mathrm{diag}(\log \lambda_i)\,Q^\top$ for $B \succ 0$, proves $\int_0^\infty (\frac{1}{1+s} - \allowbreak \frac{1}{\lambda+s})\,ds = \allowbreak \log\lambda$ via monotone improper FTC, lifts it to $\mathrm{tr}(P\,\operatorname{symLog} B)$ for $P = I_m$ on $U^\top A U$ and $P = U U^\top$ on $A$, and cancels the $\frac{1}{1+s}I_m$ terms via $U^\top U = I_m$ to prove Eq.~\eqref{eq:vjp_resolvent} and $\mathbb{E}_U[\hat{s}_{\mathrm{VJP},m}] > S_{1:r}$. The same module proves the rank-$r$ ambient-probe QR log-det decomposition (\texttt{ambient\_\allowbreak vjp\_\allowbreak qr\_\allowbreak logdet\_\allowbreak decomp}) via $I_m - \allowbreak U^\top Q_r Q_r^\top U = \allowbreak (U - Q_r Q_r^\top U)^\top\allowbreak(U - Q_r Q_r^\top U) \succeq 0$ and certifies $w_1^\top J_z(x) \equiv 0$ for both single-token (\texttt{layernorm\_\allowbreak jacobian\_\allowbreak null\_\allowbreak direction}) and $T$-token mean-pooled (\texttt{mean\_\allowbreak layernorm\_\allowbreak jacobian\_\allowbreak null\_\allowbreak direction}) terminal LayerNorm readouts.
\end{itemize}

\begin{table}[!htbp]
\centering
\caption{\textbf{Correspondence ledger between Section~\ref{sec:theory}, Appendix~\ref{app:proof}, and the 53 kernel-checked declarations in \texttt{lean/\allowbreak JepaScoreProofs/}.} All modules compile under Lean \texttt{v4.37.1} and Mathlib4 \texttt{v4.37.1} with zero \texttt{sorry} and standard kernel axioms.}
\label{tab:app_lean_ledger}
\scriptsize
\renewcommand{\arraystretch}{0.86}
\setlength{\aboverulesep}{1.2pt}
\setlength{\belowrulesep}{1.4pt}
\setlength{\tabcolsep}{2.1pt}
\begin{tabular}{@{}>{\raggedright\arraybackslash}p{2.68cm}>{\raggedright\arraybackslash}p{2.98cm}>{\raggedright\arraybackslash}p{4.48cm}>{\raggedright\arraybackslash}p{3.32cm}@{}}
\toprule
Paper Result / Equation & Lean Module & Exported Theorem Identifier(s) & Core Mathlib4 Machinery \\
\midrule
Prop.~\ref{prop:ceiling}, Part~1 ($B=\infty$): EP kernel $|\Psi_{f,q}(z)| < 8$ & \texttt{SlopeCeiling.lean} & \texttt{integral\_\allowbreak t\_\allowbreak mul\_\allowbreak phi0}, \texttt{abs\_\allowbreak psiKernel\_\allowbreak le\_\allowbreak and\_\allowbreak lt\_\allowbreak eight} & Interval FTC on $t e^{-t^2/2}$; unit-modulus $\mathbb{C}$ exponential bound \\
\midrule
Prop.~\ref{prop:ceiling}, Part~1: Dual ray ODE \& $1/p(x)$ ceiling, Eqs.~\eqref{eq:slope_bound}, \eqref{eq:ray_integral} & \texttt{SlopeCeiling.lean} & \texttt{prop1\_\allowbreak part1\_\allowbreak slope\_\allowbreak ceiling}, \texttt{prop1\_\allowbreak part1\_\allowbreak slope\_\allowbreak ceiling\_\allowbreak of\_\allowbreak hasDerivAt}, \texttt{prop1\_\allowbreak part1\_\allowbreak slope\_\allowbreak ceiling\_\allowbreak psiKernel} & AM--GM $L^1$ bound; improper ray FTC (\texttt{Iic}/\texttt{Ioi}) with $L_\pm = 0$; direct \texttt{psiKernel} instantiation \\
\midrule
Sec.~\ref{sec:theory}: Exact-$f_0$ non-stationarity \& envelope $c_1(x_0)$ & \texttt{SlopeCeiling.lean} & \texttt{no\_\allowbreak exact\_\allowbreak gaussianization\_\allowbreak stationary\_\allowbreak any\_\allowbreak pos\_\allowbreak sig}, \texttt{no\_\allowbreak exact\_\allowbreak gaussianization\_\allowbreak above\_\allowbreak c1} & $\Psi_{f_0,p}^{(\infty)} \equiv 0 \implies f^{*\prime} \equiv 0$; global ceiling vs.\ $|f_0'(x_0)| \ge \sqrt{2\pi}\,p(x_0)$ \\
\midrule
Prop.~\ref{prop:ceiling}, Part~2: Valley-cliff bound, Eqs.~\eqref{eq:valley_cliff}, \eqref{eq:inner_sep} & \texttt{SlopeCeiling.lean} & \texttt{prop1\_\allowbreak part2\_\allowbreak valley\_\allowbreak cliff} & Core drift interval integrals; \texttt{exists\_\allowbreak hasDerivAt\_\allowbreak eq\_\allowbreak slope} \\
\midrule
Prop.~\ref{prop:ceiling}, Part~3 ($B=\infty$): Constant min \& Poincar\'e window & \texttt{SlopeCeiling.lean} & \texttt{prop1\_\allowbreak part3\_\allowbreak zero\_\allowbreak unique\_\allowbreak min\_\allowbreak constants}, \texttt{prop1\_\allowbreak part3\_\allowbreak noncollapse\_\allowbreak below\_\allowbreak window} (\texttt{\_of\_\allowbreak hasDerivAt}), \texttt{prop1\_\allowbreak part3\_\allowbreak collapse\_\allowbreak above\_\allowbreak window} (\texttt{\_of\_\allowbreak hasDerivAt}) & Support positivity; explicit quartic/sextic $\cos/\sin$ bounds; centered characteristic-function bound \\
\midrule
Prop.~\ref{prop:ceiling} ($B \ge 1$) \& App.~\ref{app:confounders}: Finite-$B$ EP bias, Parts~1--3, $B{=}1$, \& $\frac{2\pi}{\Delta t}\mathbb{Z}$ periodicity & \texttt{FiniteBatch.lean} & \texttt{expected\_\allowbreak ep\_\allowbreak sq\_\allowbreak bias\_\allowbreak identity}, \texttt{abs\_\allowbreak psiKernelBatch\_\allowbreak le\_\allowbreak and\_\allowbreak lt}, \texttt{prop1\_\allowbreak part1\_\allowbreak slope\_\allowbreak ceiling\_\allowbreak batch} (\texttt{\_of\_\allowbreak hasDerivAt}, \texttt{\_psiKernelBatch}), \texttt{prop1\_\allowbreak part2\_\allowbreak valley\_\allowbreak cliff\_\allowbreak batch}, \texttt{prop1\_\allowbreak part3\_\allowbreak zero\_\allowbreak unique\_\allowbreak min\_\allowbreak constants\_\allowbreak batch}, \texttt{prop1\_\allowbreak part3\_\allowbreak noncollapse\_\allowbreak below\_\allowbreak window\_\allowbreak batch} (\texttt{\_of\_\allowbreak hasDerivAt}), \texttt{prop1\_\allowbreak part3\_\allowbreak collapse\_\allowbreak above\_\allowbreak window\_\allowbreak batch} (\texttt{\_of\_\allowbreak hasDerivAt}), \texttt{prop1\_\allowbreak part3\_\allowbreak b1\_\allowbreak global\_\allowbreak collapse} (\texttt{\_of\_\allowbreak hasDerivAt}), \texttt{discrete\_\allowbreak sigreg\_\allowbreak nyquist\_\allowbreak shift\_\allowbreak periodic} & Off-diagonal variance decomposition; two-sided quartic bound on $1-\frac{1}{B}-\varphi_0$; $\lfloor \mu / L \rfloor$ gauge shift \\
\midrule
Cor.~\ref{cor:scaling} (App.~\ref{app:proof}): $\mathbb{R}^D$ spatial rescaling \& AUROC invariance & \texttt{ScalingAndBatch.lean} & \texttt{rescaleEncoder\_\allowbreak comp\_\allowbreak rescaleView}, \texttt{rhoInv\_\allowbreak rescaled\_\allowbreak eq}, \texttt{hasFDerivAt\_\allowbreak rescaleEncoder}, \texttt{sRad\_\allowbreak rescaled\_\allowbreak eq}, \texttt{corollary1\_\allowbreak score\_\allowbreak and\_\allowbreak density\_\allowbreak shifts}, \texttt{shift\_\allowbreak preserves\_\allowbreak order\_\allowbreak and\_\allowbreak auroc} & Normed-space Fr\'echet chain rule; singular-value/density log shifts; Mann--Whitney kernel invariance \\
\midrule
Rem.~\ref{rem:batch_d} (App.~\ref{app:proof}): Minibatch-$B$ scaling \& $c_B$ clipping & \texttt{ScalingAndBatch.lean} & \texttt{remark1\_\allowbreak batch\_\allowbreak scaling\_\allowbreak equivalence}, \texttt{remark1\_\allowbreak reference\_\allowbreak constants}, \texttt{remark1\_\allowbreak clip\_\allowbreak and\_\allowbreak adamw\_\allowbreak invariance} & Effective $\lambda_{\mathrm{eff}} = B\lambda_{\mathrm{ref}}/c_B$ ($c_{256}=13.75$); norm-clip \& AdamW homogeneity \\
\midrule
Prop.~\ref{prop:kl}: KL moment bound \& quadratic root, Eq.~\eqref{eq:kl_slope_general} & \texttt{KLBarrier.lean} & \texttt{kl\_\allowbreak quadratic\_\allowbreak tail\_\allowbreak pointwise}, \texttt{prop2\_\allowbreak kl\_\allowbreak slope\_\allowbreak general} & Log-divergence inequality; ray FTC; strict monotonicity $M_q(x) > 0$ \\
\midrule
Prop.~\ref{prop:kl}: Clean-anchor $<1/\sqrt{\eta}$ \& $\tilde{M}_\eta \le \mathbb{E}_p[|X|]$ & \texttt{KLBarrier.lean} & \texttt{prop2\_\allowbreak clean\_\allowbreak anchor\_\allowbreak bounds} & MVT $1$-Lipschitz bound on $g_\eta$; two-ray mass bound $2\tilde{M}_\eta \le \mathbb{E}_p[|g_\eta|]$ \\
\midrule
Prop.~\ref{prop:kl}, items~(i)--(ii) \& App.~\ref{app:proof}: Tail \& deep-valley sandwiches & \texttt{KLBarrier.lean} & \texttt{prop2\_\allowbreak item\_\allowbreak i\_\allowbreak sandwich}, \texttt{prop2\_\allowbreak item\_\allowbreak ii\_\allowbreak valley\_\allowbreak barrier} & Exact $S_\eta$ and $R_\eta$ rationalizations; \texttt{IsCompact.\allowbreak exists\_\allowbreak isMinOn} \\
\midrule
Prop.~\ref{prop:kl}, item~(iii): Uniqueness, $\mathcal{N}(0,\sigma^2)$, $e^{-x^4}$ tail & \texttt{KLBarrier.lean} & \texttt{prop2\_\allowbreak item\_\allowbreak iii\_\allowbreak uniqueness}, \texttt{prop2\_\allowbreak item\_\allowbreak iii\_\allowbreak gaussian\_\allowbreak solution}, \texttt{prop2\_\allowbreak item\_\allowbreak iii\_\allowbreak supergaussian\_\allowbreak tail} & Monotone Lyapunov $\Phi$ + dominated tail vanishing; $u^3 e^{-u^4}$ ray FTC + squeeze limit \\
\midrule
Prop.~\ref{prop:vjp}, ambient QR, \& LayerNorm null spaces (App.~\ref{app:full}): Eq.~\eqref{eq:vjp_resolvent}, $w_1^\top J_z \equiv 0$ & \texttt{SubspaceVJP.lean} & \texttt{schur\_\allowbreak resolvent\_\allowbreak identity}, \texttt{trace\_\allowbreak schur\_\allowbreak eq\_\allowbreak zero\_\allowbreak iff\_\allowbreak invariant}, \texttt{scalar\_\allowbreak resolvent\_\allowbreak log}, \texttt{trace\_\allowbreak mul\_\allowbreak symLog\_\allowbreak eq\_\allowbreak resolvent\_\allowbreak integral}, \texttt{subspace\_\allowbreak vjp\_\allowbreak jensen\_\allowbreak eq\_\allowbreak and\_\allowbreak strict}, \texttt{expected\_\allowbreak subspace\_\allowbreak vjp\_\allowbreak strict\_\allowbreak bias}, \texttt{ambient\_\allowbreak vjp\_\allowbreak qr\_\allowbreak logdet\_\allowbreak decomp}, \texttt{layernorm\_\allowbreak jacobian\_\allowbreak null\_\allowbreak direction}, \texttt{mean\_\allowbreak layernorm\_\allowbreak jacobian\_\allowbreak null\_\allowbreak direction} & \texttt{Matrix.\allowbreak PosDef} Schur defect $W_s$; unitary \texttt{symLog} resolvent; QR projection bound $0 < \det(U^\top Q_r Q_r^\top U) \le 1$; single- \& mean-token \texttt{HasFDerivAt} null vector \\
\bottomrule
\end{tabular}
\end{table}
\clearpage

\subsection{Selected Lean 4 Theorem Signatures}

Below we reproduce representative theorem signatures verbatim (up to math-symbol typesetting of Lean's Unicode tokens) from \path{lean/JepaScoreProofs/}; \ificlrfinal complete proofs appear in \path{lean/}.\else complete proofs appear in the supplementary archive.\fi

\textbf{Signature convention and \texttt{deriv}-linked corollaries.} Alongside algebraic base lemmas formulated on general energy candidates \texttt{df}, nine exported corollaries in \texttt{SlopeCeiling.lean} and \texttt{FiniteBatch.lean} (\texttt{\_of\_hasDerivAt}, \texttt{\_psiKernel}, and \texttt{\_psiKernelBatch} in Table~\ref{tab:app_lean_ledger}) state the ODE, Poincar\'e window, and $B=1$ collapse results directly on Mathlib's derivative operator \texttt{deriv f} under \texttt{Differentiable $\mathbb{R}$ f} and instantiate $\Psi_{f,q}^{(B)}$ directly with $M_\Psi = 8(1 - \frac{1}{2B})(1 - e^{-t_{\max}^2/2})$.

\begingroup
\renewcommand{\_}{\texttt{\char95}}

\noindent\begin{minipage}{\linewidth}
\setlength{\parskip}{0.5pt}
\textbf{1.\ Derivative-linked $1/p(x)$ slope ceiling (\texttt{SlopeCeiling.lean}).}\par\vspace{2pt}
\noindent\rule{\linewidth}{0.4pt}\par\vspace{2pt}
{\scriptsize\ttfamily\raggedright
theorem prop1\_part1\_slope\_ceiling\_of\_hasDerivAt\par
\hspace*{1.2em}\{lam sigAug Mpsi : $\mathbb{R}$\} (hlam0 : 0 < lam) (hlam1 : lam < 1) (hsig : 0 < sigAug)\par
\hspace*{1.2em}(hMpsi : 0 $\le$ Mpsi) (hMpsi8 : Mpsi $\le$ 8) \{p q f psi : $\mathbb{R} \to \mathbb{R}$\}\par
\hspace*{1.2em}(hf\_diff : Differentiable $\mathbb{R}$ f)\par
\hspace*{1.2em}(hp\_pos : $\forall$ x, 0 < p x) (hp\_int : Integrable p volume)\par
\hspace*{1.2em}(hdir\_int : Integrable (fun x $\mapsto$ p x * (deriv f x) \^{} 2) volume)\par
\hspace*{1.2em}(hq\_nonneg : $\forall$ x, 0 $\le$ q x) (hq\_int : Integrable q volume) (hq\_mass : $\int$ u, q u = 1)\par
\hspace*{1.2em}(hpsi\_meas : AEStronglyMeasurable (fun u $\mapsto$ psi (f u)) volume)\par
\hspace*{1.2em}(hpsi\_bdd : $\forall$ u, |psi (f u)| $\le$ Mpsi)\par
\hspace*{1.2em}(hode : $\forall$ x, HasDerivAt (fun y $\mapsto$ p y * deriv f y)\par
\hspace*{2.4em}((lam / ((1 - lam) * sigAug \^{} 2)) * (q x * psi (f x))) x) (x : $\mathbb{R}$) :\par
\hspace*{1.2em}let c := lam / ((1 - lam) * sigAug \^{} 2);\hspace*{0.6em}let Fq := $\int$ u in Iic x, q u\par
\hspace*{1.2em}HasDerivAt f (deriv f x) x $\land$ (p x * deriv f x = c * $\int$ u in Iic x, q u * psi (f u)) $\land$\par
\hspace*{1.2em}(p x * deriv f x = -c * $\int$ u in Ioi x, q u * psi (f u)) $\land$\par
\hspace*{1.2em}|deriv f x| $\le$ (Mpsi * lam / ((1 - lam) * sigAug \^{} 2)) * (min Fq (1 - Fq) / p x) $\land$\par
\hspace*{1.2em}(Mpsi * lam / ((1 - lam) * sigAug \^{} 2)) * (min Fq (1 - Fq) / p x) $\le$\par
\hspace*{2.4em}(4 * lam / ((1 - lam) * sigAug \^{} 2)) * (1 / p x)\par
}\vspace{1pt}\noindent\rule{\linewidth}{0.4pt}
\end{minipage}\medskip

\noindent\begin{minipage}{\linewidth}
\setlength{\parskip}{0.5pt}
\textbf{2.\ Valley-cliff bound and \texttt{deriv}-linked Poincar\'e collapse (\texttt{SlopeCeiling.lean}).}\par\vspace{2pt}
\noindent\rule{\linewidth}{0.4pt}\par\vspace{2pt}
{\scriptsize\ttfamily\raggedright
theorem prop1\_part2\_valley\_cliff\par
\hspace*{1.2em}\{lam sigAug pMode m1 m2 r Delta : $\mathbb{R}$\} (hlam0 : 0 < lam) (hlam1 : lam < 1)\par
\hspace*{1.2em}(hsig : 0 < sigAug) (hpMode : 0 < pMode) (hr : 0 < r)\par
\hspace*{1.2em}(hsep\_cores : m1 + r < m2 - r) (\_hDelta : 0 < Delta) \{p f df : $\mathbb{R} \to \mathbb{R}$\}\par
\hspace*{1.2em}(hf\_deriv : $\forall$ x, HasDerivAt f (df x) x) (hdf\_cont : Continuous df)\par
\hspace*{1.2em}(hceil : $\forall$ x, |df x| $\le$ (4 * lam / ((1 - lam) * sigAug \^{} 2)) * (1 / p x))\par
\hspace*{1.2em}(hp\_cores : $\forall$ x $\in$ Icc (m1 - r) (m1 + r) $\cup$ Icc (m2 - r) (m2 + r), pMode $\le$ p x)\par
\hspace*{1.2em}(hsep\_modes : Delta $\le$ |f m2 - f m1|)\par
\hspace*{1.2em}(hM\_lt : (4 * lam / ((1 - lam) * sigAug \^{} 2 * pMode)) < Delta / (m2 - m1)) :\par
\hspace*{1.2em}let Mmode := 4 * lam / ((1 - lam) * sigAug \^{} 2 * pMode)\par
\hspace*{1.2em}$\exists$ xVal $\in$ Ioo (m1 + r) (m2 - r), (Delta - 2 * r * Mmode) / (m2 - m1 - 2 * r) $\le$ |df xVal| $\land$\par
\hspace*{2.4em}Mmode < (Delta - 2 * r * Mmode) / (m2 - m1 - 2 * r) $\land$\par
\hspace*{2.4em}$\forall$ x $\in$ Icc (m1 - r) (m1 + r) $\cup$ Icc (m2 - r) (m2 + r), |df x| $\le$ Mmode\par\vspace{5pt}
theorem prop1\_part3\_collapse\_above\_window\_of\_hasDerivAt \{lam sigAug tMax cPoincare : $\mathbb{R}$\}\par
\hspace*{1.2em}(hlam0 : 0 < lam) (hlam1 : lam < 1) (hsig : 0 < sigAug) (htMax : 0 < tMax)\par
\hspace*{1.2em}(hcP : 0 < cPoincare) \{p f : $\mathbb{R} \to \mathbb{R}$\} (hf\_diff : Differentiable $\mathbb{R}$ f)\par
\hspace*{1.2em}(hp\_nonneg : $\forall$ x, 0 $\le$ p x) (hp\_int : Integrable p volume) (hp\_mass : $\int$ x, p x = 1)\par
\hspace*{1.2em}(hvar\_int : Integrable (fun x $\mapsto$ p x * (f x - $\int$ u, p u * f u) \^{} 2) volume)\par
\hspace*{1.2em}(hvar\_pos : 0 < $\int$ x, p x * (f x - $\int$ u, p u * f u) \^{} 2)\par
\hspace*{1.2em}(hpoincare : cPoincare * ($\int$ x, p x * (f x - $\int$ u, p u * f u) \^{} 2) $\le$\par
\hspace*{2.4em}$\int$ x, p x * (deriv f x) \^{} 2)\par
\hspace*{1.2em}(hcollapse : ((1 - lam) * sigAug \^{} 2) / lam > 4 * cTildeTmax tMax / cPoincare) :\par
\hspace*{1.2em}let varF := $\int$ x, p x * (f x - $\int$ u, p u * f u) \^{} 2\par
\hspace*{1.2em}((1 - lam) * sigAug \^{} 2 * cPoincare - 4 * lam * cTildeTmax tMax) / 2 * varF $\le$\par
\hspace*{2.4em}jSigReg lam sigAug tMax p f (deriv f) -\par
\hspace*{2.4em}jSigReg lam sigAug tMax p (fun \_{} $\mapsto$ 0) (deriv (fun \_{} : $\mathbb{R} \mapsto$ 0)) $\land$\par
\hspace*{1.2em}0 < ((1 - lam) * sigAug \^{} 2 * cPoincare - 4 * lam * cTildeTmax tMax) / 2 * varF\par
}\vspace{1pt}\noindent\rule{\linewidth}{0.4pt}
\end{minipage}\medskip

\noindent\begin{minipage}{\linewidth}
\setlength{\parskip}{0.5pt}
\textbf{3.\ Bijective KL stationary root, valley barrier, and uniqueness (\texttt{KLBarrier.lean}).}\par\vspace{2pt}
\noindent\rule{\linewidth}{0.4pt}\par\vspace{2pt}
{\scriptsize\ttfamily\raggedright
theorem prop2\_kl\_slope\_general \{eta : $\mathbb{R}$\} (heta : 0 < eta) \{p q f df : $\mathbb{R} \to \mathbb{R}$\}\par
\hspace*{1.2em}(hp\_pos : $\forall$ x, 0 < p x) (hq\_pos : $\forall$ x, 0 < q x) (hf\_deriv : $\forall$ x, HasDerivAt f (df x) x)\par
\hspace*{1.2em}(hdf\_pos : $\forall$ x, 0 < df x) (hqf\_int : Integrable (fun u $\mapsto$ q u * f u) volume)\par
\hspace*{1.2em}(hode : $\forall$ x, HasDerivAt (fun y $\mapsto$ eta * p y * df y - q y / df y) (q x * f x) x)\par
\hspace*{1.2em}(hlim\_bot : Tendsto (fun y $\mapsto$ eta * p y * df y - q y / df y) atBot (\texttt{nhds 0}))\par
\hspace*{1.2em}(hlim\_top : Tendsto (fun y $\mapsto$ eta * p y * df y - q y / df y) atTop (\texttt{nhds 0})) (x : $\mathbb{R}$) :\par
\hspace*{1.2em}let Mq := -$\int$ u in Iic x, q u * f u\par
\hspace*{1.2em}($\int$ u, q u * f u = 0) $\land$ (Mq = $\int$ u in Ioi x, q u * f u) $\land$ 0 < Mq $\land$\par
\hspace*{1.2em}df x = (2 * q x) / (Mq + Real.sqrt (Mq \^{} 2 + 4 * eta * p x * q x))\par
}\vspace{1pt}\noindent\rule{\linewidth}{0.4pt}
\end{minipage}\medskip

\noindent\begin{minipage}{\linewidth}
\setlength{\parskip}{0.5pt}
\textbf{4.\ Strict subspace-VJP resolvent identity and Jensen bias (\texttt{SubspaceVJP.lean}).}\par\vspace{2pt}
\noindent\rule{\linewidth}{0.4pt}\par\vspace{2pt}
{\scriptsize\ttfamily\raggedright
theorem subspace\_vjp\_jensen\_eq\_and\_strict\par
\hspace*{1.2em}\{d m : $\mathbb{N}$\} \{A : Matrix (Fin d) (Fin d) $\mathbb{R}$\} (hA : A.PosDef)\par
\hspace*{1.2em}\{U : Matrix (Fin d) (Fin m) $\mathbb{R}$\} (hU : U$^{\top}$ * U = 1) :\par
\hspace*{1.2em}let integrand := fun s : $\mathbb{R} \mapsto$\par
\hspace*{2.4em}((schurDefect A U s)$^{\top}$ * shiftedGram A s * schurDefect A U s).trace\par
\hspace*{1.2em}IntegrableOn integrand (Set.Ioi 0) volume $\land$\par
\hspace*{1.2em}Real.log (U$^{\top}$ * A * U).det - (U$^{\top}$ * symLog A hA * U).trace =\par
\hspace*{2.4em}$\int$ s in Set.Ioi (0 : $\mathbb{R}$), integrand s $\land$\par
\hspace*{1.2em}0 $\le$ Real.log (U$^{\top}$ * A * U).det - (U$^{\top}$ * symLog A hA * U).trace $\land$\par
\hspace*{1.2em}(0 < Real.log (U$^{\top}$ * A * U).det - (U$^{\top}$ * symLog A hA * U).trace $\leftrightarrow$ A * U $\ne$ U * (U$^{\top}$ * A * U))\par
}\vspace{1pt}\noindent\rule{\linewidth}{0.4pt}
\end{minipage}

\endgroup

\end{document}

%% file: math_commands.tex
\usepackage{amsmath,amsfonts,bm}

\def\1{\bm{1}}

\DeclareMathAlphabet{\mathsfit}{\encodingdefault}{\sfdefault}{m}{sl}
\SetMathAlphabet{\mathsfit}{bold}{\encodingdefault}{\sfdefault}{bx}{n}

